\pdfoutput=1
\def\readingcopy{1}
\documentclass[letterpaper,11pt]{article}

\newif\ifsubmission
\submissiontrue
\ifdefined\readingcopy\submissionfalse\fi  %

\usepackage{lmodern}
\usepackage[T1]{fontenc}

\usepackage{geometry}
\usepackage{setspace}
\ifsubmission\fi

\usepackage[articletitle = true, chaptertitle = true, doi = true]{achemso}

\usepackage[hyphens]{url}
\usepackage{graphicx}
\usepackage{float}
\newfloat{scheme}{htbp}{los}
\floatname{scheme}{Scheme}
\floatname{chart}{Chart}
\newfloat{graph}{htbp}{loh}

\usepackage[version = 4]{mhchem}   %
\usepackage{amsmath}
\usepackage{amssymb}
\usepackage{booktabs}
\usepackage{array}
\usepackage{multirow}
\usepackage{caption}
\usepackage{xcolor}
\usepackage{colortbl}  %
\colorlet{msrow}{black!6}

\usepackage{tikz}
\usepackage{pgfplots}
\pgfplotsset{compat = 1.18}
\usetikzlibrary{calc,positioning,arrows.meta,shapes.geometric,backgrounds,fit,decorations.pathreplacing,patterns}
\IfFileExists{figures/palette.tex}{\definecolor{trkspec}{HTML}{0072B2}   %
\definecolor{trkform}{HTML}{E69F00}   %
\definecolor{trkfp}{HTML}{CC79A7}     %
\definecolor{trkmol}{HTML}{009E73}    %
\definecolor{msfm}{HTML}{000000}      %
\definecolor{base}{HTML}{595959}      %
\definecolor{baselit}{HTML}{A6A6A6}   %
}{}  %
\colorlet{trkspecL}{trkspec!14}
\colorlet{trkformL}{trkform!18}
\colorlet{trkfpL}{trkfp!16}
\colorlet{trkmolL}{trkmol!14}
\colorlet{txt}{black!88}
\colorlet{txtspec}{trkspec!78!black}
\colorlet{txtform}{trkform!58!black}
\colorlet{txtfp}{trkfp!62!black}
\colorlet{txtmol}{trkmol!72!black}
\colorlet{ink}{black!80}          %
\colorlet{given}{black!48}        %
\colorlet{givenlab}{black!78}     %
\colorlet{gridgray}{black!12}

\newlength\iconsizelen
\tikzset{
  icon size/.code={\pgfmathsetlength\iconsizelen{#1}}, icon size=1em,
  pics/icspec/.style={code={\begin{scope}[x=\iconsizelen, y=\iconsizelen, line cap=round]
    \draw[trkspec, line width=0.065\iconsizelen] (0.0,0.06) -- (1.06,0.06);
    \foreach \x/\h in {0.13/0.42, 0.30/0.94, 0.47/0.58, 0.64/0.30, 0.81/0.74, 0.96/0.22}
      \draw[trkspec, line width=0.105\iconsizelen] (\x,0.12) -- (\x,\h);
  \end{scope}}},
  pics/icpred/.style={code={\begin{scope}[x=\iconsizelen, y=\iconsizelen, line join=round]
    \draw[trkspec, line width=0.065\iconsizelen] (0.0,0.06) -- (1.06,0.06);
    \foreach \x/\h in {0.13/0.42, 0.30/0.94, 0.47/0.58, 0.64/0.30, 0.81/0.74, 0.96/0.22}
      \draw[trkspec, fill=white, line width=0.05\iconsizelen] (\x-0.05,0.06) rectangle (\x+0.05,\h);
  \end{scope}}},
  pics/icform/.style={code={\begin{scope}[x=\iconsizelen, y=\iconsizelen]
    \draw[trkform, fill=trkformL, line width=0.065\iconsizelen, rounded corners=0.18\iconsizelen] (0.03,0.03) rectangle (0.97,0.97);
    \node[inner sep=0, text=txtform, anchor=base west] at (0.13,0.25) {\resizebox{!}{0.5\iconsizelen}{\fontfamily{phv}\fontseries{b}\fontshape{n}\selectfont C}};
    \node[inner sep=0, text=txtform, anchor=base west] at (0.585,0.18) {\resizebox{!}{0.25\iconsizelen}{\fontfamily{phv}\fontseries{b}\fontshape{sl}\selectfont n}};
  \end{scope}}},
  pics/icfp/.style={code={\begin{scope}[x=\iconsizelen, y=\iconsizelen]
    \foreach \i/\j/\f in {0/0/1,1/0/0,2/0/1, 0/1/0,1/1/1,2/1/1, 0/2/1,1/2/0,2/2/0}{
      \ifnum\f=1 \fill[trkfp, rounded corners=0.05\iconsizelen] (0.04+0.32*\i,0.04+0.32*\j) rectangle ++(0.28,0.28);
      \else \draw[trkfp, line width=0.05\iconsizelen, rounded corners=0.05\iconsizelen] (0.065+0.32*\i,0.065+0.32*\j) rectangle ++(0.23,0.23); \fi}
  \end{scope}}},
  pics/icmol/.style={code={\begin{scope}[x=\iconsizelen, y=\iconsizelen, line join=round, line cap=round]
    \coordinate (-c1) at (0.27,0.32); \coordinate (-c2) at (0.77,0.61);
    \draw[trkmol, fill=trkmolL, line width=0.07\iconsizelen] (-c1) +(90:0.22) -- +(150:0.22) -- +(210:0.22) -- +(270:0.22) -- +(330:0.22) -- +(30:0.22) -- cycle;
    \draw[trkmol, fill=trkmolL, line width=0.07\iconsizelen] (-c2) +(90:0.22) -- +(150:0.22) -- +(210:0.22) -- +(270:0.22) -- +(330:0.22) -- +(30:0.22) -- cycle;
    \draw[trkmol, line width=0.07\iconsizelen] ($(-c1)+(30:0.22)$) -- ($(-c2)+(210:0.22)$);
    \draw[trkmol, line width=0.05\iconsizelen] (-c1) circle (0.11);
  \end{scope}}},
  pics/icpartial/.style={code={\begin{scope}[x=\iconsizelen, y=\iconsizelen, line join=round, line cap=round]
    \coordinate (-c1) at (0.27,0.32); \coordinate (-c2) at (0.77,0.61);
    \draw[given, fill=black!7, line width=0.07\iconsizelen] (-c1) +(90:0.22) -- +(150:0.22) -- +(210:0.22) -- +(270:0.22) -- +(330:0.22) -- +(30:0.22) -- cycle;
    \draw[given, line width=0.05\iconsizelen] (-c1) circle (0.11);
    \draw[trkmol, fill=trkmolL, line width=0.07\iconsizelen] (-c2) +(90:0.22) -- +(150:0.22) -- +(210:0.22) -- +(270:0.22) -- +(330:0.22) -- +(30:0.22) -- cycle;
    \draw[trkmol, line width=0.07\iconsizelen] ($(-c1)+(30:0.22)$) -- ($(-c2)+(210:0.22)$);
  \end{scope}}},
  pics/icmodel/.style={code={\begin{scope}[x=\iconsizelen, y=\iconsizelen, line cap=round]
    \foreach \y/\c in {0.80/trkspec, 0.60/trkform, 0.40/trkfp, 0.20/trkmol}
      \draw[\c, line width=0.085\iconsizelen] (0.0,\y) -- (0.36,\y);
    \draw[ink, fill=black!6, line width=0.065\iconsizelen, rounded corners=0.14\iconsizelen] (0.34,0.04) rectangle (1.06,0.96);
    \foreach \x in {0.52,0.70,0.88} \draw[black!40, line width=0.05\iconsizelen] (\x,0.2) -- (\x,0.8);
  \end{scope}}},
  pics/iclib/.style={code={\begin{scope}[x=\iconsizelen, y=\iconsizelen, line join=round]
    \draw[black!45, fill=white, line width=0.055\iconsizelen, rounded corners=0.08\iconsizelen] (0.26,0.30) rectangle (1.06,0.98);
    \draw[black!60, fill=white, line width=0.055\iconsizelen, rounded corners=0.08\iconsizelen] (0.14,0.17) rectangle (0.94,0.85);
    \draw[ink, fill=white, line width=0.065\iconsizelen, rounded corners=0.08\iconsizelen] (0.02,0.04) rectangle (0.82,0.72);
    \foreach \x/\h in {0.18/0.30, 0.32/0.56, 0.46/0.40, 0.60/0.22}
      \draw[trkspec, line width=0.085\iconsizelen] (\x,0.14) -- (\x,0.14+\h);
  \end{scope}}},
  pics/icrank/.style={code={\begin{scope}[x=\iconsizelen, y=\iconsizelen, line join=round]
    \foreach \i/\c/\b in {0/trkmol/black!80, 1/black!45/black!35, 2/black!45/black!35}{
      \draw[\c, line width=0.06\iconsizelen] (0.13,0.84-0.34*\i) +(90:0.12) -- +(150:0.12) -- +(210:0.12) -- +(270:0.12) -- +(330:0.12) -- +(30:0.12) -- cycle;
      \fill[\b, rounded corners=0.04\iconsizelen] (0.34,0.77-0.34*\i) rectangle ++({0.7-0.13*\i},0.14);}
  \end{scope}}},
  pics/icadapter/.style={code={\begin{scope}[x=\iconsizelen, y=\iconsizelen, line join=round]
    \draw[#1, fill=#1!20, line width=0.065\iconsizelen] (0.04,0.08) -- (0.44,0.36) -- (0.44,0.64) -- (0.04,0.92) -- cycle;
    \draw[#1, fill=#1!20, line width=0.065\iconsizelen] (0.96,0.08) -- (0.56,0.36) -- (0.56,0.64) -- (0.96,0.92) -- cycle;
  \end{scope}}},
  pics/icadapter/.default=ink,
  pics/ichead/.style={code={\begin{scope}[x=\iconsizelen, y=\iconsizelen, line join=round]
    \draw[#1, fill=#1!20, line width=0.065\iconsizelen] (0.06,0.3) -- (0.94,0.06) -- (0.94,0.94) -- (0.06,0.7) -- cycle;
    \draw[#1, line width=0.06\iconsizelen] (0.64,0.24) -- (0.64,0.76);
  \end{scope}}},
  pics/ichead/.default=ink,
  pics/icfrozen/.style={code={\begin{scope}[x=\iconsizelen, y=\iconsizelen, line cap=round]
    \foreach \a in {90,150,...,450}{
      \draw[black!62, line width=0.075\iconsizelen] (0.5,0.5) -- +(\a:0.46);
      \draw[black!62, line width=0.065\iconsizelen] ($(0.5,0.5)+(\a:0.28)$) -- +(\a+40:0.14);
      \draw[black!62, line width=0.065\iconsizelen] ($(0.5,0.5)+(\a:0.28)$) -- +(\a-40:0.14);}
  \end{scope}}},
  pics/icfilter/.style={code={\begin{scope}[x=\iconsizelen, y=\iconsizelen, line join=round]
    \draw[ink, fill=black!8, line width=0.065\iconsizelen] (0.05,0.92) -- (0.95,0.92) -- (0.6,0.5) -- (0.6,0.1) -- (0.4,0.2) -- (0.4,0.5) -- cycle;
  \end{scope}}},
  icarrow/.style={-{Stealth[length=2.2pt,width=2.4pt]}, line width=0.55pt, black!75},
}
\newcommand{\iconbox}[2][1em]{\tikz[baseline={(0,0.05em)}, icon size=#1]\pic{#2};}
\newcommand{\icSpec}[1][0.9em]{\iconbox[#1]{icspec}}
\newcommand{\icPred}[1][0.9em]{\iconbox[#1]{icpred}}
\newcommand{\icForm}[1][0.95em]{\iconbox[#1]{icform}}

\newcommand{\icMol}[1][1em]{\iconbox[#1]{icmol}}
\newcommand{\icPart}[1][1em]{\iconbox[#1]{icpartial}}

\newcommand{\icLib}[1][0.95em]{\iconbox[#1]{iclib}}
\newcommand{\icRank}[1][0.95em]{\iconbox[#1]{icrank}}

\newcommand{\icTo}{\tikz[baseline=0pt]\draw[icarrow] (0,0.42em) -- (0.85em,0.42em);}

\pgfkeys{/pgfplots/.is family}
\pgfplotsset{
  ms2fm axis/.style={
    /pgf/number format/assume math mode=true,   %
    font=\sffamily\fontsize{7}{8}\selectfont,
    tick label style={font=\sffamily\fontsize{6.5}{7.5}\selectfont, text=txt},
    label style={font=\sffamily\fontsize{7}{8}\selectfont, text=txt},
    axis line style={black!70, line width=0.5pt},
    tick style={black!70, line width=0.5pt},
    major tick length=2pt,
    axis lines*=left,
    every axis plot/.append style={line width=0.8pt},
    grid style={gridgray, line width=0.35pt},
    legend style={draw=none, fill=none, font=\sffamily\fontsize{6.5}{7.5}\selectfont, text=txt},
  },
  pt ms2fm/.style={black, mark=*, mark size=2.0pt, mark options={fill=black}},
  pt base/.style={base, mark=square*, mark size=1.7pt, mark options={fill=base}},
  pt base2/.style={base, mark=triangle*, mark size=2.1pt, mark options={fill=base}},
  pt base3/.style={base, mark=diamond*, mark size=2.2pt, mark options={fill=base}},
  pt lit/.style={baselit, mark=o, mark size=1.9pt, mark options={fill=white, line width=0.7pt}},
}

\newcommand{\figplace}[4]{%
  \IfFileExists{figures/#1.pdf}%
    {\includegraphics[width = #2]{figures/#1}}%
    {\fbox{\parbox[c][#3][c]{\dimexpr #2 - 2\fboxsep - 2\fboxrule\relax}{\centering\small\sffamily #4}}}}

\newcommand{\mz}{\textit{m/z}}
\newcommand{\MH}{[M+H]$^{+}$}
\newcommand{\MNa}{[M+Na]$^{+}$}

\newcommand{\pp}{percentage points}

\newcommand{\rot}[1]{\rotatebox{90}{#1\hspace{4pt}}}
\newsavebox{\tabbox}
\newcommand{\restab}{\small\setlength{\tabcolsep}{6pt}\setlength{\aboverulesep}{0pt}\setlength{\belowrulesep}{0pt}\renewcommand{\arraystretch}{1.32}}

\newcommand{\yes}{\tikz[baseline=-0.6ex]\fill[black!80] (0,0) circle (2.3pt);}
\newcommand{\partly}{\tikz[baseline=-0.6ex]\draw[black!80, line width=0.6pt] (0,0) circle (2.1pt);}
\newcommand{\yesms}{\tikz[baseline=-0.6ex]\fill[black] (0,0) circle (2.6pt);}
\usepackage{authblk}
\author{Xujun Che}
\author{Xiuxia Du}
\author{Depeng Xu*}
\affil{University of North Carolina at Charlotte, Charlotte, NC 28223, USA}

\title{A Foundation Model for Small-Molecule Annotation from Tandem Mass Spectra}
\date{*Email: dxu7@charlotte.edu}

\newcommand{\Spec}{\mathcal{S}}

\makeatletter
\newcommand{\sisection}[3]{\SectionFloatBarrier\section{S#1. #2}\suppressfloats[t]\def\@currentlabel{S#1}\label{#3}}
\def\sb@pending{\begingroup\let\@elt\relax\xdef\sb@list{\@botlist\@deferlist}\endgroup}
\newcommand{\SectionFloatBarrier}{\par\penalty\@M\global\let\sb@prev\relax\sb@loop}
\def\sb@loop{\sb@pending
  \ifx\sb@list\@empty \let\sb@next\relax
  \else\ifx\sb@list\sb@prev \let\sb@next\clearpage
  \else \global\let\sb@prev\sb@list \def\sb@next{\null\newpage\sb@loop}\fi\fi
  \sb@next}
\newcommand{\siFloats}{\renewcommand{\bottomfraction}{0.6} \setcounter{topnumber}{3} \setcounter{bottomnumber}{2} \setcounter{totalnumber}{5} \setlength{\@fptop}{0pt} \setlength{\@fpbot}{0pt plus 1fil}}
\let\SIauthor\@author\let\SIdate\@date
\makeatother

\begin{document}

\maketitle

\begin{abstract}
Tandem mass spectrometry (MS/MS) is the main route to small-molecule identification in untargeted studies, yet most spectra remain unannotated, and each step of annotation (spectral library search, molecular formula, structure retrieval, structure generation and spectrum prediction) relies on a separate model. Here we present MS2FM, a foundation model that writes a spectrum, its molecular formula, a molecular fingerprint and the molecular structure as aligned tracks of one token sequence. A single Transformer performs each task by reading some tracks and writing another, specialized by small task adapters. Trained without spectra of test molecules or their close analogs, MS2FM ranks the correct structure first for 45.1\% of MassSpecGym test spectra when the formula is known, and for 60.3\% when candidates are selected by mass with its own formula annotation as a prior. At 90\% precision it annotates 19.4\% of the test spectra. Without a candidate list it generates the correct structure for 8.2\% of spectra, and when part of the structure is known, as for a metabolite of a known drug, for 16--69\% of molecules, and for 36--61\% in the settings tested without the molecular formula. Formula annotation built on its spectral embeddings is correct for 68.1\% of spectra with measured precursor masses. At each step except spectrum prediction, MS2FM is more accurate than the strongest compared method evaluated on the same test spectra, so a single model can cover the whole annotation chain.
\end{abstract}

\section*{Keywords}

tandem mass spectrometry; small-molecule identification; untargeted metabolomics;
foundation model; de novo structure elucidation; molecular formula annotation

\bigskip

Untargeted liquid chromatography--tandem mass spectrometry records fragmentation spectra for thousands of features in a single sample, but only a small fraction of them match a spectrum in a reference library \citep{dasilva2015dark,frainay2018gap}. The rest must be annotated computationally, and each annotation is reported at a confidence level that ranges from a library match to a tentative structure \citep{schymanski2014confidence,sumner2007msi}. Two practical questions follow: how many spectra can receive a useful structural hypothesis, and which of these hypotheses can be trusted.

Today an analyst answers them with a chain of separate tools \citep{blazenovic2018review}. Spectral library search compares spectra by modified cosine or spectral entropy, or by learned embeddings such as Spec2Vec, MS2DeepScore and DreaMS \citep{watrous2012networking,li2021entropy,huber2021spec2vec,dejonge2026ms2deepscore,bushuiev2026dreams}. Formula annotation ranks candidate formulas with fragmentation trees or neural scoring, as in SIRIUS, BUDDY and MIST-CF \citep{duhrkop2019sirius,xing2023buddy,goldman2024mistcf}. Structure retrieval predicts a fingerprint or an embedding from the spectrum and ranks the structures of a database, as in CSI:FingerID, MIST, MVP and FLARE \citep{duhrkop2015csi,goldman2023mist,chen2026mvp,chen2026flare}. When the structure is missing from databases, generators propose it de novo \citep{stravs2022msnovelist,bohde2025diffms,zhao2026msgpt,bohde2026frigid,che2026marlin}, and spectrum predictors such as CFM-ID, ICEBERG and GLACIER simulate the spectra of candidates so that they can be checked against the measurement \citep{wang2021cfmid,goldman2024iceberg,wang2026glacier}. Table~\ref{tab:capability} lists the tasks that each of these tools performs.

Each of these tools is trained on its own data with its own representation. What a retrieval model learns about fragmentation is not available to a generator, and generators rarely verify their proposals against predicted spectra. Knowledge that analysts often have, such as the structure of the parent compound of a suspected metabolite, has no natural point of entry. Pretrained spectrum models learn from spectra alone \citep{bushuiev2026dreams,asher2025lsmms2}, and chemical language models learn from molecules alone \citep{ross2022molformer}. Comparisons between tools are also unstable, because training sets overlap with test molecules and benchmarks contain shortcuts \citep{bushuiev2024massspecgym,liu2026wild}.

We asked whether one model of spectra and molecules could serve the whole chain. Protein models that write sequence, structure and function as tracks of one sequence suggest a formulation \citep{hayes2025esm3}: write a spectrum, its formula, a molecular fingerprint and the structure as aligned tracks, and define each task by the tracks it reads and the track it writes. Formula annotation then reads the spectrum, retrieval and generation read the spectrum and write a fingerprint or a structure, and spectrum prediction reads the structure and writes the spectrum. Because structures are written as SAFE fragment strings \citep{noutahi2024safe}, a known substructure is simply a prompt that the model completes. Small low-rank adapters \citep{hu2022lora} specialize one shared network for each task. This is what we mean by a foundation model here: one pretrained model that performs every annotation task through small task-specific additions \citep{bommasani2021foundation}.

This work presents MS2FM and makes three contributions. First, one 101-million-parameter Transformer performs library search, formula annotation, spectrum prediction, structure retrieval and structure generation, and later steps reuse earlier outputs: the formula annotation selects formulas for generation and ranks candidates selected by mass, and predicted spectra verify retrieved and generated structures. Second, a known substructure acts as a prompt, which makes structure generation directly useful for metabolites and transformation products of known compounds. Third, the scores reflect how reliable each answer is: ranked by the confidence of the first candidate, MS2FM still annotates 19.4\% of the test spectra at 90\% precision, so annotations can be reported at a chosen error rate, and the same scores separate present suspects from isomeric decoys in suspect screening.

Figure~\ref{fig:overview} outlines the model and Table~\ref{tab:summary} summarizes the comparison on the MassSpecGym benchmark. MS2FM matches or exceeds the strongest dedicated method at every step except spectrum prediction, where it is slightly less accurate than GLACIER. The largest gains appear where information is shared between steps: generation from partial structures, retrieval without a known formula, and confidence estimates that allow more annotations to be reported at a fixed precision.

\section{Experimental Section}
\label{sec:experimental}

\subsection{Data Sets}
MassSpecGym (version 1.5) \citep{bushuiev2024massspecgym} contains 231{,}104 positive-mode MS/MS spectra of \MH{} and \MNa{} ions, split into training, validation and test folds such that structures in different folds are separated by a maximum common edge subgraph (MCES) distance of at least 10. The test fold contains 17{,}556 spectra of 2{,}997 molecules. Retrieval uses the benchmark's candidate lists: structures with the correct formula, or structures within the precursor mass window (up to 256 per spectrum). Generation is reported under the official per-spectrum protocol and, where several methods or settings are compared, on one spectrum per molecule (2{,}948 molecules whose SAFE strings have at least two fragments, so that partial structures can be given).

Self-supervised pretraining also used unlabeled spectra from GeMS \citep{bushuiev2026dreams}. For multitask training we predicted spectra with GLACIER \citep{wang2026glacier} for the 4-million-molecule set released with MassSpecGym. These synthetic spectra make up 76\% of the paired training examples. Labeled spectra come only from the training fold of MassSpecGym, the common training set of the benchmark. Every other source of structures used in training excludes the validation and test molecules and every molecule with an ECFP4 Tanimoto similarity of 0.7 or higher to them, as the audit of MassSpecGym recommends for external training data \citep{liu2026wild}, and the molecule pool also excludes the candidates of validation and test spectra, which leaves 3.54 million molecules. The exception is contrastive training, whose negatives come from the candidate lists of training spectra and include 297 test molecules, as structures without spectra. Retrained baselines receive the same data.

Precursor \mz{} values in MassSpecGym are mostly theoretical: for 68\% of \MH{} test spectra the recorded value equals the theoretical value of the true formula (median deviation 0.014 ppm), whereas \MNa{} spectra deviate by a median of 2.6 ppm. Tasks that use the precursor mass are therefore reported for all spectra, for the 8{,}432 spectra whose recorded precursor deviates by more than 0.1 ppm (measured precursors), and with 2 ppm of random error added to every precursor.

\subsection{Model Architecture and Training}
MS2FM writes four aligned tracks into one token sequence, shown in Figure~\ref{fig:overview}a for a test spectrum. The spectrum track holds the precursor \mz{}, one token per fragment peak and metadata tokens for the adduct, instrument type and collision energy. A peak token embeds Fourier features of its \mz{} and of its difference from the precursor \mz{}, together with its intensity. When a formula is available, each peak also carries the elemental composition of its fragment, computed as in MIST \citep{goldman2023mist}. The formula track holds the counts of 14 elements. The fingerprint track lists the set bits of a 4{,}096-bit Morgan fingerprint of radius 2 \citep{rogers2010ecfp}. The structure track holds the SAFE string of the molecule \citep{noutahi2024safe}, in which fragments are linked by attachment numbers, written with a vocabulary of 1{,}880 symbols. A segment embedding marks the track of each token.

Each task reads a document that contains only the tracks it needs. A spectrum document and a structure document each begin with a summary token, use full attention, and yield a spectral or a structural embedding from that token. A generation document holds the conditions, any of spectrum, metadata, formula and fingerprint, followed by the SAFE string. The conditions attend only to one another, and each SAFE symbol attends to the conditions and to the symbols before it, so the same network that encodes a spectrum also writes a structure one symbol at a time.

The backbone is a Transformer \citep{vaswani2017attention} with 12 layers, width 768 and 12 attention heads, about 101 million parameters, trained from random initialization in two stages. The self-supervised stage modeled molecules of the filtered corpus autoregressively as SAFE strings, conditioned on their formula and fingerprint, and predicted the \mz{} of 30\% of the peaks of unlabeled spectra after masking them. The multitask stage trained on measured and synthetic spectra paired with structures and assigned each example one objective: writing the SAFE string from the spectrum, the formula and a fingerprint, predicting the fingerprint, contrastive spectrum--structure retrieval \citep{radford2021clip} against structures of the same formula, or predicting the spectrum as a distribution of intensity over candidate fragment formulas. The fingerprint given as a condition was corrupted in most examples to resemble fingerprints predicted by MIST, and half of the SAFE strings were written with their fragments in shuffled order, so that any fragment can begin the string. Figure~\ref{fig:overview}b summarizes both stages and the task modules trained afterwards on the frozen backbone, and the Supporting Information gives all architecture and training details.

\subsection{Formula Annotation from MS2FM Embeddings}
Formula annotation reads the frozen MS2FM spectral embedding. Candidate formulas are enumerated and decoded under element and valence constraints as in FACET \citep{che2026facet}. The 50 best candidates are then rescored with a formula-scoring head trained on MS2FM embeddings and with a likelihood of the precursor mass error. The mass-error distribution is a mixture of Gaussian components whose weights are estimated, without labels, from all spectra of a batch, or taken from the training fold when a single spectrum is annotated. The output is a probability for each candidate formula, which is used by retrieval by mass and by generation without a known formula.

\subsection{Task Adapters and Inference}
Each task switches on one low-rank adapter (LoRA) \citep{hu2022lora}, a small set of weights trained for that task while the backbone stays frozen: retrieval and spectrum prediction (rank 32, 4.7 million parameters each) and generation (rank 128). A fingerprint module with the MIST architecture \citep{goldman2023mist} was trained so that its predicted fingerprint is more similar to the true structure than to candidates with the same formula. Spectral embeddings are the projected and normalized output of a summary token that attends to all spectrum positions.

For retrieval, each candidate structure $c$ receives the score
\begin{equation}
s(c) = z\!\left(\cos(\mathbf{e}_{\mathcal{S}}, \mathbf{e}_c)\right) + \lambda_{\mathrm{fp}}\, z\!\left(\cos(\hat{\mathbf{b}}, \mathbf{b}_c)\right) + \lambda_{\mathrm{sp}}\, z\!\left(\cos(\hat{\mathcal{S}}_c, \mathcal{S})\right),
\label{eq:retrieval}
\end{equation}
where $\mathbf{e}_{\mathcal{S}}$ and $\mathbf{e}_c$ are the embeddings of the spectrum and the candidate, $\hat{\mathbf{b}}$ is the predicted fingerprint and $\mathbf{b}_c$ the candidate's fingerprint, $\hat{\mathcal{S}}_c$ is the spectrum predicted for the candidate, and $z(\cdot)$ standardizes a score within the candidate list. The last term is computed for the 20 highest-ranked candidates only, and the weights were chosen on the validation fold. When candidates are selected by mass, the spectrum is annotated separately with each candidate's own formula before its embedding is computed, so the score never uses the true formula. Optionally, the log-probability of the candidate's formula from formula annotation is added as a prior.

For generation, the model samples 100 structures per spectrum within the atom budget of the formula. Half of the samples are conditioned on the spectrum together with the fingerprint predicted by MIST, and half on that fingerprint alone. For partial structures, the two halves are conditioned on the spectrum with and without the fingerprint. Distinct structures are ranked by
\begin{equation}
r(m) = \log \frac{n(m)}{100} + \sum_{k} w_k\, z\!\left(s_k(m)\right),
\label{eq:rerank}
\end{equation}
where $n(m)$ is the number of samples that produced structure $m$ and the scores $s_k$ are the embedding similarity, the similarity of the predicted fingerprint, the cosine between predicted and measured spectra, and the similarity to the fingerprint predicted by MIST. The weights $w_k$ were chosen on 492 validation molecules. A partial structure is written as the first SAFE fragments, and the model completes the string. When the formula is unknown, generation runs separately under the three most probable formulas from formula annotation, with the 100 samples divided in proportion to their probabilities and at least 10 per formula. For partial structures, formulas that cannot contain the prompt are removed first.

\subsection{Baselines}
Methods that could be retrained were retrained on the same training data: MIST \citep{goldman2023mist}, MS2DeepScore \citep{huber2021ms2deepscore}, Spec2Vec \citep{huber2021spec2vec}, SpecEmbedding \citep{xiong2025specembedding}, BUDDY \citep{xing2023buddy}, MIST-CF with the authors' recipe \citep{goldman2024mistcf}, FIDDLE \citep{hong2025fiddle}, FACET \citep{che2026facet} and MS-GPT \citep{zhao2026msgpt} with canonical and shuffled fragment order. FLARE \citep{chen2026flare} and MSAlign \citep{krzakala2026msalign} were run with the authors' code and checkpoints on the official candidates. SIRIUS 6.5.4 \citep{duhrkop2019sirius} was run for formula annotation with the adduct given, and its CSI:FingerID \citep{duhrkop2015csi} on the same candidate lists. Because its training data contain many MassSpecGym structures, it is reported on all test spectra and on the 12{,}314 spectra whose structures are absent from its training data. GLACIER \citep{wang2026glacier} was used with the authors' checkpoint as a spectrum predictor, to rank candidates by comparing their predicted spectra with the measured spectrum, and to verify MIST candidates (MIST + GLACIER). For candidates selected by mass, MIST annotated the peaks with the formula ranked first by MIST-CF (MIST + MIST-CF). FRIGID \citep{bohde2026frigid} used the authors' pretrained decoder. All generators received the same fingerprints predicted by the retrained MIST and the same budget of 100 samples. Published values that we did not reproduce are taken from the corrected leaderboard of the MassSpecGym audit \citep{liu2026wild}, or for MVP from the original publication for individual spectra, and are marked as such. The settings of every baseline are listed in the Supporting Information.

\subsection{Evaluation Metrics}
Retrieval is scored by hit@1, the fraction of spectra whose true structure is ranked first, with ties counted at their expected rank. Generation is scored by top-1 and top-10 accuracy, with structures matched on the first 14 characters of the InChIKey, and by the Tanimoto similarity and MCES distance between the first candidate and the true structure. Analog detection and suspect screening are scored by the area under the receiver operating characteristic curve (AUROC), and spectrum prediction by the MassSpecGym cosine similarity. All choices of weights and checkpoints were made on the validation fold, and each configuration was evaluated once on the test fold. Each model was trained once. Reranked generation results are averages over ten random subsamples of the 100 samples.

\subsection{Implementation and Computational Cost}
MS2FM is implemented in PyTorch \citep{paszke2019pytorch}. Training took about 320 GPU-hours, mostly on NVIDIA H200 GPUs. On one NVIDIA A100 GPU, library search, spectrum prediction, retrieval and formula annotation each take at most 1.8 s per spectrum, and generating and ranking 100 structures takes 6.6 s, between the 1.2 s of MS-GPT and the 18.3 s of FRIGID. No task needs more than 12 GiB of GPU memory. The Supporting Information lists the timings of every task and compared method and the training cost of each component.

\section{Results and Discussion}
\label{sec:results}

\begin{figure*}[tbp]
\centering
\figplace{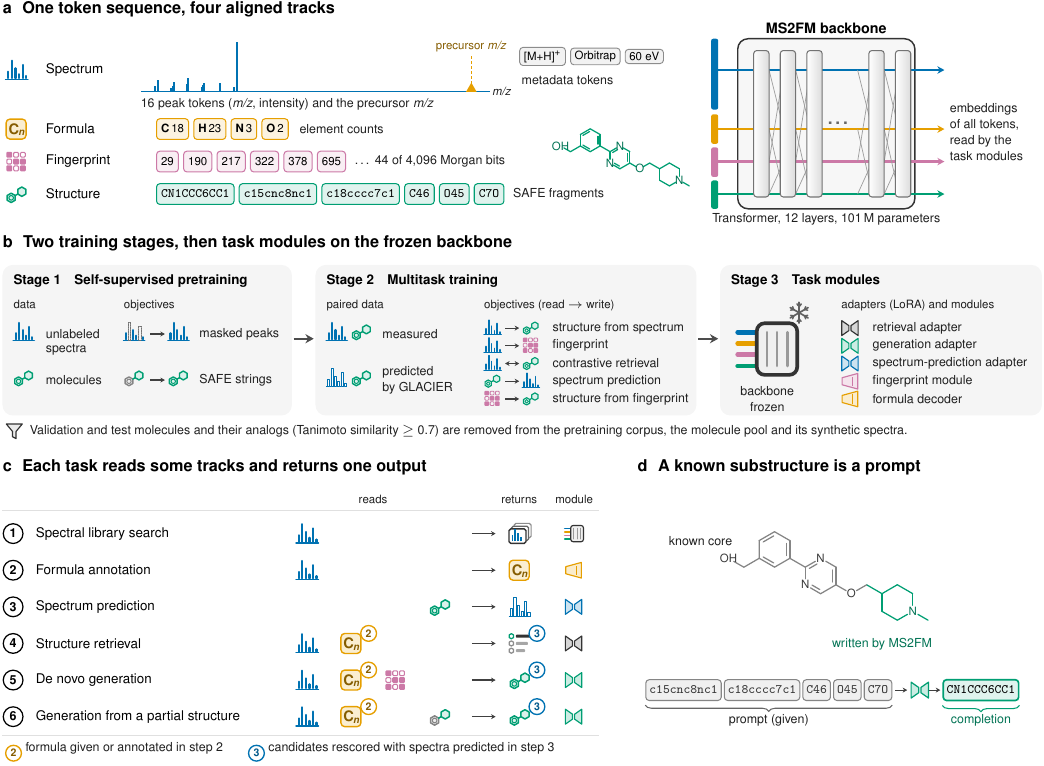}{\linewidth}{3.4in}{Figure 1}
\caption{One model for the annotation chain. (a) A MassSpecGym test spectrum and its molecule written as four aligned tracks of one token sequence: fragment peaks with the precursor \mz{} and metadata (blue), element counts of the formula (orange), the set bits of the Morgan fingerprint (purple) and the SAFE fragments of the structure (green). The tracks pass through one Transformer backbone, in which attention connects positions of different tracks. (b) Training. A self-supervised stage and a multitask stage train the backbone, and task modules are then trained on the frozen backbone. Low-rank adapters are drawn as bow ties and separate modules as trapezoids, each in the color of the track it writes, and open spectrum sticks denote predicted spectra. (c) Each task reads some tracks, shown as icons in the column of their track, and returns one output. The right column shows the module used. Numbered badges mark inputs that come from an earlier step: formula annotation (2) supplies the formula when it is unknown, and spectrum prediction (3) rescores retrieved and generated candidates. (d) A known substructure is a prompt. The given SAFE fragments (gray) are written first and the generation adapter completes the string (green). For this test molecule, MS2FM ranks the true structure first both with the formula given and with its own formula annotation.}
\label{fig:overview}
\end{figure*}

\subsection{One Model Covers the Annotation Chain}
MS2FM covers every task in Table~\ref{tab:capability} with one backbone, whereas each established tool covers one or two. Table~\ref{tab:summary} compares MS2FM with the strongest method for each step on the same test spectra, and MS2FM is ahead at every step except spectrum prediction. The following sections take the steps in the order in which an analyst uses them, because later steps build on earlier ones, as the numbered badges in Figure~\ref{fig:overview}c indicate. Per-task details and further analyses are given in the Supporting Information.

\begin{table}[tb]
\caption{Tasks Each Method Performs}
\label{tab:capability}
\centering
\small
\setlength{\tabcolsep}{3.4pt}
\renewcommand{\arraystretch}{1.25}
\begin{lrbox}{\tabbox}\begin{tabular}{@{}l l c c@{\hspace{8pt}}c c c c c@{\hspace{8pt}}c@{\hspace{8pt}}c c@{\hspace{8pt}}c c@{\hspace{8pt}}>{\columncolor{msrow}[3pt][0pt]}c@{}}
\toprule
 & Task & \rot{DreaMS} & \rot{MS2DeepScore} & \rot{SIRIUS\textsuperscript{\textit{a}}} & \rot{BUDDY} & \rot{MIST-CF} & \rot{FIDDLE} & \rot{FACET} & \rot{GLACIER} & \rot{MIST} & \rot{FLARE} & \rot{FRIGID} & \rot{MS-GPT} & \rot{\textbf{MS2FM}} \\
\midrule
\icSpec\,\icTo\,\icLib & Spectral library search & \yes & \yes & & & & & & & & & & & \yesms \\
\icSpec\,\icTo\,\icForm & Formula annotation & & & \yes & \yes & \yes & \yes & \yes & & & & & & \yesms \\
\icMol\,\icTo\,\icPred & Spectrum prediction & & & & & & & & \yes & & & & & \yesms \\
\icSpec\,\icTo\,\icRank & Structure retrieval & & & \yes & & & & & \partly & \yes & \yes & & & \yesms \\
\icSpec\,\icTo\,\icMol & De novo generation & & & & & & & & & & & \yes & \yes & \yesms \\
\icPart\,\icTo\,\icMol & Generation from a partial structure & & & & & & & & & & & \yes & \partly & \yesms \\
\bottomrule
\end{tabular}\end{lrbox}
\usebox{\tabbox}

\smallskip
\begin{minipage}{\wd\tabbox}\footnotesize
Filled circles mark tasks a method was designed for, and open circles tasks it can perform with restrictions: GLACIER ranks candidates by comparing predicted with measured spectra, and the canonical-order MS-GPT generator can only continue the beginning of a structure string. \textsuperscript{\textit{a}}SIRIUS with CSI:FingerID.
\end{minipage}
\end{table}

\begin{table}[tb]
\caption{MS2FM and the Strongest Compared Method at Each Step of Annotation}
\label{tab:summary}
\centering
\small
\setlength{\tabcolsep}{5pt}
\renewcommand{\arraystretch}{1.3}
\begin{lrbox}{\tabbox}\begin{tabular}{@{}l l l l r >{\columncolor{msrow}[5pt][0pt]}r@{}}
\toprule
 & Step & Metric & \multicolumn{2}{l}{Strongest compared method} & \textbf{MS2FM} \\
\midrule
\icSpec\,\icTo\,\icLib & Analog detection & AUROC & DreaMS & 0.867 & \textbf{0.931} \\
\icSpec\,\icTo\,\icForm & Formula, measured precursors & top-1 & FACET & 54.0 & \textbf{68.1} \\
\icMol\,\icTo\,\icPred & Spectrum prediction & cosine & GLACIER & \textbf{0.588} & 0.560 \\
\icSpec\,\icTo\,\icRank & Retrieval, formula known & hit@1 & MIST + GLACIER & 41.4 & \textbf{45.1} \\
\icSpec\,\icTo\,\icRank & Retrieval, candidates by mass & hit@1 & FLARE\textsuperscript{\textit{a}} & 43.3 & \textbf{52.3} \\
\icSpec\,\icTo\,\icMol & De novo, formula known & top-1 & FRIGID & 5.4 & \textbf{8.2} \\
\icSpec\,\icTo\,\icMol & De novo, formula unknown & top-1 & FRIGID + MIST-CF & 2.5 & \textbf{5.2} \\
\icPart\,\icTo\,\icMol & Partial structure\textsuperscript{\textit{b}} & top-1 & MS-GPT & 42.6 & \textbf{60.5} \\
\icPart\,\icTo\,\icMol & Same, formula unknown\textsuperscript{\textit{c}} & top-1 & MS-GPT & 42.6 & \textbf{58.0} \\
\icMol\,\icSpec\,\icTo\,\icRank & Suspect screening & AUROC & MIST + GLACIER & 0.922 & \textbf{0.958} \\
\bottomrule
\end{tabular}\end{lrbox}
\usebox{\tabbox}

\smallskip
\begin{minipage}{\wd\tabbox}\footnotesize
All values are for the MassSpecGym test fold, and hit@1 and top-1 accuracy are given in \%. De novo generation with a known formula follows the per-spectrum protocol (17{,}556 spectra), and the other generation rows use one spectrum per molecule. \textsuperscript{\textit{a}}FLARE annotates peaks with the true formula, whereas MS2FM uses each candidate's own formula. \textsuperscript{\textit{b}}Parent compound known, modification unknown. \textsuperscript{\textit{c}}MS2FM uses its own formula annotation, whereas the compared method is given the true formula.
\end{minipage}
\end{table}

\subsection{Spectral Embeddings Detect Structural Analogs}
\begin{figure}[tbp]
\centering
\figplace{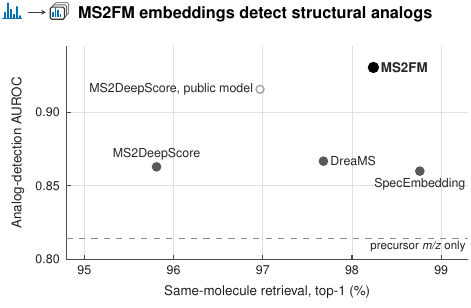}{3.33in}{2.4in}{Figure 2}
\caption{Spectral embeddings detect structural analogs. Each marker is one method: analog detection from two spectra (AUROC, vertical) against exact retrieval of spectra of the same molecule (horizontal). MS2FM is black, methods retrained or rerun on the same data are gray, and the public MS2DeepScore model, which may have seen test molecules, is open gray. The dashed line is the AUROC reached with the precursor \mz{} alone. Spec2Vec, modified cosine and spectral entropy fall below it and are listed in the Supporting Information.}
\label{fig:library}
\end{figure}

Library search is the first step of annotation and needs no formula. Figure~\ref{fig:library} compares the methods on two tasks. Given only two spectra, MS2FM's embeddings separate pairs of structurally related molecules from unrelated pairs with an AUROC of 0.931, compared with 0.867 for DreaMS and 0.863 for MS2DeepScore retrained on the same data. Modified cosine and spectral entropy reach 0.57--0.58. Exact matching of spectra of the same molecule is near ceiling for all learned methods, with SpecEmbedding slightly ahead at 98.8\%, against 98.2\% for MS2FM.

\subsection{Formula Annotation Holds on Measured Precursor Masses}
Most MassSpecGym precursor values are theoretical, so a method that relies on precursor mass accuracy looks better on this benchmark than it would on real measurements. Table~\ref{tab:formula} therefore reports formula annotation separately for theoretical, measured and perturbed precursors. The formula ranked first by MS2FM is correct for 82.2\% of all test spectra. On measured precursors it is correct for 68.1\%, compared with 54.0\% for FACET and 51.9\% for MIST-CF. On theoretical precursors it reaches 95.3\%, compared with 88.5\% for BUDDY retrained on MassSpecGym, and with 2 ppm of added error it reaches 69.3\%.

The MS2FM embedding is the main source of this accuracy. When FACET is trained on the same data with frozen MS2FM embeddings instead of its own fine-tuned DreaMS encoder, its top-1 accuracy rises from 64.5\% to 71.9\%, and the formula-scoring head and the mass-error model of MS2FM raise it further to 82.2\%. The mass-error model adapts to the mass accuracy of the data when it is estimated from the unlabeled spectra of a batch. For a single spectrum, a prior from the training fold gives 82.3\% on all spectra and 65.9\% with perturbed precursors. The formula probabilities produced here feed the next steps: retrieval when candidates are selected by mass, and generation when the formula is unknown.

\begin{table}[tbp]
\caption{Formula Annotation for Three Precursor Conditions}
\label{tab:formula}
\centering\restab
\begin{lrbox}{\tabbox}\begin{tabular}{@{}l r r r r@{}}
\toprule
 & \multicolumn{3}{c}{Recorded precursor \textit{m/z}} & \multicolumn{1}{c}{2\,ppm error} \\
\cmidrule(lr){2-4}\cmidrule(l){5-5}
Method & All & Theoretical & Measured & All \\
\midrule
FIDDLE\citep{hong2025fiddle} & 22.5 & 28.2 & 16.2 & 14.1 \\
SIRIUS\citep{duhrkop2019sirius} & 48.8 & 55.5 & 41.7 & 48.2 \\
MIST-CF\citep{goldman2024mistcf} & 53.7 & 55.4 & 51.9 & 53.5 \\
BUDDY\citep{xing2023buddy} & 61.3 & 88.5 & 32.0 & 34.2 \\
FACET\citep{che2026facet} & 64.5 & 74.1 & 54.0 & 56.0 \\
\addlinespace[3pt]
\rowcolor{msrow} MS2FM, single spectrum & \textbf{82.3} & 95.0 & \textbf{68.5} & 65.9 \\
\rowcolor{msrow} MS2FM, batch prior & 82.2 & \textbf{95.3} & 68.1 & \textbf{69.3} \\
\bottomrule
\end{tabular}
\end{lrbox}\usebox{\tabbox}\par\smallskip
  \begin{minipage}{\wd\tabbox}\footnotesize Top-1 accuracy (\%) of the formula ranked first on the MassSpecGym test fold: all 17{,}556 spectra, the 9{,}124 spectra with theoretical and the 8{,}432 with measured precursor \mz{}, and all spectra with random error of 2 ppm added to the precursor. The batch prior estimates the distribution of the mass error from all spectra of the test fold, and the single-spectrum prior takes it from the training fold.\end{minipage}
\end{table}

\subsection{Predicted Spectra Verify Candidates}
The spectrum-prediction adapter reaches a cosine similarity of 0.560 with the measured spectra, slightly below the dedicated GLACIER model at 0.588. The gap is about the same at every level of similarity to the training structures and becomes small only for the few molecules with a close training analog. Within MS2FM, predicted spectra serve as a check on candidates. They rescore the top retrieval candidates, enter the ranking of generated structures and score suspects in screening, and their contribution to each task is reported below.

\subsection{Structure Retrieval Ranks the Correct Structure First More Often}
Table~\ref{tab:retrieval} compares structure retrieval with the formula known and with candidates selected by mass. With the formula known, MS2FM ranks the correct structure first for 45.1\% of test spectra, compared with 36.4\% for the retrained MIST and 41.4\% when MIST candidates are verified with GLACIER-predicted spectra, and places it among the first five candidates for 76.7\%, against 68.6\%. CSI:FingerID reaches 37.6\% on all spectra, largely through structures it was trained on. On the 5{,}242 spectra of its training structures it reaches 69.5\%, against 42.4\% for MS2FM, and on the other 12{,}314 spectra it reaches 24.1\%, against 46.3\% for MS2FM. Published results on this benchmark, as corrected by its audit \citep{liu2026wild}, are all lower.

When candidates are selected by mass, no formula is given, and each candidate is scored with the spectrum annotated by its own formula. MS2FM then ranks the correct structure first for 52.3\% of spectra, ahead of FLARE, which annotates peaks with the true formula and reaches 43.3\%. Adding the formula probabilities from the previous step raises the rate to 60.3\%, and the correct structure is then among the first five candidates for 83.1\% of spectra and among the first 20 for 93.4\%, ahead of FLARE at every rank. Without these probabilities, FLARE places the correct structure among the first 20 candidates more often, 92.9\% against 83.4\%. The structure ranked first also fixes the formula, which is then correct for 71.5\% of spectra, 18.2 \pp{} more than when the candidate formula closest to the precursor mass is chosen.

\begin{figure*}[tbp]
\centering
\figplace{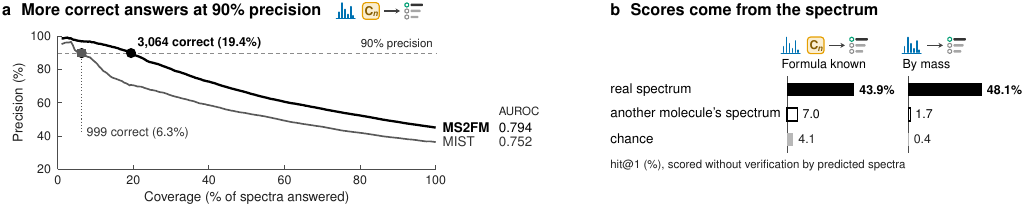}{\linewidth}{1.5in}{Figure 4}
\caption{Confidence and spectrum dependence of structure retrieval. (a) Precision of the first candidate against the fraction of spectra annotated, with the formula known and spectra ranked by confidence. The horizontal line marks 90\% precision, and the labels give the number of correct annotations retained at that precision. AUROC values refer to separating correct from incorrect first candidates. (b) Hit@1 with the original spectra, with each spectrum replaced by the spectrum of another molecule, and by chance, scored without spectrum-prediction verification.}
\label{fig:retrieval}
\end{figure*}

For an analyst, the useful quantity is how many annotations can be reported at a chosen precision. Figure~\ref{fig:retrieval}a ranks spectra by the confidence of their first candidate. At 90\% precision, MS2FM annotates 19.4\% of the test spectra and returns 3{,}064 correct structures, whereas MIST annotates 6.3\% and returns 999.

The scores come from the spectrum. In the control of Figure~\ref{fig:retrieval}b, each spectrum is replaced by the spectrum of another molecule. Hit@1 then falls from 43.9\% to 7.0\% with the formula known, where chance is 4.1\%, and from 48.1\% to 1.7\% by mass, where chance is 0.4\%. Both comparisons use scores without spectrum-prediction verification. Each part of the score contributes. The backbone embedding alone gives 34.4\%, the fingerprint module 38.0\% and both together 43.9\%, and verification with predicted spectra raises this to 45.1\%. Verification helps most when the spectrum is harder to match. It raises hit@1 from 48.1\% to 52.3\% when candidates are selected by mass and from 35.2\% to 39.1\% when every \mz{} value is shifted by 10 ppm.

The lead does not come from close relatives of the test molecules in the molecule pool. For molecules without a pool molecule within an MCES distance of 10, MS2FM ranks the correct structure first for 57.0\% of spectra against 33.3\% for MIST, and for molecules with such a relative for 43.3\% against 36.9\%. MS2FM also stays above MIST under eight perturbations of the spectrum. A systematic \mz{} shift of 10 ppm, for example, lowers its accuracy from 45.1\% to 39.1\%, and that of MIST from 36.4\% to 27.0\%. The Supporting Information gives these analyses together with results by instrument, adduct, collision energy and precursor \mz{}.

\begin{table}[tbp]
\caption{Structure Retrieval}
\label{tab:retrieval}
\centering\restab
\begin{lrbox}{\tabbox}\begin{tabular}{@{}l r r r@{}}
\toprule
Method & hit@1 & hit@5 & hit@20 \\
\midrule
\multicolumn{4}{@{}l}{\textbf{Candidates with the correct formula}} \\
MVP\citep{chen2026mvp} & 11.1\rlap{\textsuperscript{\textit{b,c}}} & 31.1 & 62.0 \\
JESTR\citep{kalia2025jestr} & 11.8\rlap{\textsuperscript{\textit{b}}} & 33.5 & 61.5 \\
FLARE\citep{chen2026flare} & 22.6 & 50.1 & 75.4 \\
GLACIER\citep{wang2026glacier} & 29.4 & 60.6 & 82.0 \\
ICEBERG\citep{goldman2024iceberg} & 36.2\rlap{\textsuperscript{\textit{b}}} & 60.7 & 78.8 \\
MIST\citep{goldman2023mist} & 36.4 & 64.0 & 82.4 \\
CSI:FingerID\citep{duhrkop2015csi} & 37.6 & 58.8 & 74.5 \\
\quad structures absent from its training data\textsuperscript{\textit{a}} & 24.1 & 47.2 & 66.8 \\
\rowcolor{msrow} \quad MS2FM on the same spectra & 46.3 & 78.3 & 91.9 \\
MIST + GLACIER\citep{goldman2023mist,wang2026glacier} & 41.4 & 68.6 & 82.4 \\
\addlinespace[3pt]
\rowcolor{msrow} MS2FM, backbone embedding only & 34.4 & 69.3 & 90.9 \\
\rowcolor{msrow} MS2FM, fingerprint module only & 38.0 & 66.9 & 85.7 \\
\rowcolor{msrow} MS2FM, both, without predicted spectra & 43.9 & 75.4 & 92.5 \\
\rowcolor{msrow} MS2FM & \textbf{45.1} & \textbf{76.7} & \textbf{92.5} \\
\midrule
\multicolumn{4}{@{}l}{\textbf{Candidates selected by mass}} \\
FLARE, formulas from BUDDY\citep{xing2023buddy} & 20.3 & 39.0 & 55.6 \\
MVP\citep{chen2026mvp} & 26.4\rlap{\textsuperscript{\textit{b,c}}} & 58.9 & 86.9 \\
MSAlign+\citep{krzakala2026msalign} & 29.5 & 59.1 & 83.1 \\
MIST + MIST-CF\citep{goldman2024mistcf} & 30.5 & 48.2 & 64.9 \\
FLARE\citep{chen2026flare}, true formula\textsuperscript{\textit{d}} & 43.3 & 75.3 & 92.9 \\
\addlinespace[3pt]
\rowcolor{msrow} MS2FM & 52.3 & 73.8 & 83.4 \\
\rowcolor{msrow} MS2FM with formula prior & \textbf{60.3} & \textbf{83.1} & \textbf{93.4} \\
\bottomrule
\end{tabular}
\end{lrbox}\usebox{\tabbox}\par\smallskip
  \begin{minipage}{\wd\tabbox}\footnotesize Hit@$k$ (\%): the fraction of the 17{,}556 MassSpecGym test spectra whose true structure is among the first $k$ candidates of the official candidate lists, with ties counted at their expected rank. \textsuperscript{\textit{a}}The 12{,}314 spectra whose structures are absent from the training data of CSI:FingerID. \textsuperscript{\textit{b}}Published value from the leaderboard corrected by the MassSpecGym audit\citep{liu2026wild}, not rerun. \textsuperscript{\textit{c}}Published value for individual spectra. The audit lists the value for consensus spectra, in which all spectra of a molecule are merged. \textsuperscript{\textit{d}}FLARE annotates peaks with the true formula, whereas MS2FM scores each candidate with the spectrum annotated by that candidate's formula.\end{minipage}
\end{table}

\subsection{De Novo Generation Works with or without a Known Formula}
When the structure is absent from candidate lists, MS2FM generates it. Table~\ref{tab:denovo} compares de novo generation with the formula known and with the formula unknown. With the formula known, the first structure generated by MS2FM is correct for 8.2\% of test spectra, compared with 5.4\% for FRIGID and 5.2\% for MS-GPT retrained on the same data. It is also closer to the true structure, with a Tanimoto similarity of 0.380 against 0.323 and an MCES distance of 14.0 against 19.4. The difference starts at sampling. Of 100 samples, 38.9 are valid structures with the correct formula (19.1 distinct), against 9.7 (8.0) for FRIGID and 7.6 (1.5) for MS-GPT. On one spectrum per molecule, ranking by Equation~\ref{eq:rerank} raises the accuracy from 4.5\% for the same samples ranked by sampling frequency to 5.5\%, mostly through the embedding and MIST similarities.

Without a known formula, MS2FM generates under the three most probable formulas from its own formula annotation and ranks the candidates as it does with a known formula. It is then correct for 5.2\% of molecules, nearly as often as with the true formula (5.5\%), and twice as often as FRIGID or MS-GPT generating under the three most probable formulas from MIST-CF (2.5\% each). It even exceeds FRIGID given the true formula, which reaches 3.5\%. With all samples ranked by frequency, as for the compared generators, the accuracy is 4.4\%, against 4.6\% with the true formula. Both the formulas and the generator contribute. Under the MIST-CF formulas and frequency ranking, the MS2FM generator reaches 3.3\%, against 2.5\% for FRIGID, and the MS2FM formulas raise it to 4.4\%. MS2FM's first formula is correct for 90.0\% of these spectra, against 50.7\% for MIST-CF. With 2 ppm of error on the precursor, MS2FM reaches 4.7\%.

\begin{table}[tbp]
\caption{De Novo Structure Generation}
\label{tab:denovo}
\centering\restab
\begin{lrbox}{\tabbox}{\setlength{\tabcolsep}{4pt}\begin{tabular}{@{}l r r r r r r@{}}
\toprule
 & \multicolumn{3}{c}{Top-1} & \multicolumn{3}{c}{Top-10} \\
\cmidrule(lr){2-4}\cmidrule(l){5-7}
Method & Accuracy\,$\uparrow$ & MCES\,$\downarrow$ & Tanimoto\,$\uparrow$ & Accuracy\,$\uparrow$ & MCES\,$\downarrow$ & Tanimoto\,$\uparrow$ \\
\midrule
\multicolumn{7}{c}{\textit{Formula known, all test spectra}} \\
\midrule
MS-GPT\citep{zhao2026msgpt} & 5.2 & 53.5 & 0.211 & 6.5 & 53.1 & 0.223 \\
FRIGID\citep{bohde2026frigid} & 5.4 & 19.4 & 0.323 & 7.6 & 18.6 & 0.354 \\
\rowcolor{msrow} MS2FM, by frequency\textsuperscript{\textit{a}} & 6.8 & 14.7 & 0.356 & 9.9 & 13.3 & 0.415 \\
\rowcolor{msrow} MS2FM & \textbf{8.2} & \textbf{14.0} & \textbf{0.380} & \textbf{10.1} & \textbf{12.8} & \textbf{0.422} \\
\midrule
\multicolumn{7}{c}{\textit{Formula known, one spectrum per molecule}} \\
\midrule
MS-GPT & 3.3 & 51.4 & 0.204 & 4.5 & 51.0 & 0.220 \\
FRIGID & 3.5 & 16.4 & 0.329 & 5.9 & 15.3 & 0.370 \\
\rowcolor{msrow} MS2FM, by frequency\textsuperscript{\textit{a}} & 4.6 & 13.1 & 0.345 & 7.5 & 11.5 & 0.411 \\
\rowcolor{msrow} MS2FM & \textbf{5.5} & \textbf{12.6} & \textbf{0.369} & \textbf{7.7} & \textbf{11.3} & \textbf{0.417} \\
\midrule
\multicolumn{7}{c}{\textit{Formula unknown, one spectrum per molecule\textsuperscript{\textit{b}}}} \\
\midrule
MIST-CF + MS-GPT & 2.5 & 50.7 & 0.167 & 3.4 & 49.8 & 0.185 \\
MIST-CF + FRIGID & 2.5 & 22.0 & 0.259 & 3.9 & 18.6 & 0.306 \\
\rowcolor{msrow} MIST-CF + MS2FM, by frequency\textsuperscript{\textit{a}} & 3.3 & 19.4 & 0.271 & 5.5 & 15.4 & 0.343 \\
\rowcolor{msrow} MS2FM, by frequency\textsuperscript{\textit{a}} & 4.4 & 15.5 & 0.325 & 7.2 & 12.1 & 0.400 \\
\rowcolor{msrow} MS2FM & \textbf{5.2} & \textbf{15.1} & \textbf{0.344} & \textbf{7.4} & \textbf{11.9} & \textbf{0.405} \\
\midrule
\multicolumn{7}{c}{\textit{Formula unknown, 2\,ppm error added to the precursor\textsuperscript{\textit{c}}}} \\
\midrule
\rowcolor{msrow} MS2FM, by frequency\textsuperscript{\textit{a}} & 3.9 & 16.9 & 0.305 & 6.5 & 13.3 & 0.377 \\
\rowcolor{msrow} MS2FM & \textbf{4.7} & \textbf{16.2} & \textbf{0.326} & \textbf{6.7} & \textbf{13.1} & \textbf{0.383} \\
\bottomrule
\end{tabular}}
\end{lrbox}\usebox{\tabbox}\par\smallskip
  \begin{minipage}{\wd\tabbox}\footnotesize Accuracy in \%. MCES distance and Tanimoto similarity between the true structure and the first candidate (Top-1) or the closest of the first ten candidates (Top-10), with an MCES distance of 100 counted when no valid structure was generated. All test spectra are the 17{,}556 spectra of the MassSpecGym test fold, and one spectrum per molecule means one spectrum for each of 2{,}948 test molecules. MS2FM ranks 50 samples conditioned on the spectrum and the fingerprint predicted by MIST and 50 conditioned on the fingerprint alone by Equation~\ref{eq:rerank}, averaged over ten draws. FRIGID ranks its samples by frequency, with ties broken by fingerprint similarity, and MS-GPT, retrained on the same data, by frequency. \textsuperscript{\textit{a}}All 100 samples conditioned on the spectrum and the fingerprint predicted by MIST, ranked by how often they were sampled. \textsuperscript{\textit{b}}Generation under the three most probable formulas annotated by MS2FM, or by MIST-CF where named, which share the 100 samples in proportion to their probabilities. The MIST-CF formulas come from a model trained with an earlier recipe, whose formula ranked first is correct for 51.0\% of all test spectra. \textsuperscript{\textit{c}}The MS2FM formulas annotated with random error of 2 ppm added to the precursor \mz{}.\end{minipage}
\end{table}

\subsection{Known Substructures Make Generation Far More Accurate}
Analysts often know part of an unknown structure: the parent compound of a drug metabolite or transformation product, a scaffold propagated from an annotated neighbor in a molecular network \citep{wang2016gnps}, or a class-defining core. MS2FM takes this knowledge as a prompt. Table~\ref{tab:partial} compares seven settings that differ in what is known. In each of them MS2FM ranks the true structure first more often than the strongest dedicated generator, for 16.3 to 69.3\% of molecules against 5.5 to 42.6\%. When the parent compound is known and one modification is not, the true structure is ranked first for 60.5\% of molecules, compared with 42.6\% for MS-GPT. When fragments covering three quarters of the heavy atoms are given, the rates are 69.3\% and 38.7\%, and when only the scaffold is known, 62.0\% and 37.7\%. The order is the same under the per-spectrum protocol, with 12.5 to 68.6\% against 3.8 to 45.9\%. Because the model writes SAFE fragments in any order, the known part need not be the beginning of the string, which limits generators that can only continue a prefix.

Metabolites and transformation products rarely come with a known formula. The known substructure helps here too, because candidate formulas must contain its atoms. Removing formulas that cannot contain the prompt raises the share of spectra whose first formula is correct from 90.0\% to 92.7--94.1\% and leaves a median of 4--17 candidate formulas instead of 50. The formula-unknown rows of Table~\ref{tab:partial} show the result of generating under the three most probable remaining formulas, with the candidates ranked as with a known formula. MS2FM then ranks the true structure first for 36.0\%, 58.0\% and 60.5\% of molecules when a prefix, the parent compound or the scaffold is known. These values are close to the 37.9\%, 60.5\% and 62.0\% reached with the true formula and above the 19.5\%, 42.6\% and 37.7\% of the strongest dedicated generator given the true formula. With 2 ppm of error added to the precursor, filtering still leaves the correct formula first for 78--85\% of spectra, and the accuracy is 34.6\%, 56.4\% and 58.5\%.

\begin{table}[tbp]
\caption{Generation from Partial Structures}
\label{tab:partial}
\centering\restab
\begin{lrbox}{\tabbox}{\setlength{\tabcolsep}{3.5pt}\renewcommand{\arraystretch}{0.97}\begin{tabular}{@{}l r r r r r r@{}}
\toprule
 & \multicolumn{3}{c}{Top-1} & \multicolumn{3}{c}{Top-10} \\
\cmidrule(lr){2-4}\cmidrule(l){5-7}
Known part and method & Accuracy\,$\uparrow$ & MCES\,$\downarrow$ & Tanimoto\,$\uparrow$ & Accuracy\,$\uparrow$ & MCES\,$\downarrow$ & Tanimoto\,$\uparrow$ \\
\midrule
\multicolumn{7}{@{}l}{Prefix, 25\,\% of heavy atoms} \\
\quad MS-GPT, shuffled order & 14.8 & 54.1 & 0.324 & 17.7 & 53.7 & 0.340 \\
\quad FRIGID & 13.6 & 18.2 & 0.482 & 18.8 & 17.2 & 0.524 \\
\rowcolor{msrow} \quad MS2FM, by frequency\textsuperscript{\textit{a}} & 21.2 & 9.0 & 0.583 & 31.3 & 7.1 & 0.669 \\
\rowcolor{msrow} \quad MS2FM & \textbf{26.4} & \textbf{6.8} & \textbf{0.640} & \textbf{40.4} & \textbf{4.8} & \textbf{0.735} \\
\multicolumn{7}{@{}l}{Prefix, 50\,\% of heavy atoms} \\
\quad MS-GPT, canonical order & 19.5 & 48.9 & 0.384 & 22.4 & 48.6 & 0.399 \\
\quad FRIGID & 13.4 & 37.5 & 0.400 & 18.0 & 36.8 & 0.431 \\
\rowcolor{msrow} \quad MS2FM, by frequency\textsuperscript{\textit{a}} & 29.3 & 7.4 & 0.662 & 42.2 & 5.4 & 0.750 \\
\rowcolor{msrow} \quad MS2FM & \textbf{37.9} & \textbf{5.0} & \textbf{0.732} & \textbf{55.5} & \textbf{3.1} & \textbf{0.827} \\
\rowcolor{msrow} \quad MS2FM, formula unknown\textsuperscript{\textit{b}} & 36.0 & 7.1 & 0.707 & 52.8 & 5.0 & 0.800 \\
\rowcolor{msrow} \quad MS2FM, formula unknown, 2\,ppm\textsuperscript{\textit{c}} & 34.6 & 8.4 & 0.687 & 49.6 & 6.4 & 0.773 \\
\multicolumn{7}{@{}l}{Prefix, 75\,\% of heavy atoms} \\
\quad MS-GPT, canonical order & 38.7 & 40.7 & 0.526 & 42.7 & 40.4 & 0.540 \\
\quad FRIGID & 18.0 & 56.6 & 0.335 & 21.4 & 56.3 & 0.351 \\
\rowcolor{msrow} \quad MS2FM, by frequency\textsuperscript{\textit{a}} & 60.3 & 3.4 & 0.852 & 75.8 & 2.3 & 0.915 \\
\rowcolor{msrow} \quad MS2FM & \textbf{69.3} & \textbf{1.8} & \textbf{0.898} & \textbf{85.9} & \textbf{0.8} & \textbf{0.958} \\
\multicolumn{7}{@{}l}{Parent compound, site given} \\
\quad MS-GPT, shuffled order & 42.6 & 35.5 & 0.574 & 46.2 & 35.4 & 0.585 \\
\quad FRIGID & 41.3 & 22.9 & 0.644 & 50.2 & 22.4 & 0.674 \\
\rowcolor{msrow} \quad MS2FM, by frequency\textsuperscript{\textit{a}} & 56.2 & 4.3 & 0.818 & 68.9 & 3.4 & 0.867 \\
\rowcolor{msrow} \quad MS2FM & \textbf{60.5} & \textbf{2.7} & \textbf{0.845} & \textbf{80.1} & \textbf{1.5} & \textbf{0.913} \\
\rowcolor{msrow} \quad MS2FM, formula unknown\textsuperscript{\textit{b}} & 58.0 & 5.4 & 0.818 & 76.3 & 4.2 & 0.882 \\
\rowcolor{msrow} \quad MS2FM, formula unknown, 2\,ppm\textsuperscript{\textit{c}} & 56.4 & 6.8 & 0.802 & 73.6 & 5.6 & 0.864 \\
\multicolumn{7}{@{}l}{Parent compound, site unknown} \\
\quad MS-GPT, shuffled order & 11.2 & 33.0 & 0.434 & 38.5 & 32.3 & 0.571 \\
\rowcolor{msrow} \quad MS2FM, by frequency\textsuperscript{\textit{a}} & 10.6 & 4.6 & 0.579 & 49.4 & 3.0 & 0.805 \\
\rowcolor{msrow} \quad MS2FM & \textbf{45.7} & \textbf{3.0} & \textbf{0.773} & \textbf{67.7} & \textbf{1.8} & \textbf{0.870} \\
\multicolumn{7}{@{}l}{Scaffold, sites given} \\
\quad MS-GPT, canonical order & 37.7 & 43.0 & 0.502 & 41.0 & 42.7 & 0.516 \\
\quad FRIGID & 18.8 & 54.4 & 0.341 & 20.9 & 54.2 & 0.354 \\
\rowcolor{msrow} \quad MS2FM, by frequency\textsuperscript{\textit{a}} & 54.5 & 4.1 & 0.811 & 68.5 & 2.9 & 0.879 \\
\rowcolor{msrow} \quad MS2FM & \textbf{62.0} & \textbf{3.1} & \textbf{0.849} & \textbf{75.7} & \textbf{2.0} & \textbf{0.912} \\
\rowcolor{msrow} \quad MS2FM, formula unknown\textsuperscript{\textit{b}} & 60.5 & 5.1 & 0.828 & 73.8 & 4.0 & 0.887 \\
\rowcolor{msrow} \quad MS2FM, formula unknown, 2\,ppm\textsuperscript{\textit{c}} & 58.5 & 6.7 & 0.808 & 70.6 & 5.7 & 0.864 \\
\multicolumn{7}{@{}l}{Scaffold, sites unknown} \\
\quad MS-GPT, shuffled order & 5.5 & 47.6 & 0.273 & 15.5 & 46.9 & 0.356 \\
\rowcolor{msrow} \quad MS2FM, by frequency\textsuperscript{\textit{a}} & 5.6 & 10.2 & 0.417 & 21.6 & 8.2 & 0.586 \\
\rowcolor{msrow} \quad MS2FM & \textbf{16.3} & \textbf{8.6} & \textbf{0.533} & \textbf{26.8} & \textbf{7.4} & \textbf{0.623} \\
\bottomrule
\end{tabular}}
\end{lrbox}\usebox{\tabbox}\par\smallskip
  \begin{minipage}{\wd\tabbox}\footnotesize One spectrum per molecule: 2{,}948 molecules, 2{,}680 for the parent compound with unknown site, and 2{,}783 and 2{,}206 for the scaffold with given and unknown sites. Metrics as in Table~\ref{tab:denovo}, with the formula known unless stated otherwise. A prefix gives the leading fragments whose share of the heavy atoms is closest to 25, 50 or 75\%, which cover 40.1, 52.5 and 75.4\% on average because fragments are indivisible. MS-GPT\citep{zhao2026msgpt} was retrained on the same data with canonical and with shuffled fragment order, only shuffled in the settings with unknown sites, and the order that ranks the true structure first more often is shown. MS-GPT ranks its samples by frequency, and FRIGID, which was not run in the settings with unknown sites, by frequency with ties broken by fingerprint similarity. MS2FM ranks 50 samples conditioned on the spectrum and the predicted fingerprint and 50 conditioned on the spectrum alone by Equation~\ref{eq:rerank}, averaged over ten draws. \textsuperscript{\textit{a}}All 100 samples conditioned on the spectrum and the predicted fingerprint, ranked by how often they were sampled. \textsuperscript{\textit{b}}Generation under the three most probable formulas annotated by MS2FM that can contain the known part, ranked as with a known formula. \textsuperscript{\textit{c}}The same with random error of 2 ppm added to the precursor \mz{} before formula annotation.\end{minipage}
\end{table}

\subsection{The Same Model Supports Screening and the Merging of Spectra}
\begin{figure*}[tbp]
\centering
\figplace{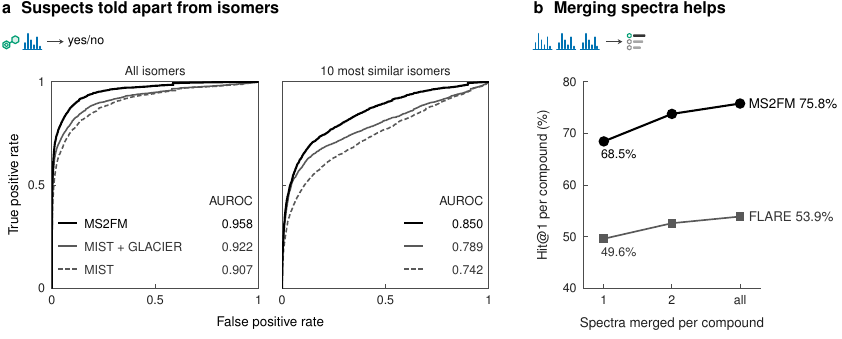}{14.2cm}{2.3in}{Figure 5}
\caption{Annotation workflows. (a) Suspect screening: receiver operating characteristic curves for telling present suspects from isomers with the same formula, with all isomers in the candidate lists as decoys (left) or only the ten isomers most similar to each present compound (right). AUROC values are given in each plot. (b) Per-compound hit@1 for candidates selected by mass when one, two or all spectra of a compound are merged, for 2{,}657 compounds with at least two spectra. Values for two spectra are means over random pairs, and FLARE annotates peaks with the true formula. MS2FM is black, baselines gray.}
\label{fig:workflows}
\end{figure*}

The steps also combine in common analytical situations. In suspect screening, the question is whether a listed compound is present, and isomers with the same formula are the hardest decoys. As Figure~\ref{fig:workflows}a shows, scoring each suspect against the spectra of its formula separates present suspects from isomeric decoys with an AUROC of 0.958 for MS2FM, compared with 0.922 for MIST + GLACIER and 0.907 for MIST. It keeps the lead when only the ten most similar decoys are used, at 0.850 against 0.789. At a false discovery rate of 5\%, recall depends on the predicted spectra and is 9.1\%, against 8.9\% for MIST + GLACIER.

An LC--MS feature often has several MS/MS spectra. In Figure~\ref{fig:workflows}b, merging them raises the share of compounds whose structure is ranked first by mass from 68.5\% to 75.8\% for MS2FM and from 49.6\% to 53.9\% for FLARE, with most of the gain coming from the second spectrum. In generation, MS2FM can score every candidate on every spectrum, so merging gains twice as much as for FRIGID, 3.1 against 1.5 \pp{}.

For compounds absent from the candidate database, retrieval alone proposes structures with a mean Tanimoto similarity of 0.418 to the true structures, against 0.384 for MIST, and generation alone reaches 0.369, against 0.328 for FRIGID. MS2FM therefore switches from retrieval to generation when its retrieval confidence is low, which gives 0.448, against 0.404 for MIST retrieval combined with FRIGID generation.

\subsection{Limitations}
All results come from the MassSpecGym benchmark, which contains only \MH{} and \MNa{} spectra measured in positive mode. Spectrum prediction does not reach the accuracy of the dedicated GLACIER model, and near isomers are separated no better than by existing methods. De novo generation finds the exact structure for only a small fraction of spectra, and like the compared generators it relies on fingerprints predicted by MIST.

\section{Conclusions}
Writing spectra, formulas, fingerprints and structures as tracks of one sequence turns the separate steps of small-molecule annotation into readings and writings of one model. Two consequences matter for analytical practice. Information learned for one step becomes available to the others, so formula annotation guides retrieval and generation, predicted spectra check candidates, and confidence estimates are informative enough to report many more annotations at a fixed precision. Prior knowledge enters directly: a parent compound or scaffold becomes a prompt, and generation from it is accurate enough to propose metabolites and transformation products of known compounds, with or without the formula. These structures remain putative annotations that require confirmation with reference standards. The main gaps are adducts and ionization modes absent from training, fragment-level spectrum prediction, and validation on real samples beyond the benchmark.

\nocite{chandrasekhar2025coconut,wishart2022hmdb,kretschmer2025coverage,li2024esp}
\setlength{\bibsep}{7pt plus 3pt minus 2pt}
\bibliography{ms2fm}

\clearpage
\setcounter{table}{0}\setcounter{figure}{0}\setcounter{equation}{0}
\renewcommand{\thetable}{S\arabic{table}}\renewcommand{\thefigure}{S\arabic{figure}}\renewcommand{\theequation}{S\arabic{equation}}
\siFloats
\SetSinglespace{1.1}\setstretch{1.1}
\begingroup\renewenvironment{tabular}[2][]{\begin{center}}{\end{center}}
\null\vskip 2em
\begin{center}
{\LARGE Supporting Information\\[4pt]
\large A Foundation Model for Small-Molecule Annotation from Tandem Mass Spectra\par}
\vskip 1.5em
{\large \lineskip .5em\begin{tabular}[t]{c}\SIauthor\end{tabular}\par}
\vskip 1em
{\large \SIdate}
\end{center}
\par\vskip 1.5em
\endgroup

\noindent This document gives the data, model, training and baselines in detail, results that complement each section of the main text, and the computational cost. Section~\ref{sec:data} defines the leakage control that applies to MS2FM and to every retrained baseline. Unless stated otherwise, all results are for the test fold of MassSpecGym. Settings, weights and checkpoints were chosen on the validation fold, each configuration was evaluated once on the test fold, and each model was trained once. Hit@$k$ and top-$k$ accuracies are given in \%, with ties counted at their expected rank and structures matched on the first block of the InChIKey. Results of ranked generation are means over ten random subsamples of the samples.

\medskip
\noindent\textbf{Contents.}
S1~Notation and terminology.
S2~Data sets and leakage control.
S3~Tokenization and model architecture.
S4~Training.
S5~Baseline configurations.
S6~Spectral library search.
S7~Formula annotation in detail.
S8~Spectrum prediction.
S9~Structure retrieval in detail.
S10~De novo generation in detail.
S11~Generation from partial structures.
S12~Confidence, suspect screening, merged spectra and compounds outside libraries.
S13~Strata, spectrum perturbations and near isomers.
S14~Computational cost and software.

\sisection{1}{Notation and Terminology}{sec:notation}

Table~\ref{tab:s-notation} defines the symbols of the main text. Tables~\ref{tab:s-terms-ml} and \ref{tab:s-terms} explain terms from machine learning and from mass spectrometry for readers who know one field better than the other.

\begin{table}[htbp]
\caption{Symbols Used in the Main Text}
\label{tab:s-notation}
\centering
\small
\begin{tabular}{@{}>{\raggedright\arraybackslash}p{3.2cm}>{\raggedright\arraybackslash}p{11.6cm}@{}}
\toprule
Symbol & Meaning \\
\midrule
$\Spec$ & measured tandem mass spectrum \\
$c$, $\hat{\Spec}_c$ & candidate structure, and the spectrum predicted for it \\
$\mathbf{e}_{\Spec}$, $\mathbf{e}_c$ & embeddings of the spectrum and of the candidate, unit vectors of dimension 512 \\
$\hat{\mathbf{b}}$, $\mathbf{b}_c$ & fingerprint predicted from the spectrum, and fingerprint of the candidate \\
$\cos(\cdot,\cdot)$ & cosine similarity \\
$z(\cdot)$ & score standardized within the candidate list of one spectrum, to mean 0 and standard deviation 1 \\
$s(c)$ & retrieval score of candidate $c$ (Equation 1 of the main text) \\
$\lambda_{\mathrm{fp}}$, $\lambda_{\mathrm{sp}}$ & weights of the fingerprint and spectrum-prediction terms of the retrieval score \\
$m$, $n(m)$ & generated structure, and the number of the 100 samples that produced it \\
$s_k(m)$, $w_k$ & ranking scores of a generated structure, and their weights \\
$r(m)$ & ranking score of a generated structure (Equation 2 of the main text) \\
\bottomrule
\end{tabular}
\end{table}

\begin{table}[htbp]
\caption{Terms from Machine Learning}
\label{tab:s-terms-ml}
\centering
\small
\begin{tabular}{@{}>{\raggedright\arraybackslash}p{3.6cm}>{\raggedright\arraybackslash}p{11.2cm}@{}}
\toprule
Term & Meaning \\
\midrule
Token & One element of the input sequence, such as a peak, an element count, a fingerprint bit or a SAFE symbol. \\
Transformer & A neural network built from attention layers, in which each token draws information from other tokens. \\
Attention mask & The rule that fixes which tokens each token may attend to. \\
Embedding & A vector that represents an input, such that similar inputs have similar vectors. \\
Self-supervised training & Training on unlabeled data by predicting hidden parts of the data. \\
Multitask training & Training one model on several objectives at the same time. \\
Low-rank adapter (LoRA) & A small set of weights added to a frozen network, written as the product of two thin matrices, that specializes the network for one task. \\
Frozen weights & Weights that are not updated during a training stage. \\
Contrastive training & Training that makes the embeddings of matching spectrum--structure pairs more similar than those of non-matching pairs. \\
Autoregressive sampling & Generating a string one token at a time, each token conditioned on those before it. \\
Validation and test folds & Data used to choose settings, and data used once for the final evaluation. \\
Hit@$k$, top-$k$ accuracy & The fraction of spectra whose true structure is among the first $k$ retrieved candidates or generated structures. \\
AUROC & Area under the receiver operating characteristic curve: the probability that a randomly chosen positive case is scored above a randomly chosen negative case. \\
\bottomrule
\end{tabular}
\end{table}

\begin{table}[htbp]
\caption{Terms from Mass Spectrometry and Structure Comparison}
\label{tab:s-terms}
\centering
\small
\begin{tabular}{@{}>{\raggedright\arraybackslash}p{3.6cm}>{\raggedright\arraybackslash}p{11.2cm}@{}}
\toprule
Term & Meaning \\
\midrule
\multicolumn{2}{@{}l}{\textit{Mass spectrometry}} \\
Tandem mass spectrum & The \mz{} values and intensities of the fragment ions produced from one isolated precursor ion (MS/MS spectrum). \\
Precursor \mz{} & The \mz{} of the ion selected for fragmentation. MassSpecGym records either a measured value or the theoretical value of the annotated formula. \\
Adduct & The charged form of the molecule, for example \MH{} (protonated) or \MNa{} (sodium adduct). \\
Collision energy & The energy used to fragment the precursor ion, which changes the fragments that appear. \\
ppm & Relative mass error in parts per million, $10^{6}\,(m_{\mathrm{measured}} - m_{\mathrm{theoretical}})/m_{\mathrm{theoretical}}$. \\
Fragment subformula & A formula assigned to a fragment peak, contained in the formula of the precursor. \\
RDBE & Ring and double-bond equivalents. A stable neutral molecule has a non-negative integer RDBE. \\
Spectral library search & Comparing a query spectrum with reference spectra of known compounds. \\
Structural analog & A molecule that differs from another by a small modification. \\
Suspect screening & Testing whether compounds on a list are present in a sample. \\
Putative annotation & A structure proposed from spectral evidence and not yet confirmed with a reference standard. \\
\addlinespace
\multicolumn{2}{@{}l}{\textit{Structures and their similarity}} \\
SAFE string & A line notation compatible with SMILES in which a molecule is written as fragments joined through numbered attachment points. \\
Morgan fingerprint & A bit vector that records the circular substructures around each atom. MS2FM uses radius 2 and 4{,}096 bits. \\
Tanimoto similarity & The number of bits set in both fingerprints divided by the number set in either. \\
MCES distance & The number of bond edits that separate two structures, computed from their maximum common edge subgraph. Smaller values mean more similar structures. \\
InChIKey first block & The first 14 characters of the InChIKey, which encode the connectivity of a structure without stereochemistry. Structures with the same first block count as the same structure. \\
\bottomrule
\end{tabular}
\end{table}

\sisection{2}{Data Sets and Leakage Control}{sec:data}

\paragraph{MassSpecGym.}
MassSpecGym version 1.5 \citep{bushuiev2024massspecgym} contains 231{,}104 positive-mode MS/MS spectra of 28{,}923 molecules. The benchmark splits the molecules into training, validation and test folds by single-linkage clustering of MCES distances, so that molecules in different folds differ by an MCES distance of at least 10. Table~\ref{tab:s-folds} gives the composition of the folds. MS2FM and every retrained baseline use the training fold as split by the benchmark. Retrieval uses the official candidate lists, which hold up to 256 structures per spectrum with the formula of the true structure or with a mass within the precursor mass window. Generation compared across methods uses one spectrum for each of the 2{,}948 test molecules whose SAFE strings have at least two fragments, and the weights of the ranking scores were chosen on 492 validation molecules. The recorded precursor \mz{} is theoretical for 9{,}124 test spectra and measured for 8{,}432, and Section~\ref{sec:formula} analyzes these values.

\begin{table}[htbp]
\caption{Composition of the MassSpecGym Folds}
\label{tab:s-folds}
\centering
\begin{lrbox}{\tabbox}\begin{tabular}{@{}l r r r@{}}
\toprule
 & Training & Validation & Test \\
\midrule
Spectra & 194{,}119 & 19{,}429 & 17{,}556 \\
Molecules & 22{,}742 & 3{,}184 & 2{,}997 \\
\addlinespace
\MH{} spectra & 166{,}479 & 14{,}692 & 14{,}066 \\
\MNa{} spectra & 27{,}640 & 4{,}737 & 3{,}490 \\
\addlinespace
Orbitrap spectra & 140{,}896 & 16{,}439 & 14{,}723 \\
QTOF spectra & 48{,}895 & 2{,}504 & 2{,}424 \\
Instrument not recorded & 4{,}328 & 486 & 409 \\
Collision energy not recorded & 92{,}510 & 9{,}454 & 7{,}394 \\
\bottomrule
\end{tabular}\end{lrbox}\usebox{\tabbox}
\end{table}

\paragraph{Unlabeled spectra.}
The self-supervised stage used 23{,}446{,}863 unlabeled spectra from GeMS \citep{bushuiev2026dreams}, mixed with spectra of the MassSpecGym training fold in a ratio of 85 to 15. GeMS spectra carry no structures and therefore cannot be filtered by structure. They enter only the reconstruction of masked peaks and are never paired with a structure.

\paragraph{Molecules.}
Self-supervised modeling of SAFE strings drew molecules from the SAFE-GPT corpus of 945 million molecules \citep{noutahi2024safe}, from natural products in COCONUT \citep{chandrasekhar2025coconut} and HMDB \citep{wishart2022hmdb}, and from the molecule pool described below. All molecules were standardized by keeping the largest fragment, neutralizing charges and removing stereochemistry, and were restricted to the elements C, H, N, O, P, S, F, Cl, Br and I, a monoisotopic mass of at most 1{,}000 Da and 3 to 70 heavy atoms. They were deduplicated and written as SAFE strings of at most 160 tokens. Natural products, pool molecules and molecules with at least 80 SAFE tokens made up 20, 30 and 15\% of each batch, and the stage processed 50 million molecules.

\paragraph{Molecule pool and synthetic spectra.}
The multitask stage paired structures with spectra predicted by the authors' GLACIER checkpoint \citep{wang2026glacier} for the 4-million-molecule set released with MassSpecGym. After parsing, the element and mass limits above and deduplication, 3{,}680{,}725 molecules remained, none of them a validation or test molecule. Removing the 67{,}705 molecules that appear in the candidate lists of validation or test spectra and the 71{,}403 analogs of validation or test molecules left 3{,}544{,}240 molecules. For each of them GLACIER predicted three \MH{} spectra, with instrument and collision energy taken from a training-fold \MH{} spectrum in each tertile of collision energy. The 10th, 50th and 90th percentiles of these energies are 10, 30 and 70 eV, and 64\% of the spectra are of Orbitrap type. This gives 10{,}632{,}717 spectra with a median of 48 peaks. For one million randomly chosen pool molecules, GLACIER also predicted one \MNa{} spectrum each, with instrument and collision energy drawn from training-fold \MNa{} spectra. In the final phase of multitask training, 76\% of the paired examples are synthetic.

\paragraph{Leakage control.}
Labeled spectra come only from the training fold of MassSpecGym. This fold is the common training set of the benchmark, so results remain comparable with those of other methods, and the benchmark separates it from the validation and test folds by an MCES distance of at least 10, a split designed to keep near-duplicate structures out of the test fold\citep{bushuiev2024massspecgym}.

Every other source of structures used in training, namely the SAFE-GPT corpus, the natural products and the molecule pool with its synthetic spectra, excludes the validation and test molecules and every molecule with a Tanimoto similarity of 0.7 or higher to one of them, computed on Morgan fingerprints of radius 2 with 2{,}048 bits (ECFP4). External data of this kind can pass information about the test set to a model in two ways. Close analogs of test structures raise the accuracy of models trained on them, and the accuracy of de novo generation increases with the similarity of the test structure to the training structures of encoder and decoder\citep{liu2026wild}. Synthetic spectra pass information when their generator was trained on test spectra or when test structures are among the augmented molecules: a MIST encoder trained with such spectra reaches a retrieval hit@1 of 47.0\%, against 40.3\% when neither is the case\citep{liu2026wild}. The audit of MassSpecGym therefore recommends excluding close analogs of test structures from external training data, for example molecules with a Tanimoto similarity of 0.7 or higher on 2{,}048-bit ECFP4 fingerprints or an MCES distance below 10, and the pretraining sets of MassSpecGym 1.5 are filtered at the same Tanimoto threshold\citep{liu2026wild}. Of the two criteria, the Tanimoto similarity can be computed for all of the more than $10^{10}$ pairs between the added molecules and the validation and test molecules, whereas each MCES distance requires solving a maximum common edge subgraph problem\citep{kretschmer2025coverage}. After filtering, test molecules have close analogs in the pool about as often as in the training fold of the benchmark. With the 4{,}096-bit fingerprints of the model, 13.0\% of the test spectra have a pool molecule with a Tanimoto similarity of 0.7 or higher, and 12.9\% have a training-fold molecule.

The molecule pool also excludes all candidates of validation and test spectra. The candidate lists are fixed, and spectra predicted for their decoys would let a model learn the decoys themselves. Both filters are stricter than that of the 4-million-molecule set released with the benchmark, which excludes only molecules within an MCES distance of 2 of the test molecules\citep{bushuiev2024massspecgym}.

The synthetic spectra were predicted with the authors' GLACIER checkpoint\citep{wang2026glacier}, whose training data contain no test spectra. Unlabeled spectra from GeMS, the source of unlabeled data that the benchmark envisages for self-supervised training\citep{bushuiev2024massspecgym}, carry no structures and enter only the reconstruction of masked peaks. Retrained baselines receive the same labeled data and, where they use them, the same synthetic spectra, and every generator receives the fingerprints of the same retrained MIST, so that differences between methods do not come from their training data. Section~\ref{sec:baselines} lists the training data of each baseline.

\paragraph{Exception and external models.}
For measured training spectra, the structures with the same formula that serve as negatives in contrastive training and in the candidate-contrastive loss of the fingerprint module were taken from their official candidate lists. These lists contain 297 test molecules, the true structures of 2{,}416 test spectra, which were therefore seen as negatives, as structures without spectra. Retraining the fingerprint module without them left its retrieval accuracy with the fingerprint alone unchanged, 37.9\% against 38.0\%. Among the compared methods that could not be retrained, the pretraining of the FRIGID decoder excluded the validation and test molecules but not their analogs, the public MS2DeepScore model may have seen test molecules, and CSI:FingerID is reported separately on the test spectra absent from its training data.

\sisection{3}{Tokenization and Model Architecture}{sec:architecture}

\paragraph{Documents and tokens.}
MS2FM reads documents, sequences of tokens that contain only the tracks a task needs. A missing track is left out of the sequence rather than masked. Table~\ref{tab:s-tokens} lists the token types and their input embeddings. Every embedding has width 768, and a segment embedding marks the track of each token. Two summary tokens, one for the spectrum and one for the structure, collect information from the other tokens through attention.

\begin{table}[htbp]
\caption{Token Types and Their Input Embeddings}
\label{tab:s-tokens}
\centering
\small
\begin{lrbox}{\tabbox}\begin{tabular}{@{}>{\raggedright\arraybackslash}p{3.3cm}>{\raggedright\arraybackslash}p{2.4cm}>{\raggedright\arraybackslash}p{9.0cm}@{}}
\toprule
Token & Number & Input embedding \\
\midrule
Spectrum and structure summary & one each & learned vector \\
Adduct, instrument, collision energy, origin & one each & lookup tables that include an unknown value; collision energy in four bins (up to 15, 15--30, 30--50 and above 50 eV); origin distinguishes measured from predicted spectra \\
Precursor & one & network applied to Fourier features of the precursor \mz{} \\
Peak & one per peak & network applied to Fourier features of the peak \mz{} and of its difference from the precursor \mz{}, and to the intensity$^a$ \\
Element count & 14 & element embedding plus a network applied to $\log(1+n)$ for the count $n$$^b$ \\
Fingerprint bit & one per set bit, up to 256 & embedding of the bit index among 4{,}096 \\
SAFE symbol & up to 160 & symbol embedding from a vocabulary of 1{,}880 symbols$^c$ plus position embedding \\
\bottomrule
\end{tabular}\end{lrbox}\usebox{\tabbox}

\smallskip
\begin{minipage}{\wd\tabbox}\footnotesize
Fourier features use 64 learnable frequencies whose initial periods are spread log-uniformly between 0.001 and 1{,}000 Da, and they are computed in double precision. $^a$When a formula is given, a network applied to the counts of the fragment subformula and of the neutral loss is added. Subformulas are assigned as in MIST\citep{goldman2023mist}, within 20 ppm and with a non-negative RDBE. During training they are removed from a whole spectrum with probability 0.3, and masked peaks never carry them. $^b$C, H, N, O, P, S, F, Cl, Br, I, B, Si, Se and As. $^c$The vocabulary of SAFE-GPT\citep{noutahi2024safe}, without its weights.
\end{minipage}
\end{table}

\paragraph{Attention masks.}
The documents of a training batch are packed end to end into micro-batches of fixed length, and each token attends only to tokens of its own document. A spectrum document holds the spectrum summary token, the metadata, the precursor, the peaks and, when known, the formula. It yields the spectral embedding and the predicted fingerprint. A structure document holds the structure summary token, the formula, the fingerprint and the SAFE string, and it yields the structural embedding. For spectrum prediction the structure document also carries the adduct, instrument and collision energy. A generation document holds the conditions, any of spectrum, metadata, formula and fingerprint, followed by the SAFE string. In a generation document the condition tokens attend only to condition tokens, and the $i$-th SAFE token attends to all condition tokens and to the SAFE tokens up to position $i$, so that the string is written one symbol at a time. All other documents use full attention.

\paragraph{Backbone and output heads.}
The backbone is a Transformer with layer normalization before each sublayer, 12 layers of width 768, 12 attention heads, a feed-forward width of 3{,}072, GELU activation and dropout 0.1, run in bfloat16 mixed precision. Its output heads are a linear layer over the 1{,}880 SAFE symbols, a two-layer network that predicts the 4{,}096 fingerprint bits from a summary token, a head that predicts the \mz{} of masked peaks as one of 1{,}100 one-dalton bins and one of 100 offsets of 0.01 Da, and projections of the two summary tokens to normalized embeddings of dimension 512, compared with a learnable temperature initialized at 0.07. The spectral embedding of the main text is the projected and normalized output of the spectrum summary token.

\paragraph{Spectrum-prediction head.}
The spectrum-prediction head distributes intensity over candidate fragment formulas of a structure. The candidates are enumerated on the molecular graph by breaking up to six bonds with a tree depth of three, with the fragmentation engine of MIST, and each fragment formula is combined with the allowed hydrogen shifts. Each candidate is turned into a query from its element counts and from Fourier features of its ion mass and its neutral-loss mass, and one cross-attention layer reads the backbone outputs of the structure document. A small network maps the result to a logit, and one additional learned query collects intensity that no candidate explains. A softmax over the candidates gives the predicted intensities, and the 100 most intense candidates form the predicted spectrum. The adapter for exact collision energies adds a projection of Fourier features of the energy, initialized to zero, to the embedding of the energy bin.

\paragraph{Adapters and separate modules.}
A low-rank adapter adds $(\alpha/r)\,\mathbf{B}\mathbf{A}$ to the query--key--value projection, the attention output projection and both feed-forward layers of every layer, with rank $r$, $\alpha=r$ and $\mathbf{B}$ initialized to zero, so that a new adapter leaves the output unchanged. Only one adapter is active at a time. The fingerprint module has the MIST architecture, a Transformer over the ten most intense subformula-annotated peaks and the precursor formula followed by a fingerprint decoder. It is initialized from the retrained MIST and reads the spectrum through its own encoder rather than through the backbone. Formula annotation uses two components on the frozen backbone. The formula decoder of FACET\citep{che2026facet} reads the spectral embedding, enumerates the formulas allowed by the element and valence constraints, including a non-negative integer RDBE, and scores all of them. The formula-scoring head is a rank-32 adapter with a two-layer scoring network that reads a spectrum document annotated with one candidate formula, whose precursor is set to the theoretical \mz{} of that formula. Table~\ref{tab:s-params} lists the sizes of all components.

\begin{table}[htbp]
\caption{Components of MS2FM and Their Sizes}
\label{tab:s-params}
\centering
\begin{lrbox}{\tabbox}\begin{tabular}{@{}l r l@{}}
\toprule
Component & Parameters (millions) & Used for \\
\midrule
Backbone with embeddings and heads & 101.2 & every task \\
Retrieval adapter (rank 32) & 4.7 & retrieval by mass \\
Spectrum-prediction adapter (rank 32) & 4.7 & verification of candidates \\
Same, with exact collision energy & 4.7 & spectrum prediction \\
Generation adapter (rank 128) & 18.9 & generation \\
Fingerprint module & 72.3 & retrieval \\
Formula decoder & 17.8 & formula annotation \\
Formula-scoring head & 4.9 & formula annotation \\
\bottomrule
\end{tabular}\end{lrbox}\usebox{\tabbox}
\end{table}

\sisection{4}{Training}{sec:training}

\paragraph{Self-supervised stage.}
The backbone was trained from random initialization for 390{,}625 steps on one GPU, each step with 128 molecules and 64 spectra. Molecules were modeled autoregressively as SAFE strings in canonical fragment order, conditioned on their formula and fingerprint. Spectra were modeled by masking 30\% of their peaks, sampled in proportion to intensity, and predicting the \mz{} of the masked peaks. A masked peak keeps its intensity, and its Fourier features are replaced by a learned mask vector. Spectra were augmented by dropping 10\% of the peaks and perturbing intensities and \mz{} values, and metadata were set to unknown with probability 0.2. The SAFE loss was weighted 0.02 per token and the peak loss 0.01. Optimization used AdamW with $\beta=(0.9, 0.98)$, weight decay 0.01, gradient clipping at 1.0, a peak learning rate of $3\times10^{-4}$ after 2{,}000 warm-up steps with cosine decay, and an exponential moving average of the weights with decay 0.999, whose final value initialized the multitask stage.

\paragraph{Multitask stage.}
Table~\ref{tab:s-multitask} lists the four consecutive phases of the multitask stage, each run on four GPUs and started from the weights of the previous phase. Each example of a batch was assigned one objective: generation of the SAFE string from the spectrum, the formula and a fingerprint; prediction of the fingerprint from the spectrum and the formula; contrastive retrieval; or spectrum prediction. Generation was autoregressive, in canonical fragment order for half of the examples and with shuffled fragments, marked by an order token, for the other half. The fingerprint in the condition was corrupted for 80\% of examples to resemble the errors of fingerprints predicted by MIST, and was exact or absent for the others. Fingerprint prediction used the loss of MIST with three auxiliary heads for folded fingerprints, used only in training. Contrastive retrieval compared each spectrum with its structure, seven structures with the same formula and the other structures of the micro-batch. The losses were weighted 0.6 for generation, 2 for fingerprint prediction, 0.5 for retrieval and 1 for spectrum prediction. In the last phase, 15\% of the examples were molecules without spectra, 30\% of them from the pool and the rest from the molecule corpus of the self-supervised stage, whose SAFE string was generated from the formula and a corrupted fingerprint, and contrastive retrieval added one positional isomer of the true structure as a negative. All phases used AdamW with cosine decay of the learning rate to $10^{-5}$ and batches of 1{,}024 examples (1{,}204 in the last phase).

\begin{table}[htbp]
\caption{Phases of the Multitask Stage}
\label{tab:s-multitask}
\centering
\small
\begin{lrbox}{\tabbox}\begin{tabular}{@{}l r l >{\raggedright\arraybackslash}p{6.6cm} >{\raggedright\arraybackslash}p{2.3cm}@{}}
\toprule
Phase & Steps & Learning rate & Objectives, measured / synthetic spectra$^a$ & Synthetic spectra \\
\midrule
1 & 120{,}000$^b$ & $2\times10^{-4}$ & retrieval 0.5, fingerprint 0.5 & \MH{}, 90\% \\
2 & 60{,}000 & $10^{-4}$ & generation 0.4 / 0.3, fingerprint 0.2 / 0.3, retrieval 0.4 / 0.4; spectrum prediction 0.3 & \MH{}, 90\% \\
3 & 100{,}000 & $10^{-4}$ & generation 0.5 / 0.45, fingerprint 0.15 / 0.2, retrieval 0.35 / 0.35, then 0.6, 0.1, 0.3 for the last 20{,}000 steps; spectrum prediction 0.2 & \MH{} and \MNa{}, 90\% \\
4 & 40{,}000 & $10^{-4}$ & as in phase 3, switching for the last 10{,}000 steps; plus molecules without spectra$^c$ & \MH{} and \MNa{}, 76\% \\
\bottomrule
\end{tabular}\end{lrbox}\usebox{\tabbox}

\smallskip
\begin{minipage}{\wd\tabbox}\footnotesize
$^a$Share of the paired examples assigned to each objective, for measured and for synthetic spectra where they differ. Spectrum prediction was trained on an additional share of the examples. $^b$The checkpoint at step 60{,}000 was selected by retrieval accuracy on 2{,}000 validation spectra. $^c$Generation of the SAFE string from the formula and the fingerprint for molecules without spectra, on 15\% of the examples, weighted 0.6.
\end{minipage}
\end{table}

\paragraph{Adapters and separate modules.}
All components of Table~\ref{tab:s-modules} were trained on the frozen backbone. The adapters and the fingerprint module used batches of 1{,}024 examples and 500 warm-up steps, and the adapters learn the objectives of the multitask stage that their task needs. The fingerprint module adds to the fingerprint loss a candidate-contrastive term: the cosine between the predicted fingerprint and the fingerprint of the true structure must exceed the cosines with up to 63 candidates of the same formula, with temperature 0.05 and weight 3. The formula decoder was trained with the training recipe of FACET\citep{che2026facet} on the spectral embeddings of the training spectra, with decoy formulas mined by auxiliary decoders. The formula-scoring head was trained on 23{,}152 training spectra, in batches of 64, each spectrum scored against the true formula and up to 15 decoys taken from the 50 best candidates of a decoder, with a softmax cross-entropy.

\begin{table}[htbp]
\caption{Training of the Adapters and Separate Modules}
\label{tab:s-modules}
\centering
\begin{lrbox}{\tabbox}\begin{tabular}{@{}l l r l@{}}
\toprule
Component & Objective & Steps & Learning rate \\
\midrule
Generation adapter, rank 128 & generation & 30{,}000 & $3\times10^{-4}$ \\
Retrieval adapter & retrieval and fingerprint prediction & 20{,}000 & $3\times10^{-4}$ \\
Spectrum-prediction adapter & spectrum prediction & 10{,}000 & $3\times10^{-4}$ \\
Same, with exact collision energy & spectrum prediction & 5{,}000$^a$ & $3\times10^{-4}$ \\
Fingerprint module$^b$ & fingerprint, candidate-contrastive & 10{,}000 & $5\times10^{-5}$ \\
Formula decoder & FACET recipe & 187{,}104 & $3\times10^{-4}$ \\
Formula-scoring head & ranking of candidate formulas & 5{,}000 & $3\times10^{-4}$ \\
\bottomrule
\end{tabular}\end{lrbox}\usebox{\tabbox}

\smallskip
\begin{minipage}{\wd\tabbox}\footnotesize
$^a$Selected on validation from a run of 10{,}000 steps. $^b$Initialized from the retrained MIST.
\end{minipage}
\end{table}

\sisection{5}{Baseline Configurations}{sec:baselines}

Tables~\ref{tab:s-baselines} and \ref{tab:s-baselines2} list every compared method, the model and training data it used and its settings. Methods that could be trained were retrained under the leakage control of Section~\ref{sec:data}, on the training fold of MassSpecGym and, where they use synthetic spectra, on the same filtered synthetic spectra as MS2FM. Methods that could not be retrained were run with the authors' code and weights on the same test spectra and the official candidate lists.

\begin{table}[htbp]
\caption{Compared Methods for Library Search and Formula Annotation}
\label{tab:s-baselines}
\centering
\small
\begin{lrbox}{\tabbox}\begin{tabular}{@{}>{\raggedright\arraybackslash}p{3.0cm}>{\raggedright\arraybackslash}p{6.2cm}>{\raggedright\arraybackslash}p{5.6cm}@{}}
\toprule
Method & Model and training data & Settings in this work \\
\midrule
\multicolumn{3}{@{}l}{\textit{Spectral library search}} \\
Modified cosine, spectral entropy\citep{li2021entropy} & no training & tolerance 0.05 Da for modified cosine \\
DreaMS\citep{bushuiev2026dreams} & authors' self-supervised, similarity and MassSpecGym models & cosine of embeddings \\
MS2DeepScore\citep{huber2021ms2deepscore} & retrained on the training fold; public model for reference & cosine of embeddings \\
Spec2Vec\citep{huber2021spec2vec}, SpecEmbedding\citep{xiong2025specembedding} & retrained on the training fold & cosine of embeddings \\
\addlinespace
\multicolumn{3}{@{}l}{\textit{Formula annotation}} \\
BUDDY\citep{xing2023buddy} & msbuddy package version 0.3.14, ranking model retrained on the training fold & candidates and features from BUDDY, four CPU cores \\
MIST-CF\citep{goldman2024mistcf} & authors' code and recipe, trained on the training fold & candidate formulas enumerated with SIRIUS and reduced by the authors' fast filter \\
SIRIUS\citep{duhrkop2019sirius} & version 6.5.4, adduct given & fragmentation-tree scoring of SIRIUS \\
FIDDLE\citep{hong2025fiddle} & authors' code, retrained on the training fold as one model with the authors' Q-TOF configuration; one model per instrument type, as released, reaches 17.9\,\% on all spectra & authors' prediction and ranking of formulas \\
FACET\citep{che2026facet} & original architecture with the DreaMS encoder fine-tuned within the model, trained on the training fold with the training recipe of the formula decoder of MS2FM & complete enumeration of candidate formulas ranked by FACET; without the scoring head and the mass-error model of MS2FM \\
\bottomrule
\end{tabular}\end{lrbox}\usebox{\tabbox}
\end{table}

\begin{table}[htbp]
\caption{Compared Methods for Structure Retrieval, Spectrum Prediction and Generation}
\label{tab:s-baselines2}
\centering
\small
\begin{lrbox}{\tabbox}\begin{tabular}{@{}>{\raggedright\arraybackslash}p{3.0cm}>{\raggedright\arraybackslash}p{6.2cm}>{\raggedright\arraybackslash}p{5.6cm}@{}}
\toprule
Method & Model and training data & Settings in this work \\
\midrule
\multicolumn{3}{@{}l}{\textit{Structure retrieval}} \\
MIST\citep{goldman2023mist} & authors' code and configuration, retrained on the training fold and the filtered synthetic spectra; hidden size 1{,}024, 4 layers, checkpoint chosen by validation fingerprint similarity & candidates ranked by the cosine between predicted and candidate fingerprints \\
MIST + GLACIER & the MIST above and the authors' GLACIER checkpoint & the 20 highest-ranked MIST candidates rescored with the cosine between predicted and measured spectra$^{a,b}$ \\
GLACIER\citep{wang2026glacier} & authors' checkpoint, as for spectrum prediction & candidates ranked by the cosine between predicted and measured spectra$^a$ \\
MIST + MIST-CF\citep{goldman2024mistcf} & the MIST above and MIST-CF of Table~\ref{tab:s-baselines} & peaks annotated with the formula ranked first by MIST-CF; candidates selected by mass ranked as for MIST \\
CSI:FingerID\citep{duhrkop2015csi,duhrkop2019sirius} & SIRIUS 6.5.4 with the remote fingerprint service, trained by its authors & custom database of the official candidates, true formula given$^c$ \\
FLARE\citep{chen2026flare} & authors' code and checkpoint & peaks annotated with the true formula, or with the formula ranked first by BUDDY \\
MSAlign\citep{krzakala2026msalign} & authors' code, trained on the official split & fused score of the authors \\
\addlinespace
\multicolumn{3}{@{}l}{\textit{Spectrum prediction}} \\
GLACIER\citep{wang2026glacier} & authors' checkpoint, trained on the MassSpecGym training fold & one intensity exponent per metric chosen on validation \\
\addlinespace
\multicolumn{3}{@{}l}{\textit{Generation}$^d$} \\
FRIGID\citep{bohde2026frigid} & authors' pretrained decoder$^e$ & structures ranked by sampling frequency, ties broken by the similarity of their fingerprint to the conditioning fingerprint \\
MS-GPT\citep{zhao2026msgpt} & authors' model and training method, trained from random initialization on 20 million molecules of the filtered corpus to write SAFE strings from formula and fingerprint, in canonical order or with half of the fragment orders shuffled & structures ranked by sampling frequency \\
\bottomrule
\end{tabular}\end{lrbox}\usebox{\tabbox}

\smallskip
\begin{minipage}{\wd\tabbox}\footnotesize
$^a$Predicted intensities were raised to the power 1.25 and compared by the MassSpecGym cosine. Spectra without a recorded collision energy were predicted at 15, 30 and 45~eV, and the highest cosine was kept. $^b$The two scores were combined after standardization within the candidate list, with a weight chosen on validation. $^c$The precursor was set to the theoretical value of the true formula and adduct. $^d$Every generator received the fingerprints predicted by the retrained MIST and drew 100 samples per spectrum within the formula. $^e$Its pretraining excluded the validation and test molecules but not their analogs.
\end{minipage}
\end{table}

\paragraph{CSI:FingerID.}
The union of the candidates of all test spectra in the official list for known formulas formed a custom structure database. SIRIUS computed the fragmentation tree of the given formula, the fingerprint and the structure ranking against this database without expanding the search, with default settings otherwise. Candidates returned by SIRIUS were matched to the official list of each spectrum by the first block of the InChIKey. Official candidates without a score were ranked last, ties were counted at their expected rank, and a spectrum without any result counted all candidates as tied. The training structures of CSI:FingerID were taken from the public list of the positive-mode predictor of its web service. The 5{,}242 test spectra whose structures share the first InChIKey block with a training structure were set apart, which leaves the 12{,}314 spectra reported as absent from its training data.

\paragraph{Reproduction of published results.}
Table~\ref{tab:s-repro} compares methods that we ran on the MassSpecGym test spectra with their published values on the same benchmark. FLARE and MS-GPT reach their published values. GLACIER, run with the authors' checkpoint, ranks the correct structure first for 29.4\,\% of the test spectra, against 39.5\,\% published. It reaches 36.5\,\% on the 10{,}162 spectra with a recorded collision energy and 19.5\,\% on the 7{,}394 spectra without one. For these spectra, a single energy of 15, 30 or 45~eV, or the mean cosine over the three energies, gives 17.1 to 18.7\,\%.

\begin{table}[htbp]
\caption{Published Values and Values Obtained in This Work}
\label{tab:s-repro}
\centering
\begin{lrbox}{\tabbox}\begin{tabular}{@{}l r r@{}}
\toprule
Method, task and metric & Published & This work \\
\midrule
\multicolumn{3}{@{}l}{FLARE, retrieval with the formula known} \\
\quad hit@1 & 22.7 & 22.6 \\
\quad hit@5 & 50.0 & 50.1 \\
\quad hit@20 & 75.2 & 75.4 \\
\multicolumn{3}{@{}l}{GLACIER, retrieval with the formula known} \\
\quad hit@1 & 39.5 & 29.4 \\
\quad hit@5 & 63.5 & 60.6 \\
\quad hit@20 & 80.5 & 82.0 \\
\multicolumn{3}{@{}l}{FLARE, retrieval by mass with the true formula} \\
\quad hit@1 & 43.2 & 43.3 \\
\multicolumn{3}{@{}l}{MIST + MIST-CF$^a$, retrieval by mass} \\
\quad hit@1 & 32.1 & 30.5 \\
\quad hit@5 & 45.3 & 48.2 \\
\quad hit@20 & 60.9 & 64.9 \\
\multicolumn{3}{@{}l}{MS-GPT$^b$, de novo generation with the formula known} \\
\quad top-1 & 10.2 & 10.3 \\
\quad top-10 & 13.2 & 13.4 \\
\bottomrule
\end{tabular}\end{lrbox}\usebox{\tabbox}

\smallskip
\begin{minipage}{\wd\tabbox}\footnotesize
Values in \%. Published values of GLACIER and MIST + MIST-CF are from the leaderboard corrected by the MassSpecGym audit\citep{liu2026wild}. $^a$Both models retrained on the training data of this work (Table~\ref{tab:s-baselines2}). $^b$The authors' released checkpoints, whose fingerprint encoder was trained with analogs of test molecules, on 2{,}000 test spectra, against version 2 of the preprint. Only MS-GPT retrained on the same data enters the comparisons of the main text.
\end{minipage}
\end{table}

\sisection{6}{Spectral Library Search}{sec:library}

Library search is evaluated on the MassSpecGym test fold, whose molecules have no close structural relatives in the training fold. Every method receives the spectrum alone, without a formula, and structural similarity is the Tanimoto similarity of 2{,}048-bit ECFP4 fingerprints. MS2FM represents a spectrum by the projected and normalized output of its spectrum summary token. Three tasks use only test spectra:
\begin{itemize}
\item T1 pairs each query spectrum with the spectra of 10 random other molecules and of the 5 structurally most similar other molecules, 74{,}903 pairs in total. It reports the Spearman correlation between spectral and structural similarity and the AUROC for detecting pairs with a Tanimoto similarity of 0.7 or higher, the analog detection of the main text.
\item T2 searches each of 17{,}216 query spectra against all other test spectra and counts how often the first hit is a spectrum of the same molecule, either among the library spectra whose precursor lies within 0.05~Da of the query precursor (filtered) or among all of them (open).
\item T3 removes the spectra of the query molecule from the library and compares the molecule of the first hit with the query molecule for 1{,}000 queries: the mean Tanimoto similarity, and the share of first hits with a similarity of 0.7 or higher among the 394 queries for which such an analog exists.
\end{itemize}
Tied scores count at their expected rank in all tasks.

Table~\ref{tab:s06-bench} lists all methods. MS2FM detects analogs better than every compared method, with an AUROC of 0.931 against 0.867 for the MassSpecGym version of DreaMS and 0.863 for MS2DeepScore retrained on the same training fold. The public MS2DeepScore model, trained on more than 500{,}000 library spectra that may include test molecules, reaches 0.916. The gain comes from training with molecules: a spectrum encoder of similar size trained only by reconstructing masked peaks of unlabeled spectra reaches 0.821, and separately trained retrieval and spectrum-prediction models without shared parameters reach 0.845. The precursor \mz{} alone already gives a Spearman correlation of 0.494, which every learned embedding only matches, so this metric says little about spectral information. In exact matching, SpecEmbedding, which is trained to place spectra of the same molecule together, is slightly ahead of MS2FM when the library is filtered by precursor mass, 98.76\% against 98.24\%, and further ahead in open search, 98.56\% against 95.17\%.

\begin{table}[htbp]
\caption{Spectrum-to-Spectrum Benchmark on the MassSpecGym Test Fold}
\label{tab:s06-bench}
\centering
\small
\begin{lrbox}{\tabbox}\begin{tabular}{@{}l c c c c c c@{}}
\toprule
 & \multicolumn{2}{c}{T1} & \multicolumn{2}{c}{T2 (\%)} & \multicolumn{2}{c}{T3} \\
\cmidrule(lr){2-3}\cmidrule(lr){4-5}\cmidrule(l){6-7}
Method & Spearman & AUROC & Filtered & Open & Tanimoto & Analogs (\%) \\
\midrule
\multicolumn{7}{@{}l}{\textit{Reference and classical similarity}} \\
Precursor \mz{} alone & 0.494 & 0.814 & -- & 92.0\textsuperscript{\textit{a}} & 0.36 & 19.04 \\
Modified cosine & 0.191 & 0.569 & 94.28 & -- & 0.26 & 32.17 \\
Spectral entropy & 0.185 & 0.584 & 97.06 & -- & 0.26 & 28.43 \\
\addlinespace
\multicolumn{7}{@{}l}{\textit{Retrained on the MassSpecGym training fold}} \\
Spec2Vec & 0.279 & 0.705 & 98.00 & 82.81 & 0.29 & 33.57 \\
SpecEmbedding & 0.395 & 0.860 & 98.76 & 98.56 & 0.24 & 23.35 \\
MS2DeepScore & 0.425 & 0.863 & 95.81 & 82.82 & 0.26 & 29.44 \\
\addlinespace
\multicolumn{7}{@{}l}{\textit{Released models}\textsuperscript{\textit{b}}} \\
Spec2Vec, public & 0.243 & 0.672 & 97.94 & 83.98 & 0.29 & 35.53 \\
DreaMS, similarity fine-tuned & 0.336 & 0.775 & 96.86 & 86.48 & 0.29 & 33.50 \\
DreaMS, self-supervised & 0.436 & 0.812 & 94.23 & 86.30 & 0.29 & 35.03 \\
DreaMS, MassSpecGym version & 0.376 & 0.867 & 97.68 & 87.24 & 0.29 & 31.22 \\
MS2DeepScore, public & 0.511 & 0.916 & 96.97 & 86.65 & 0.30 & 34.77 \\
\addlinespace
\multicolumn{7}{@{}l}{\textit{MS2FM and its variants}} \\
Masked-peak training only\textsuperscript{\textit{c}} & 0.501 & 0.821 & 96.29 & 93.13 & 0.30 & 39.34 \\
Separate task models\textsuperscript{\textit{d}} & 0.490 & 0.845 & 97.51 & 90.77 & 0.32 & 41.62 \\
Exact-match adapter\textsuperscript{\textit{e}} & 0.422 & 0.938 & 98.80 & 98.18 & 0.29 & 32.74 \\
MS2FM & 0.499 & 0.931 & 98.24 & 95.17 & 0.32 & 38.58 \\
\bottomrule
\end{tabular}\end{lrbox}\usebox{\tabbox}

\smallskip
\begin{minipage}{\wd\tabbox}\footnotesize
T2 filtered searches only library spectra within 0.05~Da of the query precursor, and the classical similarities are evaluated only in this setting. \textsuperscript{\textit{a}}Same molecule found by the closest precursor \mz{} alone. \textsuperscript{\textit{b}}Trained on external libraries that may contain test molecules, except the self-supervised DreaMS model, which saw no structures. \textsuperscript{\textit{c}}A spectrum encoder of similar size trained only by reconstructing masked peaks of unlabeled spectra. \textsuperscript{\textit{d}}Separately trained retrieval and spectrum-prediction models with the same spectrum encoder design, without shared parameters. \textsuperscript{\textit{e}}A separate adapter used only for exact matching.
\end{minipage}
\end{table}

\paragraph{Exact matching.}
Two changes close most of the gap to SpecEmbedding in exact matching without touching the embedding used elsewhere. Adding a fixed bonus of 0.5 to the score of library spectra whose precursor lies within 0.05~Da of the query, with the bonus chosen on validation spectra, raises open retrieval from 95.17\% to 97.72\% and leaves filtered retrieval unchanged. A separate exact-match adapter goes further. It is a rank-64 LoRA adapter with a projection head, trained on the frozen backbone with a supervised contrastive loss that treats other training spectra of the same molecule as positives, and its checkpoint was chosen on validation spectra. It ties SpecEmbedding in filtered retrieval, 98.80\% against 98.76\%, and remains slightly behind in open retrieval, 98.18\% against 98.56\%. Its analog-detection AUROC of 0.938 is the highest in Table~\ref{tab:s06-bench}, although its T3 analog search is below that of the backbone embedding.

\paragraph{Search in a training-fold library.}
In T4 every test spectrum is searched against the 194{,}119 spectra of the training fold, which cover 22{,}742 molecules and contain no test molecule. The molecule of the first hit is compared with the true molecule. The task is hard: the most similar library molecule has a mean Tanimoto similarity of 0.476 to the true molecule, and only 13.4\% of queries have a library analog with a similarity of 0.7 or higher. MS2Query, a dedicated analog-search tool that combines MS2DeepScore, Spec2Vec and a random forest, was retrained on the training fold in all its components and searches the same library. Table~\ref{tab:s06-t4} shows that MS2FM finds library molecules with the highest mean similarity among the methods retrained on the same data, but it rarely returns the close analog itself, 3.0\% of the queries that have one, against 7.3\% for MS2DeepScore and 8.1\% for Spec2Vec.

\begin{table}[htbp]
\caption{Analog Search against the Training-Fold Library}
\label{tab:s06-t4}
\centering
\small
\begin{lrbox}{\tabbox}\begin{tabular}{@{}l c c@{}}
\toprule
Method & Tanimoto & Close analogs (\%) \\
\midrule
\multicolumn{3}{@{}l}{\textit{Retrained on the MassSpecGym training fold}} \\
SpecEmbedding & 0.142 & 0.0 \\
MS2Query\textsuperscript{\textit{a}} & 0.143 & 2.0 \\
Spec2Vec & 0.168 & 8.1 \\
MS2DeepScore & 0.171 & 7.3 \\
\addlinespace
\multicolumn{3}{@{}l}{\textit{Released models}} \\
Spec2Vec, public & 0.166 & 8.3 \\
DreaMS, similarity fine-tuned & 0.174 & 6.3 \\
DreaMS, self-supervised & 0.180 & 6.6 \\
DreaMS, MassSpecGym version & 0.181 & 6.2 \\
MS2DeepScore, public & 0.184 & 10.9 \\
\addlinespace
MS2FM & 0.184 & 3.0 \\
\bottomrule
\end{tabular}\end{lrbox}\usebox{\tabbox}

\smallskip
\begin{minipage}{\wd\tabbox}\footnotesize
Tanimoto: mean similarity between the molecule of the first hit and the true molecule over all 17{,}556 queries. Close analogs: first hits with a similarity of 0.7 or higher, among the queries whose library contains such an analog. \textsuperscript{\textit{a}}The 1{,}202 queries that MS2Query does not answer, all with too few peaks, count as misses.
\end{minipage}
\end{table}

Library molecules can also be found through structure instead of spectral similarity, as MS2Query does with the structure annotations of its library. MS2FM predicts a fingerprint from the spectrum with an adapter trained without formulas, MIST predicts another under the formula ranked first by MS2FM (Section~\ref{sec:formula}), and the average of the two normalized fingerprints is compared with the fingerprints of the library molecules. The 100 best library molecules are then reranked by adding modified-cosine similarity between the query and their library spectra, with the weight chosen on validation queries. Table~\ref{tab:s06-t4fp} counts close analogs among the first 1, 10 and 100 library molecules. The fingerprint route raises the mean similarity of the first hit from 0.184 to 0.254--0.269. After reranking, a close analog is ranked first for 9.3\% of the queries that have one, against 7.3\% for MS2DeepScore and 8.1\% for Spec2Vec, and the mean similarity of the first hit is 0.254, against 0.171 for MS2DeepScore.

\begin{table}[htbp]
\caption{Analog Search through Predicted Fingerprints}
\label{tab:s06-t4fp}
\centering
\small
\begin{lrbox}{\tabbox}\begin{tabular}{@{}l c c c c@{}}
\toprule
 & & \multicolumn{3}{c}{Close analogs among the first $k$ (\%)} \\
\cmidrule(l){3-5}
Method & Tanimoto & $k = 1$ & $k = 10$ & $k = 100$ \\
\midrule
DreaMS, MassSpecGym version & 0.181 & 6.2 & 20.1 & 43.9 \\
MS2DeepScore, retrained & 0.171 & 7.3 & 22.7 & 46.3 \\
Spec2Vec, retrained & 0.168 & 8.1 & -- & -- \\
\addlinespace
MS2FM, spectral similarity & 0.184 & 3.0 & 5.9 & 24.9 \\
MS2FM, predicted fingerprints & 0.269 & 8.0 & 25.7 & 57.2 \\
MS2FM, predicted fingerprints, reranked & 0.254 & 9.3 & 31.2 & 57.2 \\
\bottomrule
\end{tabular}\end{lrbox}\usebox{\tabbox}

\smallskip
\begin{minipage}{\wd\tabbox}\footnotesize
Several library spectra of one molecule count once. Dashes mark values that were not computed.
\end{minipage}
\end{table}

\sisection{7}{Formula Annotation in Detail}{sec:formula}

Formula annotation was evaluated on all 17{,}556 test spectra with the adduct given, as the share of spectra whose first-ranked formula equals the true formula. Spectra are grouped by the deviation of the recorded precursor \mz{} from the theoretical \mz{} of the true formula: up to 0.1~ppm counts as theoretical (9{,}124 spectra) and above 0.1~ppm as measured (8{,}432 spectra). In the perturbed condition every precursor \mz{} was multiplied by $1 + \varepsilon \cdot 10^{-6}$ with $\varepsilon$ drawn from a normal distribution with a standard deviation of 2~ppm, the same $\varepsilon$ for every method, and no model was retrained or retuned.

\begin{figure}[h]
\centering
\includegraphics[width=3.33in]{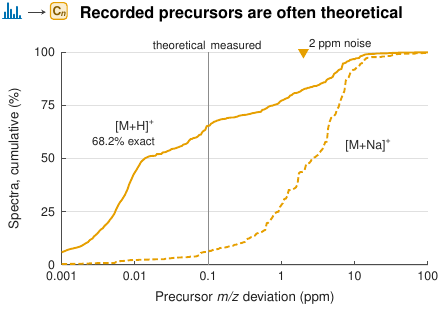}
\caption{Precursor \mz{} values in MassSpecGym are mostly theoretical. The curves show the cumulative distribution of the deviation of the recorded precursor \mz{} from the theoretical value of the true formula for \MH{} and \MNa{} test spectra. The vertical line at 0.1~ppm separates theoretical from measured precursors, and the triangle marks the standard deviation of the random error, 2~ppm, added in the perturbed condition.}
\label{fig:s07-precursor}
\end{figure}

\paragraph{Precursor values.}
Figure~\ref{fig:s07-precursor} and Table~\ref{tab:s07-precursor} show how the two kinds of precursor values are distributed over the adducts. Almost all \MNa{} precursors are measured, whereas 68.2\% of \MH{} precursors equal the theoretical value of the true formula at the recorded precision. The measured precursors of the test fold are also less accurate than those of the training fold: measured \MH{} test spectra deviate by a median of 1.83~ppm, and 31.6\% by more than 5~ppm, against 0.85~ppm and 15.3\% in the training fold. The same spectra have less accurate fragment peaks, with a median fragment error of 1.91~ppm against 0.95~ppm for \MH{} spectra with theoretical precursors. For 5{,}387 spectra the precursor \mz{} is recorded with at most two decimals, so that rounding alone allows errors of tens of ppm.

\begin{table}[htbp]
\caption{Precursor \textit{m/z} Values of the MassSpecGym Test Fold}
\label{tab:s07-precursor}
\centering
\small
\begin{lrbox}{\tabbox}\begin{tabular}{@{}l r r r r@{}}
\toprule
Adduct & Spectra & Theoretical & Measured & Median deviation (ppm) \\
\midrule
\MH{} & 14{,}066 & 8{,}919 & 5{,}147 & 0.014 \\
\MNa{} & 3{,}490 & 205 & 3{,}285 & 2.6 \\
\addlinespace
All & 17{,}556 & 9{,}124 & 8{,}432 & 0.077 \\
\bottomrule
\end{tabular}\end{lrbox}\usebox{\tabbox}

\smallskip
\begin{minipage}{\wd\tabbox}\footnotesize
Theoretical: the recorded precursor \mz{} deviates by at most 0.1~ppm from the theoretical \mz{} of the true formula. Median deviation of the recorded from the theoretical precursor \mz{} over all spectra of the adduct.
\end{minipage}
\end{table}

\paragraph{Mass-error model.}
MS2FM scores the feasible candidate formulas with the formula decoder and rescores the 50 best with the formula-scoring head and a likelihood of the precursor mass error $e$ in ppm. The error distribution is a mixture of 27 zero-centered Gaussian components,
\begin{equation}
p(e) = \sum_{j=0}^{26} w_j \, N_\delta(e; 0, \sigma_j), \qquad \sigma_j = 0.005 \cdot \sqrt{2}^{\,j}~\text{ppm},
\end{equation}
which covers scales from 0.005 to 41~ppm. Each component is averaged over the rounding interval $\delta$ of the recorded precursor, $N_\delta(e;0,\sigma) = [\Phi((e+\delta/2)/\sigma) - \Phi((e-\delta/2)/\sigma)]/\delta$, where $\Phi$ is the standard normal distribution function and $\delta$ follows from the number of recorded decimals. For a precursor recorded with two decimals the likelihood is therefore flat over the rounding interval, and the mass error has no effect. A candidate $k$ of spectrum $i$ receives the score
\begin{equation}
S_{ik} = s^{\mathrm{dec}}_{ik} + b\, s^{\mathrm{head}}_{ik} + \log p(e_{ik}),
\end{equation}
where $s^{\mathrm{dec}}$ and $s^{\mathrm{head}}$ are the scores of the decoder and the scoring head and $b = 0.3$ was chosen on validation spectra. The mass term enters with weight one, as Bayes' rule implies.

With a batch of spectra, the weights $w_j$ are estimated from the batch itself without labels. The probability that candidate $k$ is the true formula without the mass term, $q_{ik} = \mathrm{softmax}_k(s^{\mathrm{dec}}_{ik} + b\, s^{\mathrm{head}}_{ik})$, serves as a latent assignment, and expectation--maximization finds the weights that maximize $\sum_i \log \sum_k q_{ik}\, p(e_{ik})$, separately for each instrument type. For a single spectrum, the weights are a prior estimated in the same way from the errors of the true formulas of the training spectra. This prior places 82\% of the weight at scales up to 0.05~ppm for Orbitrap spectra and 76\% for QTOF spectra. Table~\ref{tab:s07-mixture} shows the weights estimated from the test fold. With the recorded precursors, most of the weight of Orbitrap and QTOF spectra falls on the narrowest components, because many precursors are theoretical. With 2~ppm of added error these components receive almost no weight, and the median scale becomes 1.81~ppm.

\begin{table}[htbp]
\caption{Mixture Weights of the Mass-Error Model Estimated from the Test Spectra}
\label{tab:s07-mixture}
\centering
\small
\begin{lrbox}{\tabbox}\begin{tabular}{@{}l l r c c c c r@{}}
\toprule
 & & & \multicolumn{4}{c}{Weight on component scales (ppm)} & \\
\cmidrule(lr){4-7}
Precursor & Instrument & Spectra & $\leq 0.05$ & 0.05--1 & 1--5 & $> 5$ & Median scale (ppm) \\
\midrule
Recorded & Orbitrap & 14{,}723 & 0.882 & 0.000 & 0.056 & 0.063 & 0.028 \\
 & QTOF & 2{,}422 & 0.727 & 0.000 & 0.264 & 0.008 & 0.028 \\
 & Unknown & 409 & 0.302 & 0.484 & 0.214 & 0.001 & 0.453 \\
\addlinespace
2~ppm error added & Orbitrap & 14{,}723 & 0.000 & 0.080 & 0.920 & 0.000 & 1.81 \\
 & QTOF & 2{,}422 & 0.002 & 0.047 & 0.930 & 0.021 & 1.81 \\
 & Unknown & 409 & 0.000 & 0.000 & 1.000 & 0.000 & 2.56 \\
\bottomrule
\end{tabular}\end{lrbox}\usebox{\tabbox}

\smallskip
\begin{minipage}{\wd\tabbox}\footnotesize
Weights of the 27 components summed over the scale ranges, estimated separately for each instrument type from all test spectra with candidate formulas (17{,}554 of 17{,}556). The median scale is the median of $\sigma_j$ under the estimated weights.
\end{minipage}
\end{table}

\paragraph{Results by subset.}
Tables~\ref{tab:s07-subsets} and \ref{tab:s07-noise} break down the accuracy by adduct, number of peaks and size of the precursor error. MS2FM is ahead of MIST-CF in every subset, most clearly on theoretical precursors and least for \MNa{} ions, sparse spectra and precursor errors of 5--10~ppm, by 8.9 to 10.1 \pp{}. Retrained BUDDY is strong when the precursor is theoretical but finds the correct formula for none of the spectra whose measured precursor deviates by more than 5~ppm. MIST-CF draws its candidates from formulas within 10~ppm of the precursor and cannot be correct beyond that. With the batch estimate and the single-spectrum prior MS2FM is nearly equally accurate on the recorded precursors. With 2~ppm of added error the batch estimate is 3.4 \pp{} more accurate, mainly on theoretical precursors, where the prior expects exact values that the perturbed data no longer contain.

\begin{table}[htbp]
\caption{Formula Annotation by Subset with the Recorded Precursor \textit{m/z}}
\label{tab:s07-subsets}
\centering
\small
\setlength{\tabcolsep}{4pt}
\begin{lrbox}{\tabbox}\begin{tabular}{@{}l r r r r r r@{}}
\toprule
 & & & & & \multicolumn{2}{c}{MS2FM} \\
\cmidrule(l){6-7}
Subset & Spectra & SIRIUS & MIST-CF & BUDDY & Single & Batch \\
\midrule
All spectra & 17{,}556 & 48.8 & 53.7 & 61.3 & 82.3 & 82.2 \\
\MH{} & 14{,}066 & 51.5 & 53.0 & 69.8 & 85.9 & 86.0 \\
\MNa{} & 3{,}490 & 38.1 & 56.7 & 27.1 & 67.4 & 66.8 \\
Theoretical precursor & 9{,}124 & 55.5 & 55.4 & 88.5 & 95.0 & 95.3 \\
Measured precursor & 8{,}432 & 41.7 & 51.9 & 32.0 & 68.5 & 68.1 \\
\quad \MH{} & 5{,}147 & 43.9 & 48.9 & 36.7 & 69.8 & 69.5 \\
\quad \MNa{} & 3{,}285 & 38.1 & 56.6 & 24.5 & 66.4 & 65.8 \\
\quad fewer than 5 peaks & 2{,}099 & 40.8 & 54.6 & 27.1 & 64.7 & 64.4 \\
\quad error 0.1--1 ppm & 2{,}726 & 55.0 & 56.0 & 64.2 & 82.7 & 82.5 \\
\quad error 1--2 ppm & 1{,}261 & 53.8 & 66.4 & 55.1 & 79.1 & 78.8 \\
\quad error 2--5 ppm & 1{,}751 & 38.8 & 52.5 & 14.3 & 63.6 & 63.6 \\
\quad error 5--10 ppm & 1{,}961 & 30.5 & 55.7 & 0.0 & 65.5 & 64.6 \\
\quad error above 10 ppm & 733 & 8.0 & 0.0 & 0.0 & 16.8 & 15.6 \\
At most two decimals & 5{,}387 & 31.1 & 47.0 & 14.8 & 60.0 & 59.9 \\
\bottomrule
\end{tabular}\end{lrbox}\usebox{\tabbox}

\smallskip
\begin{minipage}{\wd\tabbox}\footnotesize
Top-1 accuracy (\%). SIRIUS 6.5.4 with the adduct given, MIST-CF trained with the authors' recipe and BUDDY retrained on the MassSpecGym training fold. Single: mass-error weights from the training-fold prior. Batch: weights estimated from all test spectra. At most two decimals: spectra whose precursor \mz{} is recorded with at most two decimals.
\end{minipage}
\end{table}

\begin{table}[htbp]
\caption{Formula Annotation by Subset with 2~ppm of Random Error Added to the Precursor \textit{m/z}}
\label{tab:s07-noise}
\centering
\small
\begin{lrbox}{\tabbox}\begin{tabular}{@{}l r r r r r@{}}
\toprule
 & & & & \multicolumn{2}{c}{MS2FM} \\
\cmidrule(l){5-6}
Subset & Spectra & SIRIUS & MIST-CF & Single & Batch \\
\midrule
All spectra & 17{,}556 & 48.2 & 53.5 & 65.9 & 69.3 \\
\MH{} & 14{,}066 & 50.8 & 53.1 & 67.0 & 70.8 \\
\MNa{} & 3{,}490 & 38.0 & 55.2 & 61.5 & 63.4 \\
Theoretical precursor & 9{,}124 & 54.4 & 55.7 & 69.0 & 73.3 \\
Measured precursor & 8{,}432 & 41.5 & 51.2 & 62.5 & 65.1 \\
\quad \MH{} & 5{,}147 & 43.9 & 48.8 & 63.1 & 66.2 \\
\quad \MNa{} & 3{,}285 & 37.9 & 54.9 & 61.6 & 63.3 \\
\quad fewer than 5 peaks & 2{,}099 & 41.2 & 53.1 & 59.2 & 62.4 \\
\quad error 0.1--1 ppm & 2{,}726 & 55.3 & 56.1 & 68.5 & 74.2 \\
\quad error 1--2 ppm & 1{,}261 & 55.6 & 66.1 & 77.2 & 78.3 \\
\quad error 2--5 ppm & 1{,}751 & 39.2 & 51.6 & 59.6 & 60.0 \\
\quad error 5--10 ppm & 1{,}961 & 29.0 & 50.7 & 62.6 & 64.2 \\
\quad error above 10 ppm & 733 & 5.3 & 7.4 & 21.7 & 22.8 \\
At most two decimals & 5{,}387 & 30.7 & 45.9 & 58.2 & 59.2 \\
\bottomrule
\end{tabular}\end{lrbox}\usebox{\tabbox}

\smallskip
\begin{minipage}{\wd\tabbox}\footnotesize
Top-1 accuracy (\%). Subsets are defined by the recorded precursor, before the error is added. Methods as in Table~\ref{tab:s07-subsets}. Retrained BUDDY reaches 34.2\% on all spectra in this condition.
\end{minipage}
\end{table}

\paragraph{Spectrum encoder.}
Table~\ref{tab:s07-encoders} compares spectrum encoders within FACET. FACET was trained on the MassSpecGym training fold with the same data, settings and checkpoint selection, once on frozen MS2FM embeddings and once with its own DreaMS encoder fine-tuned within the model, and both rank the candidates without the formula-scoring head and the mass-error model of MS2FM. With 2~ppm of added error, both encoders receive the perturbed precursor \mz{}. MS2FM embeddings are more accurate on theoretical and on measured precursors alike. In MS2FM the candidates of the decoder are restricted to formulas with an integer ring-plus-double-bond equivalent, as required for a stable neutral molecule.

\begin{table}[h]
\caption{Spectrum Encoders within FACET}
\label{tab:s07-encoders}
\centering
\small
\begin{lrbox}{\tabbox}\begin{tabular}{@{}l r r r r@{}}
\toprule
 & \multicolumn{3}{c}{Recorded precursor \textit{m/z}} & \multicolumn{1}{c}{2\,ppm error} \\
\cmidrule(lr){2-4}\cmidrule(l){5-5}
Spectrum encoder & All & Theoretical & Measured & All \\
\midrule
DreaMS\citep{bushuiev2026dreams}, fine-tuned within the model & 64.5 & 74.1 & 54.0 & 56.0 \\
\rowcolor{msrow} MS2FM, frozen & \textbf{71.9} & \textbf{80.5} & \textbf{62.5} & \textbf{62.8} \\
\bottomrule
\end{tabular}
\end{lrbox}\usebox{\tabbox}

\smallskip
\begin{minipage}{\wd\tabbox}\footnotesize
Top-1 accuracy (\%) on the 17{,}556 test spectra and their subsets as in Table~3 of the main text, with missing predictions counted as wrong. FACET trained on the same data with each spectrum encoder, without the formula-scoring head and the mass-error model of MS2FM. The fine-tuned DreaMS encoder is the original encoder of FACET, as in Table~3 of the main text.
\end{minipage}
\end{table}

\paragraph{Compared methods.}
MIST-CF was trained on the MassSpecGym training fold with the authors' recipe for public data, which does not read the precursor mass difference. Its candidates are the formulas that SIRIUS proposes within 10~ppm, reduced to 256 by the authors' pretrained filter. A variant that also reads the precursor mass difference and uses a subpeak limit of 10 instead of 20, trained once, reaches 51.0\% on all spectra, 50.9\% on theoretical and 51.2\% on measured precursors, and 50.9\% with 2~ppm of added error. Its formulas serve as the MIST-CF formulas for generation without a known formula in Table~5 of the main text. The authors' recipe reaches 53.7\% on all spectra. The scoring model of BUDDY was retrained on the MassSpecGym training fold with BUDDY's own candidates and features, with hyperparameters chosen on validation spectra. Retraining raises its accuracy on all spectra from 55.0\% for the released model to 61.3\%.

\sisection{8}{Spectrum Prediction}{sec:forward}

Spectrum prediction was evaluated on the 9{,}954 \MH{} test spectra of 2{,}319 molecules used for the comparison with GLACIER. MS2FM predicts a probability for each candidate fragment ion of the molecule and keeps the 100 most probable ions. Three similarity measures compare predicted and measured spectra:
\begin{itemize}
\item the MassSpecGym cosine, the official metric, bins both spectra at 0.01~Da up to \mz{} 1005, sums the intensities within each bin and compares linear intensities;
\item its square-root variant compares the square roots of the binned intensities;
\item the binned cosine of the ms-pred repository, in which GLACIER was developed, uses 15{,}000 bins between 0 and 1500~Da, takes the maximum within each bin, compares square-root intensities and keeps the 100 most intense predicted bins.
\end{itemize}
For each measure, the predicted intensities of each method may be raised to a power $\gamma$ chosen on 3{,}000 validation spectra, from 1, 1.25, 1.5 and 2 for GLACIER and from 1 and 1.25 for MS2FM.

\paragraph{Two GLACIER versions and three measures.}
Table~\ref{tab:s08-metrics} compares MS2FM with the GLACIER checkpoint released by its authors and with the GLACIER version trained on MassSpecGym in the ms-pred repository. Both receive the structure, collision energy and instrument type. After tuning, the released checkpoint reaches 0.588, 0.601 and 0.650 on the three measures, against 0.553, 0.565 and 0.616 for the ms-pred version. Its raw intensities are flat, so without tuning it scores low on the square-root measure. MS2FM reaches 0.560, 0.586 and 0.627, below the tuned released checkpoint on all three measures. Spectra predicted by this checkpoint make up 90\% of the training targets of the spectrum-prediction adapter of MS2FM, yet the adapter does not reach it on measured spectra. Without the adapter, the backbone alone reaches 0.499 on the official measure.

\begin{table}[htbp]
\caption{Spectrum Prediction Measured Three Ways}
\label{tab:s08-metrics}
\centering
\small
\setlength{\tabcolsep}{4.5pt}
\begin{lrbox}{\tabbox}\begin{tabular}{@{}l c c c@{}}
\toprule
Method & \shortstack{MassSpecGym\\cosine} & \shortstack{Square-root\\cosine} & \shortstack{ms-pred\\binned cosine} \\
\midrule
\multicolumn{4}{@{}l}{\textit{GLACIER, version trained in the ms-pred repository}} \\
\quad default intensities & 0.5435 & 0.4934 & 0.5794 \\
\quad tuned exponent & 0.5525 & 0.5645 & 0.6163 \\
\multicolumn{4}{@{}l}{\textit{GLACIER, checkpoint released by the authors}} \\
\quad default intensities & 0.5799 & 0.4675 & 0.6114 \\
\quad tuned exponent & 0.5882 & 0.6006 & 0.6496 \\
\addlinespace
MS2FM, tuned exponent & 0.5599 & 0.5859 & 0.6273 \\
\bottomrule
\end{tabular}\end{lrbox}\usebox{\tabbox}

\smallskip
\begin{minipage}{\wd\tabbox}\footnotesize
Mean similarity over 9{,}954 \MH{} test spectra. Tuned: intensity exponent chosen on validation spectra for each measure, 1.25, 2 and 1.5 for both GLACIER versions. The exponent chosen for MS2FM is 1 for the official measure and 1.25 for the other two.
\end{minipage}
\end{table}

\paragraph{Exact collision energy.}
The collision energy enters MS2FM as one of four bins, (0, 15], (15, 30], (30, 50] and above 50~eV, so spectra of one molecule recorded at different energies within one bin would receive identical predictions. The adapter used for spectrum prediction therefore also receives the exact energy. Fourier features of the energy pass through a zero-initialized linear layer and are added to the embedding of the energy bin, and nothing is added when the energy is unknown. Table~\ref{tab:s08-ce} shows that the exact energy raises the official measure from 0.540 to 0.560 and improves 59.2\% of the spectra. The gain is largest for molecules recorded at several energies within one bin, but single spectra gain as well, mainly near the bin edges.

\begin{table}[htbp]
\caption{Effect of the Exact Collision Energy on Spectrum Prediction}
\label{tab:s08-ce}
\centering
\small
\begin{lrbox}{\tabbox}\begin{tabular}{@{}l r c c c@{}}
\toprule
 & & & \multicolumn{2}{c}{MS2FM, collision energy} \\
\cmidrule(l){4-5}
Spectra & Number & GLACIER & Binned & Exact \\
\midrule
All & 9{,}954 & 0.5882 & 0.5400 & 0.5599 \\
Several energies per bin\textsuperscript{\textit{a}} & 4{,}891 & 0.5576 & 0.4997 & 0.5311 \\
Other spectra & 5{,}063 & 0.6178 & 0.5789 & 0.5877 \\
\bottomrule
\end{tabular}\end{lrbox}\usebox{\tabbox}

\smallskip
\begin{minipage}{\wd\tabbox}\footnotesize
MassSpecGym cosine, with GLACIER as the tuned released checkpoint. With the exact energy, MS2FM remains below GLACIER in both groups. \textsuperscript{\textit{a}}Spectra of molecules recorded on one instrument at several energies within the same energy bin.
\end{minipage}
\end{table}

\paragraph{Structural novelty.}
Table~\ref{tab:s08-novelty} stratifies the test spectra by the maximum Tanimoto similarity of their molecule to any training molecule. The gap to GLACIER is about the same at every level of similarity below 0.7, between 0.022 and 0.033, and becomes smaller for the 71 molecules with a training analog of similarity 0.7 or higher.

\begin{table}[htbp]
\caption{Spectrum Prediction by Similarity to the Training Molecules}
\label{tab:s08-novelty}
\centering
\small
\begin{lrbox}{\tabbox}\begin{tabular}{@{}l r r c c@{}}
\toprule
Similarity to training & Spectra & Molecules & GLACIER & MS2FM \\
\midrule
below 0.3 & 1{,}752 & 371 & 0.4952 & 0.4703 \\
0.3--0.4 & 4{,}419 & 1{,}168 & 0.6236 & 0.5909 \\
0.4--0.5 & 1{,}922 & 429 & 0.5744 & 0.5462 \\
0.5--0.6 & 1{,}038 & 195 & 0.5912 & 0.5669 \\
0.6--0.7 & 472 & 85 & 0.6694 & 0.6473 \\
0.7 and above & 351 & 71 & 0.5648 & 0.5535 \\
\bottomrule
\end{tabular}\end{lrbox}\usebox{\tabbox}

\smallskip
\begin{minipage}{\wd\tabbox}\footnotesize
Similarity to training: maximum Tanimoto similarity of the test molecule to any training molecule. MassSpecGym cosine, with GLACIER as the tuned released checkpoint.
\end{minipage}
\end{table}

\paragraph{Combination with GLACIER.}
The predictions of MS2FM and GLACIER are partly complementary. For a blend, each predicted spectrum is raised to its exponent $\gamma$ and normalized on 0.01~Da bins, and the blend is $w$ times the MS2FM spectrum plus $1 - w$ times the GLACIER spectrum, with $w$ and both exponents chosen on the 3{,}000 validation spectra for each measure. Table~\ref{tab:s08-blend} shows that blending with MS2FM raises the official measure of the tuned GLACIER checkpoint from 0.5882 to 0.6063. Much of such a gain comes from averaging any two models: the GLACIER version of the ms-pred repository, which alone is about as accurate as MS2FM, adds 0.0122. MS2FM is the better partner, by 0.0059 on the official measure, 0.0155 on the square-root measure and 0.0116 on the binned measure.

\begin{table}[htbp]
\caption{Blending Predicted Spectra with the Released GLACIER Checkpoint}
\label{tab:s08-blend}
\centering
\small
\begin{lrbox}{\tabbox}\begin{tabular}{@{}l c c@{}}
\toprule
Partner of GLACIER & Partner alone & Blend \\
\midrule
GLACIER, ms-pred & 0.5525 & 0.6004 \\
MS2FM & 0.5599 & 0.6063 \\
\bottomrule
\end{tabular}\end{lrbox}\usebox{\tabbox}

\smallskip
\begin{minipage}{\wd\tabbox}\footnotesize
MassSpecGym cosine. The tuned released GLACIER checkpoint alone reaches 0.5882.
\end{minipage}
\end{table}

\sisection{9}{Structure Retrieval in Detail}{sec:retrieval}

Retrieval uses the official MassSpecGym candidate lists for all 17{,}556 test spectra. With the formula known, the candidates are structures with the correct formula. When candidates are selected by mass, they are structures within the precursor mass window, up to 256 per spectrum with a median of 253, and the true structure is always among them. True structures and candidates are standardized and canonicalized in the same way and are matched on the first 14 characters of the InChIKey. Tied scores count at their expected rank.

\paragraph{Scores and weights.}
Each score is standardized within the candidate list of a spectrum before the scores are added, as in Equation~1 of the main text. Table~\ref{tab:s09-weights} lists the weights, all chosen on the validation fold. When candidates are selected by mass, the spectrum is annotated with each candidate's own formula before its embeddings and fingerprint are computed, and the score combines two embedding similarities, one from the backbone and one from the retrieval adapter. Spectrum prediction rescores the 20 highest-ranked candidates. The formula prior adds the log-probability of each candidate's formula from formula annotation, with the distribution of the mass error estimated from all test spectra.

\begin{table}[h]
\caption{Weights of the Retrieval Score}
\label{tab:s09-weights}
\centering
\begin{lrbox}{\tabbox}\begin{tabular}{@{}l c c c c c@{}}
\toprule
 & \multicolumn{2}{c}{Embedding} & & Predicted & Formula \\
\cmidrule(lr){2-3}
Candidates & backbone & adapter\textsuperscript{\textit{a}} & Fingerprint & spectrum\textsuperscript{\textit{b}} & prior\textsuperscript{\textit{c}} \\
\midrule
Correct formula & 1 & 0 & 0.75 & 0.25 & 0 \\
Selected by mass & 0.5 & 1 & 0.5 & 0.1 & 0 \\
Same, with formula prior & 0.5 & 1 & 0.5 & 0.1 & 0.3 \\
\bottomrule
\end{tabular}\end{lrbox}\usebox{\tabbox}

\smallskip
\begin{minipage}{\wd\tabbox}\footnotesize
Every score is a cosine similarity standardized within the candidate list. \textsuperscript{\textit{a}}Embedding with the retrieval adapter switched on. \textsuperscript{\textit{b}}Cosine between the measured spectrum and the spectrum predicted for each of the 20 highest-ranked candidates. \textsuperscript{\textit{c}}Log-probability of the candidate's formula from formula annotation, not standardized.
\end{minipage}
\end{table}

\paragraph{Contribution of each score.}
Table~4 of the main text lists the parts of the score with the formula known. Table~\ref{tab:s09-mass} does the same for candidates selected by mass. Each embedding alone ranks the true structure first for about 41\% of spectra and the fingerprint module for 26.30\%. Combined, the three reach 48.10\%, and rescoring with predicted spectra brings this to 52.28\%.

\begin{table}[h]
\caption{Contribution of Each Score When Candidates Are Selected by Mass}
\label{tab:s09-mass}
\centering
\begin{lrbox}{\tabbox}\begin{tabular}{@{}l r r r@{}}
\toprule
Score & hit@1 & hit@5 & hit@20 \\
\midrule
Fingerprint module & 26.30 & 48.52 & 66.36 \\
Backbone embedding & 40.96 & 67.13 & 81.51 \\
Retrieval-adapter embedding & 41.39 & 68.79 & 82.56 \\
Backbone embedding and fingerprint module & 47.71 & 70.88 & 83.16 \\
All three & 48.10 & 71.60 & 83.36 \\
All three, rescored with predicted spectra & 52.28 & 73.84 & 83.36 \\
Same, with formula prior & 60.28 & 83.12 & 93.42 \\
\bottomrule
\end{tabular}\end{lrbox}\usebox{\tabbox}

\smallskip
\begin{minipage}{\wd\tabbox}\footnotesize
Hit@$k$ (\%) on the 17{,}556 test spectra. The weights of each combination were chosen on the validation fold. Predicted spectra rescore only the 20 highest-ranked candidates and leave hit@20 unchanged.
\end{minipage}
\end{table}

\paragraph{Rescoring with predicted spectra.}
Rescoring the 20 highest-ranked candidates with predicted spectra raises hit@1 with the formula known from 43.85\,\% to 45.12\,\%, and from 48.10\,\% to 52.28\,\% when candidates are selected by mass. It helps more when the spectrum is harder to match. When every \mz{} value is shifted by 5 or 10 ppm, rescoring raises hit@1 with the formula known from 39.76\,\% to 41.93\,\% and from 35.23\,\% to 39.12\,\%, as Table~\ref{tab:s13-perturb} shows. The same rescoring applied to MIST with spectra predicted by GLACIER raises hit@1 from 36.41\,\% to 41.44\,\%, whereas ranking the 20 MIST candidates by the GLACIER cosine alone gives 30.04\,\%. GLACIER predicts spectra at 15, 30 and 45 eV when the collision energy is not recorded, and the highest cosine is kept.

\paragraph{Comparison with the compared methods.}
MS2FM is ahead of every compared method. With candidates selected by mass, it ranks the true structure first for 52.28\,\% of spectra without the formula prior and 60.28\,\% with it, against 43.30\,\% for FLARE, which annotates peaks with the true formula. FLARE leaves out candidates with several components, a median of 233 candidates per spectrum against 253. On the candidates with the correct formula, MSAlign+ retrained with the authors' code reaches 15.66\%, and MSAlign alone 14.33\%.

\paragraph{CSI:FingerID.}
Table~\ref{tab:s09-csi} splits the comparison with CSI:FingerID. SIRIUS returned structures for 14{,}951 of the 17{,}556 spectra, 90.9\% of the \MH{} and 61.9\% of the \MNa{} spectra, and for the other spectra all candidates count as tied. CSI:FingerID leads only on the spectra of structures in its training data. Restricted to spectra with a SIRIUS result, MS2FM remains ahead on all spectra and on the spectra absent from the training data of CSI:FingerID.

\begin{table}[h]
\caption{Retrieval with the Formula Known: CSI:FingerID by Group of Spectra}
\label{tab:s09-csi}
\centering
\small\setlength{\tabcolsep}{3pt}
\begin{lrbox}{\tabbox}\begin{tabular}{@{}l r r r r@{}}
\toprule
Group & Spectra (molecules) & CSI:FingerID & MIST & MS2FM \\
\midrule
All & 17{,}556 (2{,}997) & 37.63 & 36.41 & 45.12 \\
Not in its training data & 12{,}314 (2{,}279) & 24.07 & 35.77 & 46.26 \\
In its training data & 5{,}242 (718) & 69.50 & 37.91 & 42.45 \\
\addlinespace
\MH{} & 14{,}066 (2{,}898) & 40.59 & 40.45 & 50.27 \\
\MNa{} & 3{,}490 (489) & 25.73 & 20.12 & 24.38 \\
\addlinespace
With a SIRIUS result & 14{,}951 (2{,}974) & 42.95 & 39.30 & 48.73 \\
\quad not in its training data & 10{,}120 (2{,}261) & 27.53 & 39.18 & 50.75 \\
\bottomrule
\end{tabular}\end{lrbox}\usebox{\tabbox}

\smallskip
\begin{minipage}{\wd\tabbox}\footnotesize
Hit@1 (\%) with the official candidates that have the correct formula. MIST is the retrained model.
\end{minipage}
\end{table}

\paragraph{Formula prior and the type of precursor value.}
MS2FM does not use the precursor value. With random error of 2 ppm added to every precursor, retrieval by mass gives 52.48\% against 52.28\%. The formula prior uses it, through the mass term of formula annotation. Table~\ref{tab:s09-prior} therefore splits retrieval by mass by the type of precursor value. On measured precursors the formula prior raises hit@1 by 8.29 points over MS2FM and by 6.31 points over a simpler mass likelihood, and with 2 ppm of error it adds 5.73 points on all spectra. It acts through the formula. The formula of the first-ranked structure is correct for 79.03\% of spectra with measured precursors, against 58.33\% without the prior, and for 71.96\% against 44.96\% of measured \MNa{} spectra. Against FLARE, which uses the true formula, MS2FM with the prior is ahead on measured precursors by 2.80 points and on measured \MH{} spectra by 9.62 points, and it remains behind on measured \MNa{} spectra by 7.88 points.

\begin{table}[h]
\caption{Retrieval by Mass for Three Precursor Conditions}
\label{tab:s09-prior}
\centering
\begin{lrbox}{\tabbox}\begin{tabular}{@{}l r r r r r r@{}}
\toprule
 & \multicolumn{3}{c}{Measured precursor} & & & \\
\cmidrule(lr){2-4}
Method & all & \MH{} & \MNa{} & Theoretical & All & 2 ppm error \\
\midrule
FLARE, true formula & 38.61 & 40.84 & 35.13 & 47.63 & 43.30 & -- \\
\addlinespace
MS2FM & 33.12 & 42.82 & 17.93 & 69.99 & 52.28 & 52.48 \\
MS2FM with mass likelihood\textsuperscript{\textit{a}} & 35.10 & 44.96 & 19.67 & 76.47 & 56.60 & 54.27 \\
MS2FM with formula prior & 41.41 & 50.46 & 27.25 & 77.72 & 60.28 & 58.21 \\
\bottomrule
\end{tabular}\end{lrbox}\usebox{\tabbox}

\smallskip
\begin{minipage}{\wd\tabbox}\footnotesize
Hit@1 (\%) on the 8{,}432 spectra with measured and the 9{,}124 with theoretical precursor \mz{}, on all 17{,}556 spectra, and on all spectra with random error of 2 ppm added to the precursor. \textsuperscript{\textit{a}}Each candidate formula receives $w \log p(\Delta)$, where $\Delta$ is the precursor mass error in ppm, $p$ is a kernel density estimate of the errors measured on the training fold for each instrument and adduct, and $w$ was chosen on validation spectra with measured precursors. The formula prior already contains a mass term, so the two are not combined.
\end{minipage}
\end{table}

\paragraph{Formula determined through the first-ranked structure.}
When candidates are selected by mass, the structure ranked first also fixes the formula. Table~\ref{tab:s09-formula} compares this formula with BUDDY and with two rules that ignore the spectrum. MS2FM chooses among the formulas present in the candidate list, a median of 62 per spectrum, whereas BUDDY considers all formulas, and 45\% of its first formulas lie outside the candidate formulas, 24\% with the true adduct. Part of the difference therefore comes from the candidate list. Aggregating the candidate scores by formula, the true formula is among MS2FM's first three for 83.16\% of spectra. MS2FM is ahead on both adducts, 77.73\% against 69.84\% for the retrained BUDDY on \MH{} and 46.56\% against 27.08\% on \MNa{}, and on measured precursors, 58.33\% against 31.97\%. With 2 ppm of error on the precursor, MS2FM keeps 71.60\%, whereas the candidate formula closest to the precursor \mz{} drops to 11.52\%.

\begin{table}[h]
\caption{Formula of the First-Ranked Structure When Candidates Are Selected by Mass}
\label{tab:s09-formula}
\centering
\begin{lrbox}{\tabbox}\begin{tabular}{@{}l r@{}}
\toprule
Method & Top-1 \\
\midrule
Most frequent formula among the candidates\textsuperscript{\textit{a}} & 27.71 \\
BUDDY, adduct chosen as in FLARE\textsuperscript{\textit{b}} & 44.92 \\
Candidate formula closest to the precursor \mz{}\textsuperscript{\textit{a}} & 53.30 \\
BUDDY, true adduct & 54.98 \\
BUDDY retrained on MassSpecGym, true adduct & 61.34 \\
\addlinespace
MS2FM & 71.54 \\
\bottomrule
\end{tabular}\end{lrbox}\usebox{\tabbox}

\smallskip
\begin{minipage}{\wd\tabbox}\footnotesize
Top-1 accuracy (\%) of the formula on the 17{,}556 test spectra. \textsuperscript{\textit{a}}Rules that do not use the spectrum, the second with the true adduct. \textsuperscript{\textit{b}}The more probable of the \MH{} and \MNa{} hypotheses, the procedure used by FLARE.
\end{minipage}
\end{table}

\paragraph{Spectrum-blind controls.}
Table~\ref{tab:s09-blind} removes the spectrum in two ways while keeping the candidates and the true structure. Every score falls to near chance, so the ranking comes from the spectrum rather than from preferences for particular molecules in the candidate lists. The controls use the scores without predicted spectra.

\begin{table}[h]
\caption{Hit@1 with the Spectrum Removed}
\label{tab:s09-blind}
\centering
\begin{lrbox}{\tabbox}\begin{tabular}{@{}l r r r@{}}
\toprule
Score & Original & Exchanged\textsuperscript{\textit{a}} & Same for all\textsuperscript{\textit{b}} \\
\midrule
\multicolumn{4}{@{}l}{\textit{Correct formula, chance 4.11}} \\
Backbone embedding & 34.36 & 7.13 & 8.94, 4.02 \\
Fingerprint module & 38.00 & 5.60 & 4.20, 3.81 \\
Both & 43.85 & 6.99 & 6.17, 4.23 \\
\addlinespace
\multicolumn{4}{@{}l}{\textit{Selected by mass, chance 0.43}} \\
Fingerprint module & 26.30 & 1.35 & -- \\
Backbone embedding & 40.96 & 1.49 & -- \\
Retrieval-adapter embedding & 41.39 & 1.52 & -- \\
Backbone embedding and fingerprint module & 47.71 & 1.65 & -- \\
All three & 48.10 & 1.66 & -- \\
\bottomrule
\end{tabular}\end{lrbox}\usebox{\tabbox}

\smallskip
\begin{minipage}{\wd\tabbox}\footnotesize
Hit@1 (\%) on the 17{,}556 test spectra. Chance is the mean over spectra of one divided by the number of candidates. \textsuperscript{\textit{a}}Each spectrum replaced by the spectrum of another molecule. \textsuperscript{\textit{b}}Every spectrum replaced by one fixed spectrum, for two different choices of that spectrum.
\end{minipage}
\end{table}

\paragraph{Order of the candidate lists.}
The order of the official candidate file carries information. Taking the candidates with the correct formula in file order, without the spectrum, ranks the true structure first for 49.98\% of spectra\citep{liu2026wild}. MS2FM does not use this order, and ties are counted at their expected rank rather than broken by position. The audit of MassSpecGym also describes a shortcut in which true structures and decoys differed in how their SMILES strings were written. It does not apply here, because every structure is standardized and canonicalized in the same way before scoring.

\paragraph{Published values.}
Table~4 of the main text lists published values that use the official split, candidates and individual spectra. Table~\ref{tab:s09-published} lists further published values and the settings that set them apart.

\begin{table}[h]
\caption{Further Published Retrieval Results}
\label{tab:s09-published}
\centering
\small\setlength{\tabcolsep}{4pt}
\begin{lrbox}{\tabbox}\begin{tabular}{@{}l r l >{\raggedright\arraybackslash}p{6.2cm}@{}}
\toprule
Method & hit@1 & Source & Setting \\
\midrule
\multicolumn{4}{@{}l}{\textit{Correct formula}} \\
Random order & 3.06 & audit\citep{liu2026wild} & \\
Order by number of stereocenters & 4.88 & audit & spectrum not used \\
MVP\citep{chen2026mvp} & 13.96 & audit & consensus spectra, all spectra of a molecule merged \\
SIRIUS & 19.0 & MVP\citep{chen2026mvp} & 10.41 on the 12{,}314 spectra absent from its training data \\
FLARE\citep{chen2026flare} & 22.57 & this work & authors' checkpoint, rerun on the same spectra \\
MIST 4M-aug\citep{goldman2023mist} & 40.31 & audit & trained with spectra predicted for a pool not filtered for test analogs \\
Order of the candidate file & 49.98 & audit & spectrum not used \\
\addlinespace
\multicolumn{4}{@{}l}{\textit{Selected by mass}} \\
ESP\citep{li2024esp} & 10.71 & MVP & \\
MIST, no formula & 14.64 & MVP & \\
JESTR\citep{kalia2025jestr} & 15.13 & MVP & \\
MSAlign\citep{krzakala2026msalign} & 19.0 & MSAlign & own candidates, mean over two MCES splits, 18.94 when rerun \\
MSAlign+ & 30.8 & MSAlign & same setting, 31.21 when rerun \\
MVP & 36.0 & MVP & consensus spectra \\
FLARE & 43.15 & FLARE & true formula, 43.30 when rerun on the same spectra \\
MIST, true-formula filter & 52.84 & audit & candidates filtered by the true formula, random order 12.98 \\
\bottomrule
\end{tabular}\end{lrbox}\usebox{\tabbox}

\smallskip
\begin{minipage}{\wd\tabbox}\footnotesize
Hit@1 (\%) as printed in the source. On the official candidates and split, MSAlign+ reaches 29.51\%, as listed in Table~4 of the main text.
\end{minipage}
\end{table}

\sisection{10}{De Novo Generation in Detail}{sec:denovo}

\paragraph{Protocols.}
Under the per-spectrum protocol of MassSpecGym, each of the 17{,}556 test spectra is processed separately with its own predicted fingerprint, and accuracies are averaged over spectra. Comparisons of settings and generation without a known formula use one spectrum for each of 2{,}948 test molecules, those whose SAFE string has at least two fragments so that every partial-structure prompt can be built. Design choices were made on a fixed subset of 491 of these molecules, and the ranking weights were chosen on 492 validation molecules. Every method draws 100 samples per spectrum, invalid samples count toward this budget, and structures are matched on the first 14 characters of the InChIKey. The Tanimoto similarity uses 2{,}048-bit Morgan fingerprints of radius 2, and the MCES distance is the myopic MCES with threshold 15, set to 100 when no valid structure was generated.

\paragraph{Sampling and ranking.}
MS2FM samples with the rank-128 generation adapter at temperature 0.7 under two conditions: the spectrum, the formula and the fingerprint predicted by MIST, or the formula and the MIST fingerprint without the spectrum. The predicted fingerprint is binarized at 20 probability thresholds, and the samples are spread over the thresholds. Each condition generates 100 samples, and each of ten draws takes 50 from each condition, so that every ranking uses 100 samples. Distinct structures are ranked by Equation~2 of the main text. In every draw the four weights are chosen on the validation molecules from the grid \{0, 0.25, 0.5, 1, 2, 3\}, and reported values are means over the ten draws. FRIGID ranks its samples by frequency and then by fingerprint similarity, and MS-GPT ranks by frequency.

\paragraph{Per-spectrum protocol.}
Table~5 of the main text gives all metrics under the per-spectrum protocol, and Table~\ref{tab:s10-groups} splits top-1 accuracy by groups of spectra. Over all spectra MS2FM reaches 8.23\,\% against 5.41\,\% for FRIGID, and over the first spectrum of each molecule 5.64\,\% against 3.70\,\%, because molecules with many spectra are mostly measured as \MH{} ions, for which MS2FM is furthest ahead. All generators rarely find the structure from \MNa{} spectra.

\begin{table}[h]
\caption{Top-1 Accuracy under the Per-Spectrum Protocol by Group of Spectra}
\label{tab:s10-groups}
\centering
\small\setlength{\tabcolsep}{4pt}
\begin{lrbox}{\tabbox}\begin{tabular}{@{}l r r r r@{}}
\toprule
Spectra & Number (molecules) & MS-GPT & FRIGID & MS2FM \\
\midrule
All test spectra & 17{,}556 (2{,}997) & 5.20 & 5.41 & 8.23 \\
Of the 2{,}948 molecules & 17{,}388 (2{,}948) & 5.23 & 5.39 & 8.25 \\
Of single-fragment molecules & 168 (49) & 2.38 & 7.74 & 6.90 \\
First of each molecule & 2{,}948 (2{,}948) & 3.12 & 3.70 & 5.64 \\
Mean per molecule & (2{,}997) & 3.29 & 4.01 & 5.61 \\
\addlinespace
\MH{} & 14{,}066 (2{,}898) & 6.37 & 6.70 & 10.00 \\
\MNa{} & 3{,}490 (489) & 0.49 & 0.23 & 1.12 \\
\addlinespace
Orbitrap & 14{,}723 (2{,}652) & 4.47 & 4.70 & 7.06 \\
QTOF & 2{,}424 (612) & 9.98 & 10.35 & 16.04 \\
Other instruments & 409 (300) & 3.18 & 1.71 & 4.21 \\
\bottomrule
\end{tabular}\end{lrbox}\usebox{\tabbox}

\smallskip
\begin{minipage}{\wd\tabbox}\footnotesize
Top-1 accuracy (\%), with the formula known and 100 samples per spectrum. Single-fragment molecules have a SAFE string of one fragment. MS2FM values are means over ten draws.
\end{minipage}
\end{table}

\paragraph{Contribution of the ranking scores.}
Table~\ref{tab:s10-ranking} adds the scores of Equation~2 one by one on one spectrum per molecule. The true structure is among the 100 samples for 7.77\% of molecules. Ranked by frequency alone, MS2FM already places it first for 4.46\%, against 3.53\% for FRIGID. The embedding and fingerprint similarities and the similarity to the MIST fingerprint add most, predicted spectra add little on their own, and all four scores together reach 5.47\%. On the 491-molecule subset used for design, MS2FM reaches 6.15\%, FRIGID 4.89\% and MS-GPT 4.28\%.

\begin{table}[h]
\caption{Contribution of the Ranking Scores to De Novo Generation}
\label{tab:s10-ranking}
\centering
\small\setlength{\tabcolsep}{4pt}
\begin{lrbox}{\tabbox}\begin{tabular}{@{}l r r r@{}}
\toprule
Ranking of the MS2FM samples & Top-1 & Top-10 & Validation\textsuperscript{\textit{a}} \\
\midrule
By frequency & 4.46 & 7.31 & 6.93 \\
\quad + predicted spectra & 4.49 & 7.61 & 7.24 \\
\quad + embedding and fingerprint\textsuperscript{\textit{b}} & 4.96 & 7.73 & 8.03 \\
\quad + both & 5.00 & 7.74 & 8.25 \\
\quad + embedding, fingerprint, predicted spectra\textsuperscript{\textit{c}} & 4.98 & 7.74 & 8.46 \\
\quad + MIST fingerprint & 5.17 & 7.62 & 8.80 \\
\quad all four scores (Equation 2) & 5.47 & 7.74 & 9.88 \\
\bottomrule
\end{tabular}\end{lrbox}\usebox{\tabbox}

\smallskip
\begin{minipage}{\wd\tabbox}\footnotesize
Top-$k$ accuracy (\%) of MS2FM on one spectrum for each of 2{,}948 test molecules with the formula known, as means over ten draws of 50 + 50 samples. Each row adds scores to the sampling frequency. \textsuperscript{\textit{a}}Top-1 accuracy on the 492 validation molecules at the weights chosen there. \textsuperscript{\textit{b}}One combined score, the embedding similarity plus 0.25 times the similarity of the predicted fingerprint. \textsuperscript{\textit{c}}Each with its own weight.
\end{minipage}
\end{table}

\paragraph{Design analysis.}
Table~\ref{tab:s10-rank} compares the rank of the generation adapter and the depth of the backbone on the design subset, with samples ranked by frequency. Rank 128 improves on rank 32, and neither rank 256 nor a 24-layer backbone improves further. After ranking with the four scores, the 12-layer backbone with the rank-128 adapter reaches 6.15\% and the 24-layer backbone with the same adapter 6.03\%, although the 24-layer backbone was trained for 30{,}000 more steps and costs 1.7 to 1.9 times as much at inference.

\begin{table}[h]
\caption{Generation Adapter Rank and Backbone Depth}
\label{tab:s10-rank}
\centering
\begin{lrbox}{\tabbox}\begin{tabular}{@{}l r r r r r r@{}}
\toprule
 & \multicolumn{4}{c}{12 layers} & \multicolumn{2}{c}{24 layers} \\
\cmidrule(lr){2-5}\cmidrule(l){6-7}
Condition & no adapter & rank 32 & rank 128 & rank 256 & no adapter & rank 128 \\
\midrule
Spectrum and fingerprint & 3.5 & 4.3 & 5.1 & 4.9 & 4.5 & 5.1 \\
Fingerprint only & 4.7 & 4.5 & 5.1 & 4.7 & 4.3 & 4.7 \\
\bottomrule
\end{tabular}\end{lrbox}\usebox{\tabbox}

\smallskip
\begin{minipage}{\wd\tabbox}\footnotesize
Top-1 accuracy (\%) on the 491-molecule design subset with the formula known, 100 samples per molecule from one condition, ranked by frequency. One molecule corresponds to 0.20 \pp{}.
\end{minipage}
\end{table}

Table~\ref{tab:s10-sampling} compares sampling alternatives with the rank-32 adapter. A temperature of 1.0 instead of 0.7 enlarges the pool of samples but does not raise top-1 accuracy after ranking, 5.76\% against 5.78\%. Prompts built from retrieved structures replace half of the samples. The MIST fingerprint retrieves the five most similar molecules from the leakage-controlled pool of 3.54 million molecules, and each of them, with one terminal fragment removed or with only its ring fragments kept, becomes a prompt, about ten prompts per test molecule. Against the same budget without such prompts, the change in top-1 accuracy is +0.12 points at temperature 1.0 and $-$0.06 points at 0.7. The Murcko scaffold of 44\% of the test molecules occurs in the pool, but for only 14\% is it among the ten formula-compatible scaffolds retrieved, and each prompt receives only about five samples.

\begin{table}[h]
\caption{Sampling Alternatives}
\label{tab:s10-sampling}
\centering
\begin{lrbox}{\tabbox}\begin{tabular}{@{}l r r r@{}}
\toprule
Samples per condition & Top-1 & Top-10 & Pool hit \\
\midrule
50 + 50, temperature 0.7 & 5.78 & 7.90 & 7.90 \\
50 + 50, temperature 1.0 & 5.76 & 8.45 & 8.49 \\
25 + 25 at 0.7, 50 from retrieved prompts & 5.72 & 8.07 & 8.07 \\
25 + 25 at 1.0, 50 from retrieved prompts & 5.89 & 8.35 & 8.35 \\
\bottomrule
\end{tabular}\end{lrbox}\usebox{\tabbox}

\smallskip
\begin{minipage}{\wd\tabbox}\footnotesize
Accuracy (\%) on the 491-molecule design subset with the formula known, 100 samples per molecule, the rank-32 generation adapter, ranking by the embedding, MIST and predicted-spectrum scores, and means over ten draws. The pool hit is the share of molecules whose true structure is among the samples.
\end{minipage}
\end{table}

Two further changes do not help. With the backbone alone and the spectrum and fingerprint condition, grammar-constrained decoding raises the share of valid samples from 34.2\% to 41.1\% and nearly removes syntax errors, from 41.0\% to 0.9\% of samples, but 35.6\% of samples then reach the length limit unfinished, and the pool hit falls from 8.15\% to 7.94\%. Samples conditioned on the spectrum alone, without a fingerprint, contain the true structure for only 2.24\% of molecules, so no samples are given to that condition.

\paragraph{Generation without a known formula.}
MS2FM annotates the formula of each spectrum on its own, with the single-spectrum prior, and generates under the three most probable formulas. The formulas share the 100 samples in proportion to their probabilities, with at least 10 each, and MIST predicts the fingerprint under each formula. Candidates from all three formulas are ranked together as with a known formula. The compared generators receive the three most probable formulas from MIST-CF, with the samples divided in the same way, and rank as they do with a known formula. This MIST-CF model was trained on the training fold with an earlier recipe that reads the precursor mass difference and uses at most ten subpeaks, and its candidates come from SIRIUS decomposition under the true adduct followed by the authors' fast filter. All formula annotations use the true adduct and the recorded precursor \mz{}, and a second run of MS2FM adds random error of 2 ppm to the precursor.

Table~\ref{tab:s10-formula} compares the formula sources on these 2{,}948 spectra, and Table~5 of the main text gives the generation results for every formula source. With frequency ranking, the MS2FM generator reaches 3.32\,\% under the MIST-CF formulas, against 2.51\,\% for FRIGID, and 4.38\,\% under its own formulas. Ranking with Equation~2 raises this to 5.24\,\%, against 5.47\,\% with the true formula. The true formula receives on average 72.1 of the 100 samples under the MS2FM formulas, and 56.8 when 2~ppm of error is added to the precursor.

\begin{table}[h]
\caption{Formula Sources for Generation without a Known Formula}
\label{tab:s10-formula}
\centering
\begin{lrbox}{\tabbox}\begin{tabular}{@{}l r r r@{}}
\toprule
Formula source & Top-1 & Top-3 & Top-5 \\
\midrule
MIST-CF, earlier recipe & 50.71 & 69.44 & 73.88 \\
MS2FM, single-spectrum prior & 90.03 & 93.89 & 94.57 \\
MS2FM, 2 ppm error on the precursor & 70.05 & 84.06 & 87.58 \\
\bottomrule
\end{tabular}\end{lrbox}\usebox{\tabbox}

\smallskip
\begin{minipage}{\wd\tabbox}\footnotesize
Top-$k$ accuracy (\%) of the formula on one spectrum for each of 2{,}948 test molecules, with the true adduct.
\end{minipage}
\end{table}

\paragraph{Samples and formula of the first candidate.}
Under the per-spectrum protocol, the 100 samples ranked by MS2FM contain 38.9 valid structures with the correct formula (19.1 distinct), against 9.7 (8.0) for FRIGID and 7.6 (1.5) for MS-GPT. Table~\ref{tab:s10-samples} gives the same counts for every row of Table~5 of the main text with one spectrum per molecule, and how often the first candidate has the true formula. MS-GPT returns no valid structure for 45\,\% of molecules even with the formula known. Without a known formula, the first candidate of MS2FM has the true formula for 76.3\,\% of molecules, against 46.2\,\% for FRIGID and 30.0\,\% for MS-GPT under the MIST-CF formulas.

\begin{table}[h]
\caption{Valid Samples and Formula of the First Candidate in De Novo Generation}
\label{tab:s10-samples}
\centering
\small
\begin{lrbox}{\tabbox}\begin{tabular}{@{}l r r r@{}}
\toprule
Method & Valid\textsuperscript{\textit{a}} & Distinct\textsuperscript{\textit{b}} & Formula\textsuperscript{\textit{c}} \\
\midrule
\multicolumn{4}{c}{\textit{Formula known, one spectrum per molecule}} \\
\midrule
MS-GPT & 7.8 & 1.6 & 54.9 \\
FRIGID & 12.0 & 9.9 & 95.6 \\
\rowcolor{msrow} MS2FM, by frequency & 41.3 & 20.4 & 99.1 \\
\rowcolor{msrow} MS2FM & 41.4 & 21.8 & 99.1 \\
\midrule
\multicolumn{4}{c}{\textit{Formula unknown, one spectrum per molecule}} \\
\midrule
MIST-CF + MS-GPT & 5.3 & 1.6 & 30.0 \\
MIST-CF + FRIGID & 10.5 & 9.3 & 46.2 \\
\rowcolor{msrow} MIST-CF + MS2FM, by frequency & 36.3 & 23.3 & 52.0 \\
\rowcolor{msrow} MS2FM, by frequency & 39.1 & 22.6 & 78.3 \\
\rowcolor{msrow} MS2FM & 39.2 & 23.8 & 76.3 \\
\midrule
\multicolumn{4}{c}{\textit{Formula unknown, 2\,ppm error added to the precursor}} \\
\midrule
\rowcolor{msrow} MS2FM, by frequency & 38.6 & 23.6 & 65.8 \\
\rowcolor{msrow} MS2FM & 38.7 & 24.8 & 66.3 \\
\bottomrule
\end{tabular}
\end{lrbox}\usebox{\tabbox}

\smallskip
\begin{minipage}{\wd\tabbox}\footnotesize
One spectrum for each of 2{,}948 test molecules. Rows as in Table~5 of the main text. \textsuperscript{\textit{a}}Valid samples among the 100 that are ranked: decoded into a molecule with the requested formula. MS2FM ranked by Equation~2 uses the 50 + 50 samples of each draw, averaged over ten draws. \textsuperscript{\textit{b}}Distinct valid structures. \textsuperscript{\textit{c}}Share of molecules whose first candidate has the true formula, with molecules without a candidate counted as wrong. With the formula known, this is the share of molecules with at least one valid sample.
\end{minipage}
\end{table}

\sisection{11}{Generation from Partial Structures}{sec:partial}

All settings use one spectrum per molecule unless stated otherwise, the same prompts and fingerprints predicted by the retrained MIST for every method, and 100 samples per molecule. MS2FM draws 50 samples conditioned on the spectrum and the predicted fingerprint and 50 conditioned on the spectrum alone, always continuing the given fragments, and ranks the distinct structures with Equation~2 of the main text. Its values are averages over ten random subsamples. FRIGID ranks its samples by frequency, with ties broken by the similarity of their fingerprint to the conditioning fingerprint, and MS-GPT by sampling frequency.

\paragraph{Settings.}
Table~\ref{tab:s11-settings} defines the seven settings. The canonical SAFE string of each test molecule is cut at its fragment separators, and the fragments form a tree whose edges are the attachment points. A prefix gives the leading fragments, the parent-compound settings hide the largest terminal fragment, and the scaffold settings give every ring-containing fragment. In the settings with known sites, the attachment points stay on their atoms. In the settings with unknown sites, the open attachment points are removed and offered at every candidate atom of the given part.

\begin{table}[h]
\caption{Settings for Generation from Partial Structures}
\label{tab:s11-settings}
\centering
\small
\begin{lrbox}{\tabbox}\begin{tabular}{@{}l >{\raggedright\arraybackslash}p{6.6cm} r r r@{}}
\toprule
Setting & Given part & \shortstack{Heavy atoms\\given (\%)\textsuperscript{\textit{a}}} & Molecules & Spectra \\
\midrule
\multicolumn{5}{@{}l}{\textit{Prefix of the SAFE string}} \\
\quad 25\,\% & Leading fragments whose share of heavy atoms is closest to 25\,\% & 40.1 & 2{,}948 & 17{,}388 \\
\quad 50\,\% & The same, closest to 50\,\% & 52.5 & 2{,}948 & 17{,}388 \\
\quad 75\,\% & The same, closest to 75\,\% & 75.4 & 2{,}948 & 17{,}388 \\
\addlinespace
\multicolumn{5}{@{}l}{\textit{Parent compound, one modification unknown}} \\
\quad site given & All fragments except the largest terminal fragment, with the attachment site given & 72.4 & 2{,}948 & 17{,}388 \\
\quad site unknown & The same fragments, with the attachment site unknown\textsuperscript{\textit{b}} & 72.0 & 2{,}680 & 15{,}423 \\
\addlinespace
\multicolumn{5}{@{}l}{\textit{Scaffold known}} \\
\quad sites given & All ring-containing fragments, with the attachment sites given & 73.7 & 2{,}783 & 16{,}785 \\
\quad sites unknown & The same fragments, with the attachment sites unknown\textsuperscript{\textit{c}} & 73.7 & 2{,}206 & 13{,}741 \\
\bottomrule
\end{tabular}\end{lrbox}\usebox{\tabbox}

\smallskip
\begin{minipage}{\wd\tabbox}\footnotesize
Molecules and spectra are the test-fold molecules and spectra for which the prompt can be built. A prefix needs at least two fragments, the scaffold settings need at least one ring-containing and one acyclic fragment, and the settings with unknown sites need single-bond attachments. \textsuperscript{\textit{a}}Mean share of the heavy atoms of the molecule contained in the given fragments. Fragments are indivisible, so the share of a prefix can differ from its target. \textsuperscript{\textit{b}}One prompt for each candidate atom: atoms of the given part written without brackets and bearing at least one hydrogen (C, c, N, O, S, P), with symmetry-equivalent positions merged (median 10 candidates per molecule, 5--22 between the 10th and 90th percentiles). The samples are distributed over the prompts in turn. \textsuperscript{\textit{c}}The open attachment points are placed on distinct candidate atoms. All arrangements are offered when there are at most 100, and otherwise 100 drawn at random, so the true arrangement can be missing (median 74 arrangements per molecule).
\end{minipage}
\end{table}

\paragraph{Results with the formula known.}
Table~\ref{tab:s11-molecule} lists every method in every setting on one spectrum per molecule, with all metrics. MS2FM is the most accurate in every setting. With 100 samples conditioned on the spectrum and the fingerprint and ranked by frequency, as the compared generators rank theirs, MS2FM already leads in the five settings with known sites. In the two settings with unknown sites, frequency ranking is close to MS-GPT with shuffled order, 10.6\,\% against 11.2\,\% and 5.6\,\% against 5.5\,\%, whereas ranking by Equation~2 reaches 45.7\,\% and 16.3\,\%. The first candidates of MS2FM are also much closer to the true structure. Their MCES distance is below 10 in every setting, whereas those of the compared generators lie between 18.2 and 62.0, mostly because they return no valid structure for many molecules, which counts as 100.

\begin{table}[h]
\caption{Generation from Partial Structures with the Formula Known, One Spectrum per Molecule}
\label{tab:s11-molecule}
\centering
\footnotesize
\setlength{\tabcolsep}{3.4pt}
\begin{lrbox}{\tabbox}\begin{tabular}{@{}l r r r r r r r r@{}}
\toprule
 & \multicolumn{3}{c}{Top-1} & \multicolumn{3}{c}{Top-10} &  &  \\
\cmidrule(lr){2-4}\cmidrule(lr){5-7}
Known part and method & Accuracy & MCES & Tanimoto & Accuracy & MCES & Tanimoto & Valid\textsuperscript{\textit{a}} & Distinct\textsuperscript{\textit{b}} \\
\midrule
\multicolumn{9}{@{}l}{Prefix, 25\,\% of heavy atoms (2{,}948 molecules)} \\
\quad MS-GPT, canonical order & 14.2 & 51.7 & 0.333 & 17.3 & 51.4 & 0.349 & 17.8 & 1.2 \\
\quad MS-GPT, shuffled order & 14.8 & 54.1 & 0.324 & 17.7 & 53.7 & 0.340 & 15.5 & 1.1 \\
\quad FRIGID & 13.6 & 18.2 & 0.482 & 18.8 & 17.2 & 0.524 & 8.3 & 5.5 \\
\rowcolor{msrow} \quad MS2FM, by frequency\textsuperscript{\textit{c}} & 21.2 & 9.0 & 0.583 & 31.3 & 7.1 & 0.669 & 55.9 & 12.6 \\
\rowcolor{msrow} \quad MS2FM & \textbf{26.4} & \textbf{6.8} & \textbf{0.640} & \textbf{40.4} & \textbf{4.8} & \textbf{0.735} & 57.8 & 22.8 \\
\multicolumn{9}{@{}l}{Prefix, 50\,\% of heavy atoms (2{,}948 molecules)} \\
\quad MS-GPT, canonical order & 19.5 & 48.9 & 0.384 & 22.4 & 48.6 & 0.399 & 21.0 & 1.1 \\
\quad MS-GPT, shuffled order & 19.2 & 53.4 & 0.359 & 21.8 & 53.1 & 0.372 & 18.5 & 1.0 \\
\quad FRIGID & 13.4 & 37.5 & 0.400 & 18.0 & 36.8 & 0.431 & 6.3 & 3.6 \\
\rowcolor{msrow} \quad MS2FM, by frequency\textsuperscript{\textit{c}} & 29.3 & 7.4 & 0.662 & 42.2 & 5.4 & 0.750 & 62.2 & 9.9 \\
\rowcolor{msrow} \quad MS2FM & \textbf{37.9} & \textbf{5.0} & \textbf{0.732} & \textbf{55.5} & \textbf{3.1} & \textbf{0.827} & 63.8 & 18.0 \\
\multicolumn{9}{@{}l}{Prefix, 75\,\% of heavy atoms (2{,}948 molecules)} \\
\quad MS-GPT, canonical order & 38.7 & 40.7 & 0.526 & 42.7 & 40.4 & 0.540 & 32.6 & 1.0 \\
\quad MS-GPT, shuffled order & 36.7 & 44.6 & 0.495 & 40.1 & 44.3 & 0.507 & 28.9 & 0.9 \\
\quad FRIGID & 18.0 & 56.6 & 0.335 & 21.4 & 56.3 & 0.351 & 4.4 & 1.4 \\
\rowcolor{msrow} \quad MS2FM, by frequency\textsuperscript{\textit{c}} & 60.3 & 3.4 & 0.852 & 75.8 & 2.3 & 0.915 & 79.2 & 4.4 \\
\rowcolor{msrow} \quad MS2FM & \textbf{69.3} & \textbf{1.8} & \textbf{0.898} & \textbf{85.9} & \textbf{0.8} & \textbf{0.958} & 80.7 & 6.8 \\
\multicolumn{9}{@{}l}{Parent compound, site given (2{,}948 molecules)} \\
\quad MS-GPT, canonical order & 24.9 & 62.0 & 0.336 & 26.4 & 61.9 & 0.341 & 19.4 & 0.5 \\
\quad MS-GPT, shuffled order & 42.6 & 35.5 & 0.574 & 46.2 & 35.4 & 0.585 & 40.1 & 0.9 \\
\quad FRIGID & 41.3 & 22.9 & 0.644 & 50.2 & 22.4 & 0.674 & 10.1 & 2.4 \\
\rowcolor{msrow} \quad MS2FM, by frequency\textsuperscript{\textit{c}} & 56.2 & 4.3 & 0.818 & 68.9 & 3.4 & 0.867 & 77.2 & 4.2 \\
\rowcolor{msrow} \quad MS2FM & \textbf{60.5} & \textbf{2.7} & \textbf{0.845} & \textbf{80.1} & \textbf{1.5} & \textbf{0.913} & 78.8 & 7.2 \\
\multicolumn{9}{@{}l}{Parent compound, site unknown (2{,}680 molecules)} \\
\quad MS-GPT, shuffled order & 11.2 & 33.0 & 0.434 & 38.5 & 32.3 & 0.571 & 26.3 & 5.5 \\
\rowcolor{msrow} \quad MS2FM, by frequency\textsuperscript{\textit{c}} & 10.6 & 4.6 & 0.579 & 49.4 & 3.0 & 0.805 & 62.8 & 16.2 \\
\rowcolor{msrow} \quad MS2FM & \textbf{45.7} & \textbf{3.0} & \textbf{0.773} & \textbf{67.7} & \textbf{1.8} & \textbf{0.870} & 64.9 & 21.9 \\
\multicolumn{9}{@{}l}{Scaffold, sites given (2{,}783 molecules)} \\
\quad MS-GPT, canonical order & 37.7 & 43.0 & 0.502 & 41.0 & 42.7 & 0.516 & 31.3 & 1.0 \\
\quad MS-GPT, shuffled order & 36.5 & 44.9 & 0.486 & 39.3 & 44.7 & 0.498 & 28.1 & 1.0 \\
\quad FRIGID & 18.8 & 54.4 & 0.341 & 20.9 & 54.2 & 0.354 & 3.6 & 1.5 \\
\rowcolor{msrow} \quad MS2FM, by frequency\textsuperscript{\textit{c}} & 54.5 & 4.1 & 0.811 & 68.5 & 2.9 & 0.879 & 64.3 & 8.2 \\
\rowcolor{msrow} \quad MS2FM & \textbf{62.0} & \textbf{3.1} & \textbf{0.849} & \textbf{75.7} & \textbf{2.0} & \textbf{0.912} & 65.7 & 12.3 \\
\multicolumn{9}{@{}l}{Scaffold, sites unknown (2{,}206 molecules)} \\
\quad MS-GPT, shuffled order & 5.5 & 47.6 & 0.273 & 15.5 & 46.9 & 0.356 & 11.8 & 6.0 \\
\rowcolor{msrow} \quad MS2FM, by frequency\textsuperscript{\textit{c}} & 5.6 & 10.2 & 0.417 & 21.6 & 8.2 & 0.586 & 31.2 & 19.7 \\
\rowcolor{msrow} \quad MS2FM & \textbf{16.3} & \textbf{8.6} & \textbf{0.533} & \textbf{26.8} & \textbf{7.4} & \textbf{0.623} & 31.9 & 20.9 \\
\bottomrule
\end{tabular}
\end{lrbox}\usebox{\tabbox}

\smallskip
\begin{minipage}{\wd\tabbox}\footnotesize
Accuracy in \%. MCES distance and Tanimoto similarity between the true structure and the first candidate (Top-1) or the closest of the first ten candidates (Top-10), with an MCES distance of 100 when no valid structure was generated. MS-GPT was retrained on the same data with canonical or shuffled fragment order. MS-GPT with canonical order and FRIGID were not run in the two settings with unknown sites. MS2FM ranks 50 samples conditioned on the spectrum and the predicted fingerprint and 50 conditioned on the spectrum alone, averaged over ten draws. \textsuperscript{\textit{a}}Valid samples among the 100 that are ranked: decoded into a molecule with the requested formula. \textsuperscript{\textit{b}}Distinct valid structures. \textsuperscript{\textit{c}}All 100 samples conditioned on the spectrum and the predicted fingerprint, ranked by sampling frequency.
\end{minipage}
\end{table}

\paragraph{Per-spectrum protocol.}
Under the per-spectrum protocol every test spectrum for which the prompt can be built is generated for and evaluated separately. Table~\ref{tab:s11-spectrum} shows that the lead holds in all seven settings, at 8.7 to 36.1 \pp{}.

\begin{table}[h]
\caption{Generation from Partial Structures with the Formula Known, All Spectra}
\label{tab:s11-spectrum}
\centering
\small
\setlength{\tabcolsep}{5pt}
\begin{lrbox}{\tabbox}\begin{tabular}{@{}l r r r r r@{}}
\toprule
 & & \multicolumn{2}{c}{MS-GPT} & & \\
\cmidrule(lr){3-4}
Setting & Spectra & canonical & shuffled & FRIGID & MS2FM \\
\midrule
\multicolumn{6}{@{}l}{\textit{Prefix of the SAFE string}} \\
\quad 25\,\% & 17{,}388 & 16.2 & 15.9 & 14.0 & 26.7 \\
\quad 50\,\% & 17{,}388 & 20.0 & 19.3 & 13.0 & 36.2 \\
\quad 75\,\% & 17{,}388 & 36.6 & 34.4 & 16.2 & 64.9 \\
\addlinespace
\multicolumn{6}{@{}l}{\textit{Parent compound, one modification unknown}} \\
\quad site given & 17{,}388 & 24.2 & 45.9 & 40.1 & 68.6 \\
\quad site unknown & 15{,}423 & -- & 12.9 & -- & 49.0 \\
\addlinespace
\multicolumn{6}{@{}l}{\textit{Scaffold known}} \\
\quad sites given & 16{,}785 & 32.0 & 30.5 & 14.4 & 53.4 \\
\quad sites unknown & 13{,}741 & -- & 3.8 & -- & 12.5 \\
\bottomrule
\end{tabular}\end{lrbox}\usebox{\tabbox}

\smallskip
\begin{minipage}{\wd\tabbox}\footnotesize
Top-1 accuracy (\%) over all test spectra for which the prompt can be built, each spectrum counted once.
\end{minipage}
\end{table}

\paragraph{Formula unknown.}
In three settings the formula was not given. The spectrum is first annotated with formulas in single-spectrum mode, with the mass-error prior taken from the training fold and with the recorded precursor or with random error of 2 ppm added to it. Candidate formulas that cannot contain the prompt are then removed: a formula is kept only if, for every element other than hydrogen, it contains at least as many atoms as the given fragments. The true formula always passes this test. Table~\ref{tab:s11-formulas} shows that filtering leaves a median of 4 to 17 candidates and puts the correct formula first more often, especially when the precursor carries error. MS2FM then generates under the three most probable remaining formulas, with the 100 samples divided in proportion to their probabilities and at least 10 per formula. Each formula sets the atom budget and the predicted fingerprint of its samples, and every candidate is scored with the spectrum annotated by its own formula. The ranking weights are those chosen with known formulas. Molecules without a remaining candidate formula count as failures.

\begin{table}[h]
\caption{Candidate Formulas Filtered by the Prompt}
\label{tab:s11-formulas}
\centering
\small
\begin{lrbox}{\tabbox}\begin{tabular}{@{}l r r r r@{}}
\toprule
Candidate formulas & \shortstack{First formula\\correct (\%)} & \shortstack{True formula among\\the first three (\%)} & \shortstack{Candidates per\\spectrum (median)} & \shortstack{Molecules without\\a candidate} \\
\midrule
\multicolumn{5}{c}{\textit{Recorded precursor \mz{}}} \\
\midrule
\multicolumn{5}{@{}l}{Prefix, 50\,\% of heavy atoms (2{,}948 molecules)} \\
\quad all candidates & 90.0 & 93.9 & 50 & 0 \\
\quad after filtering & 92.7 & 95.0 & 17 & 16 \\
\multicolumn{5}{@{}l}{Parent compound, site given (2{,}948 molecules)} \\
\quad all candidates & 90.0 & 93.9 & 50 & 0 \\
\quad after filtering & 94.1 & 95.9 & 4 & 51 \\
\multicolumn{5}{@{}l}{Scaffold, sites given (2{,}783 molecules)} \\
\quad all candidates & 90.0 & 94.1 & 50 & 0 \\
\quad after filtering & 93.5 & 95.5 & 4 & 21 \\
\midrule
\multicolumn{5}{c}{\textit{2~ppm error added to the precursor \mz{}}} \\
\midrule
\multicolumn{5}{@{}l}{Prefix, 50\,\% of heavy atoms (2{,}948 molecules)} \\
\quad all candidates & 70.0 & 84.1 & 50 & 0 \\
\quad after filtering & 78.4 & 89.9 & 17 & 22 \\
\multicolumn{5}{@{}l}{Parent compound, site given (2{,}948 molecules)} \\
\quad all candidates & 70.0 & 84.1 & 50 & 0 \\
\quad after filtering & 84.6 & 92.8 & 4 & 70 \\
\multicolumn{5}{@{}l}{Scaffold, sites given (2{,}783 molecules)} \\
\quad all candidates & 69.9 & 84.0 & 50 & 0 \\
\quad after filtering & 84.9 & 91.8 & 4 & 38 \\
\bottomrule
\end{tabular}\end{lrbox}\usebox{\tabbox}

\smallskip
\begin{minipage}{\wd\tabbox}\footnotesize
One spectrum per molecule. Filtering removes the candidate formulas that cannot contain the given part. A molecule is left without candidates only when the true formula was not among its candidate formulas.
\end{minipage}
\end{table}

Table~\ref{tab:s11-unknown} gives the results. Ranked by Equation~2, MS2FM reaches 36.0\,\%, 58.0\,\% and 60.5\,\% with the recorded precursor and 34.6\,\%, 56.4\,\% and 58.5\,\% with 2 ppm of added error, against 37.9\,\%, 60.5\,\% and 62.0\,\% with the true formula. Ranked by frequency, it reaches 28.6\,\%, 53.9\,\% and 53.8\,\%. Its first candidate has the true formula for 92.5 to 94.1\,\% of molecules with the recorded precursor and for 86.7 to 90.3\,\% with 2 ppm of added error.

\begin{table}[h]
\caption{Generation from Partial Structures with the Formula Unknown}
\label{tab:s11-unknown}
\centering
\footnotesize
\setlength{\tabcolsep}{3.2pt}
\begin{lrbox}{\tabbox}\begin{tabular}{@{}l r r r r r r r r r@{}}
\toprule
 & \multicolumn{3}{c}{Top-1} & \multicolumn{3}{c}{Top-10} &  &  &  \\
\cmidrule(lr){2-4}\cmidrule(lr){5-7}
Known part and method & Accuracy & MCES & Tanimoto & Accuracy & MCES & Tanimoto & Valid\textsuperscript{\textit{a}} & Distinct\textsuperscript{\textit{b}} & Formula\textsuperscript{\textit{d}} \\
\midrule
\multicolumn{10}{c}{\textit{Recorded precursor \textit{m/z}}} \\
\midrule
\multicolumn{10}{@{}l}{Prefix, 50\,\% of heavy atoms} \\
\rowcolor{msrow} \quad MS2FM, by frequency\textsuperscript{\textit{c}} & 28.6 & 9.1 & 0.648 & 41.2 & 7.1 & 0.731 & 52.0 & 10.9 & 90.8 \\
\rowcolor{msrow} \quad MS2FM & 36.0 & 7.1 & 0.707 & 52.8 & 5.0 & 0.800 & 53.7 & 18.1 & 92.5 \\
\multicolumn{10}{@{}l}{Parent compound, site given} \\
\rowcolor{msrow} \quad MS2FM, by frequency\textsuperscript{\textit{c}} & 53.9 & 6.6 & 0.793 & 65.7 & 5.6 & 0.840 & 65.6 & 5.1 & 91.7 \\
\rowcolor{msrow} \quad MS2FM & 58.0 & 5.4 & 0.818 & 76.3 & 4.2 & 0.882 & 67.3 & 8.1 & 94.1 \\
\multicolumn{10}{@{}l}{Scaffold, sites given} \\
\rowcolor{msrow} \quad MS2FM, by frequency\textsuperscript{\textit{c}} & 53.8 & 6.3 & 0.793 & 67.9 & 5.0 & 0.858 & 56.5 & 7.4 & 93.2 \\
\rowcolor{msrow} \quad MS2FM & 60.5 & 5.1 & 0.828 & 73.8 & 4.0 & 0.887 & 57.8 & 10.8 & 94.1 \\
\midrule
\multicolumn{10}{c}{\textit{2\,ppm error added to the precursor \textit{m/z}}} \\
\midrule
\multicolumn{10}{@{}l}{Prefix, 50\,\% of heavy atoms} \\
\rowcolor{msrow} \quad MS2FM, by frequency\textsuperscript{\textit{c}} & 26.9 & 10.5 & 0.625 & 38.2 & 8.4 & 0.708 & 48.3 & 11.0 & 82.7 \\
\rowcolor{msrow} \quad MS2FM & 34.6 & 8.4 & 0.687 & 49.6 & 6.4 & 0.773 & 50.2 & 18.0 & 86.7 \\
\multicolumn{10}{@{}l}{Parent compound, site given} \\
\rowcolor{msrow} \quad MS2FM, by frequency\textsuperscript{\textit{c}} & 52.1 & 8.0 & 0.777 & 63.5 & 6.9 & 0.823 & 61.5 & 5.2 & 87.1 \\
\rowcolor{msrow} \quad MS2FM & 56.4 & 6.8 & 0.802 & 73.6 & 5.6 & 0.864 & 63.2 & 8.1 & 90.3 \\
\multicolumn{10}{@{}l}{Scaffold, sites given} \\
\rowcolor{msrow} \quad MS2FM, by frequency\textsuperscript{\textit{c}} & 52.2 & 8.1 & 0.773 & 65.1 & 6.8 & 0.836 & 53.3 & 7.0 & 88.9 \\
\rowcolor{msrow} \quad MS2FM & 58.5 & 6.7 & 0.808 & 70.6 & 5.7 & 0.864 & 54.6 & 10.2 & 90.2 \\
\bottomrule
\end{tabular}
\end{lrbox}\usebox{\tabbox}

\smallskip
\begin{minipage}{\wd\tabbox}\footnotesize
Generation by MS2FM under the three most probable formulas that can contain the known part, on one spectrum per molecule: 2{,}948 molecules, 2{,}783 for the scaffold. Metrics and notes \textsuperscript{\textit{a}} and \textsuperscript{\textit{b}} as in Table~\ref{tab:s11-molecule}. \textsuperscript{\textit{c}}All 100 samples conditioned on the spectrum and the predicted fingerprint, ranked by sampling frequency. \textsuperscript{\textit{d}}Share of molecules whose first candidate has the true formula, with molecules without a candidate counted as wrong.
\end{minipage}
\end{table}

\paragraph{Strata.}
Table~\ref{tab:s11-strata} splits the top-1 accuracy of MS2FM and of the strongest compared method by the instrument, adduct, collision energy and precursor \mz{} of the spectrum used for generation. MS2FM is more accurate in every stratum of every setting. The values are closest for the scaffold with unknown sites on \MNa{} ions, 3.2\,\% against 1.2\,\%, and on precursors above \mz{} 616, 1.6\,\% against 0.6\,\%. With the parent compound known, MS2FM is furthest ahead for \MNa{} ions and larger molecules, whereas with a prefix or a scaffold its advantage is smallest for larger molecules.

\begin{table}[h]
\caption{Generation from Partial Structures by Spectrum Condition}
\label{tab:s11-strata}
\centering
\small
\setlength{\tabcolsep}{4.2pt}
\begin{lrbox}{\tabbox}\begin{tabular}{@{}l l r r r r r r r@{}}
\toprule
 & & \multicolumn{3}{c}{Prefix} & \multicolumn{2}{c}{Parent compound} & \multicolumn{2}{c}{Scaffold} \\
\cmidrule(lr){3-5}\cmidrule(lr){6-7}\cmidrule(l){8-9}
Stratum (molecules\textsuperscript{\textit{a}}) & Method\textsuperscript{\textit{b}} & 25\,\% & 50\,\% & 75\,\% & \shortstack{site\\given} & \shortstack{site\\unknown} & \shortstack{sites\\given} & \shortstack{sites\\unknown} \\
\midrule
All (2{,}948) & Compared & 14.8 & 19.5 & 38.7 & 42.6 & 11.2 & 37.7 & 5.5 \\
 & MS2FM & 26.4 & 37.9 & 69.3 & 60.5 & 45.7 & 62.0 & 16.3 \\
Orbitrap (2{,}381) & Compared & 14.0 & 19.5 & 40.0 & 43.6 & 12.1 & 40.7 & 5.7 \\
 & MS2FM & 26.0 & 38.6 & 71.7 & 60.5 & 46.4 & 66.9 & 17.8 \\
QTOF (329) & Compared & 17.3 & 19.1 & 34.7 & 37.4 & 7.8 & 26.9 & 6.0 \\
 & MS2FM & 27.8 & 36.7 & 62.8 & 58.9 & 44.0 & 45.8 & 11.5 \\
Instrument not recorded (238) & Compared & 18.9 & 19.7 & 30.7 & 39.5 & 5.2 & 21.3 & 2.5 \\
 & MS2FM & 27.8 & 32.3 & 53.9 & 63.7 & 39.8 & 33.9 & 7.0 \\
\addlinespace
\MH{} (2{,}739) & Compared & 15.1 & 20.0 & 39.5 & 42.8 & 11.4 & 39.3 & 5.9 \\
 & MS2FM & 26.8 & 38.8 & 70.4 & 60.0 & 45.7 & 64.5 & 17.4 \\
\MNa{} (209) & Compared & 10.0 & 12.9 & 27.3 & 40.7 & 8.6 & 17.2 & 1.2 \\
 & MS2FM & 21.0 & 25.7 & 54.7 & 67.2 & 45.9 & 29.5 & 3.2 \\
\addlinespace
Collision energy $\leq$ 15 eV (86) & Compared & 15.1 & 18.6 & 39.5 & 32.6 & 11.4 & 34.9 & 7.6 \\
 & MS2FM & 25.5 & 35.6 & 66.0 & 56.5 & 47.5 & 52.2 & 15.5 \\
\quad 15--30 eV (307) & Compared & 14.3 & 21.5 & 40.7 & 40.1 & 13.9 & 43.5 & 7.8 \\
 & MS2FM & 24.3 & 36.2 & 65.5 & 56.2 & 46.1 & 64.1 & 20.0 \\
\quad 30--50 eV (141) & Compared & 23.4 & 26.2 & 44.7 & 48.2 & 12.5 & 40.4 & 4.8 \\
 & MS2FM & 33.8 & 42.6 & 67.2 & 67.8 & 53.3 & 55.6 & 15.6 \\
\quad $>$ 50 eV (1{,}709) & Compared & 13.2 & 18.5 & 40.8 & 43.9 & 12.2 & 41.5 & 5.9 \\
 & MS2FM & 25.6 & 39.4 & 73.8 & 59.9 & 46.6 & 69.6 & 18.0 \\
\quad not recorded (705) & Compared & 17.0 & 19.9 & 31.2 & 40.7 & 7.0 & 25.5 & 3.6 \\
 & MS2FM & 27.7 & 34.2 & 60.9 & 63.2 & 41.3 & 44.9 & 10.8 \\
\addlinespace
Precursor \mz{} $\leq$ 439 (1{,}472) & Compared & 18.7 & 24.1 & 46.4 & 41.8 & 14.5 & 47.8 & 8.9 \\
 & MS2FM & 32.0 & 45.3 & 78.1 & 55.1 & 44.7 & 75.9 & 25.8 \\
\quad 439--616 (1{,}054) & Compared & 12.3 & 17.4 & 35.1 & 42.6 & 7.9 & 33.8 & 3.0 \\
 & MS2FM & 22.7 & 34.0 & 65.0 & 61.7 & 46.3 & 56.7 & 9.3 \\
\quad $>$ 616 (422) & Compared & 7.1 & 8.8 & 20.6 & 45.5 & 7.5 & 13.5 & 0.6 \\
 & MS2FM & 16.0 & 21.9 & 49.2 & 76.7 & 47.9 & 28.7 & 1.6 \\
\bottomrule
\end{tabular}\end{lrbox}\usebox{\tabbox}

\smallskip
\begin{minipage}{\wd\tabbox}\footnotesize
Top-1 accuracy (\%) on one spectrum per molecule, stratified by that spectrum. Precursor strata are the tertiles of all test spectra. \textsuperscript{\textit{a}}For the prefix settings and the parent compound with its site given. The other settings contain fewer molecules because not every prompt can be built. \textsuperscript{\textit{b}}Compared: the most accurate compared method of the setting in Table~\ref{tab:s11-molecule}, MS-GPT with canonical fragment order for the 50 and 75\,\% prefixes and the scaffold with given sites, and with shuffled order otherwise.
\end{minipage}
\end{table}

\sisection{12}{Confidence, Suspect Screening, Merged Spectra and Compounds outside Libraries}{sec:confidence}

\paragraph{Confidence of retrieval.}
An analyst reports the annotations whose confidence exceeds a threshold. For every method, the confidence is a logistic regression that predicts whether the first candidate is correct. It is cross-fitted on the test fold in five folds grouped by molecule, so that each spectrum is scored by a model fitted on other molecules. MS2FM uses the score of its first candidate and the margin to the second under the final score, the corresponding margins of the embedding, fingerprint and predicted-spectrum scores, the predicted-spectrum score of the first candidate, and whether these scores agree on the first candidate. MIST and FLARE use the score and margin of their own first candidate.

Table~\ref{tab:s12-selective} reports the results for retrieval with the formula known. The confidence of MS2FM separates correct from incorrect first candidates with an AUROC of 0.794, higher than that of MIST by 0.0425 and that of FLARE by 0.0549. The features from the individual scores add 0.0367 to a confidence based on the final score alone. AUROC also depends on the overall accuracy, so the share of spectra that can be annotated at a fixed precision is the more practical comparison. At 90\,\% precision MS2FM annotates 19.4\,\% of the test spectra, 3{,}064 of them correctly, whereas MIST annotates 6.3\,\%, 999 correctly.

\begin{table}[h]
\caption{Selective Annotation by Retrieval with the Formula Known}
\label{tab:s12-selective}
\centering
\small
\begin{lrbox}{\tabbox}\begin{tabular}{@{}l r r r r r@{}}
\toprule
 & & & Accuracy of the & \multicolumn{2}{c}{Annotated at a precision of\textsuperscript{\textit{b}}} \\
\cmidrule(l){5-6}
Method & hit@1 & AUROC\textsuperscript{\textit{a}} & 10\,\% most confident & 90\,\% & 80\,\% \\
\midrule
FLARE, authors' checkpoint & 22.6 & 0.7395 & 71.9 & 4.2 (665) & 6.4 (902) \\
MIST & 36.4 & 0.7519 & 84.4 & 6.3 (999) & 11.7 (1{,}641) \\
MS2FM, final score only\textsuperscript{\textit{c}} & 45.1 & 0.7577 & 96.6 & 17.7 (2{,}803) & 29.2 (4{,}102) \\
MS2FM & 45.1 & 0.7944 & 96.2 & 19.4 (3{,}064) & 30.3 (4{,}261) \\
\bottomrule
\end{tabular}\end{lrbox}\usebox{\tabbox}

\smallskip
\begin{minipage}{\wd\tabbox}\footnotesize
All 17{,}556 test spectra. Accuracy and hit@1 in \%. \textsuperscript{\textit{a}}Separation of correct from incorrect first candidates by the confidence. \textsuperscript{\textit{b}}Largest share of the spectra, taken in order of confidence, whose first candidates are correct at the given precision, with the number of correct annotations in parentheses. \textsuperscript{\textit{c}}Confidence from the score of the first candidate and its margin under the final score only.
\end{minipage}
\end{table}

\paragraph{Confidence of generation.}
For de novo generation with the formula known, the confidence of MS2FM uses the score and margin of the first structure, its sampling frequency, its individual scores and the number of distinct structures. FRIGID and MS-GPT use the sampling frequency of their first structure, its margin to the second and the number of distinct structures. Table~\ref{tab:s12-denovo} shows that MS2FM retains the most correct structures at 30\,\% precision, 112.4 against 74 for FRIGID. At 50\,\% precision FRIGID retains more, 39 against 11.4: when FRIGID samples the same structure many times, that structure is often correct.

\begin{table}[h]
\caption{Selective Annotation by De Novo Generation with the Formula Known}
\label{tab:s12-denovo}
\centering
\small
\begin{lrbox}{\tabbox}\begin{tabular}{@{}l r r r r r r r@{}}
\toprule
 & & & \multicolumn{3}{c}{\shortstack{Accuracy of the\\most confident}} & \multicolumn{2}{c}{\shortstack{Correct at a\\precision of\textsuperscript{\textit{a}}}} \\
\cmidrule(lr){4-6}\cmidrule(l){7-8}
Method & Top-1 & AUROC & 5\,\% & 10\,\% & 25\,\% & 30\,\% & 50\,\% \\
\midrule
MS-GPT & 3.3 & 0.903 & 25.9 & 21.0 & 11.4 & 37 & 17 \\
FRIGID & 3.5 & 0.932 & 38.8 & 27.1 & 13.2 & 74 & 39 \\
MS2FM & 5.5 & 0.899 & 38.5 & 34.2 & 18.8 & 112.4 & 11.4 \\
\bottomrule
\end{tabular}\end{lrbox}\usebox{\tabbox}

\smallskip
\begin{minipage}{\wd\tabbox}\footnotesize
One spectrum per molecule for 2{,}948 test molecules. Top-1 and accuracy in \%. Values for MS2FM are averages over ten random subsamples of its samples, so its counts can be fractional. \textsuperscript{\textit{a}}Number of molecules whose first structure is correct within the largest share of molecules, taken in order of confidence, that reaches the given precision.
\end{minipage}
\end{table}

\paragraph{Suspect screening.}
In suspect screening, each compound on a list is scored for its presence in a sample. The sample consists of the 17{,}556 test spectra. The present suspects are the 2{,}997 test molecules, and the decoys are the isomers that appear in the candidate lists of these spectra but are not test molecules: 485{,}781 decoys, about 162 per present suspect. A second setting keeps only the ten decoys most similar to each present molecule by ECFP4 Tanimoto similarity, 27{,}937 in total. A suspect is scored against every spectrum whose candidate list contains it, that is, every spectrum of its formula, with the retrieval score of each method for a known formula. Its score is the maximum over these spectra, which was better than the mean on the validation fold for every method. Recall at a false discovery rate (FDR) is the share of present suspects reported when decoys make up at most that share of all reported suspects. Localization is the share of present suspects whose highest-scoring spectrum is one of their own spectra. Spectral-similarity methods such as DreaMS are not included, because they need a reference spectrum of each suspect.

Table~\ref{tab:s12-screening} lists the results. MS2FM separates present suspects from decoys best in both settings, with an AUROC of 0.958 against 0.922 for MIST + GLACIER over all decoys and 0.850 against 0.789 over the ten most similar decoys. At an FDR of 5\,\%, which is strict with this many decoys, its recall is 9.1\,\%, against 8.9\,\% for MIST + GLACIER. This high-confidence end depends on the predicted spectra: with the embedding alone the AUROC is already 0.942, but recall at an FDR of 5\,\% is 1.2\,\%.

\begin{table}[h]
\caption{Suspect Screening with Isomers as Decoys}
\label{tab:s12-screening}
\centering
\small
\setlength{\tabcolsep}{4pt}
\begin{lrbox}{\tabbox}\begin{tabular}{@{}l r r r@{}}
\toprule
Method & AUROC & \shortstack{Recall at\\FDR 5\,\%} & \shortstack{Recall at\\FDR 10\,\%} \\
\midrule
\multicolumn{4}{c}{\textit{All 485{,}781 decoys}} \\
\midrule
MIST & 0.907 & 2.0 & 6.3 \\
MIST + GLACIER & 0.922 & 8.9 & 15.7 \\
MS2FM, embedding only & 0.942 & 1.2 & 2.9 \\
MS2FM & 0.958 & 9.1 & 15.0 \\
\midrule
\multicolumn{4}{c}{\textit{Ten most similar decoys of each present molecule (27{,}937 decoys)}} \\
\midrule
MIST & 0.742 & 3.4 & 7.3 \\
MIST + GLACIER & 0.789 & 9.9 & 16.0 \\
MS2FM, embedding only & 0.845 & 1.2 & 2.9 \\
MS2FM & 0.850 & 9.1 & 15.7 \\
\bottomrule
\end{tabular}\end{lrbox}\usebox{\tabbox}

\smallskip
\begin{minipage}{\wd\tabbox}\footnotesize
2{,}997 present suspects. Recall in \%. MS2FM, embedding only: the same procedure with the embedding similarity as the only score. Localization does not depend on the decoys: the highest-scoring spectrum of a present suspect is one of its own spectra for 96.8\,\% of present suspects with MIST, 97.4\,\% with MIST + GLACIER, 96.9\,\% with the embedding of MS2FM alone and 97.1\,\% with MS2FM.
\end{minipage}
\end{table}

\paragraph{Merged spectra.}
An LC--MS feature often has several MS/MS spectra. Here all test spectra of one molecule stand for the spectra of one feature, for the 2{,}657 test molecules with at least two spectra. The candidate scores of the spectra are merged by the mean or the maximum of their z-scores within each candidate list, by reciprocal rank fusion (RRF, $k = 60$) or by the sum of their log-softmax values. Each method uses the rule that is best on its own validation results, and FLARE, which has no validation results, uses the mean. The single-spectrum value of a molecule is the average of its per-spectrum results. De novo generation uses at most ten spectra per molecule, 10{,}803 spectra in total, each with its own 100 samples. MS2FM can score every candidate on every spectrum: the candidates are the union of the ten best structures of each spectrum, each is scored with Equation~2 of the main text on every spectrum, and the scores are averaged over the spectra after standardization within each spectrum, with the logarithm of the total sampling frequency added. FRIGID and MS-GPT merge their per-spectrum rankings by RRF.

Table~\ref{tab:s12-merge} shows that merging raises retrieval accuracy with the formula known from 56.55\,\% to 63.12\,\% for MS2FM, from 41.46\,\% to 48.42\,\% for MIST and from 50.49\,\% to 57.32\,\% for MIST + GLACIER. With candidates selected by mass, MS2FM rises from 68.47\,\% to 75.80\,\%, and FLARE with the true formula from 49.63\,\% to 53.93\,\%. In generation, scoring every candidate on every spectrum raises MS2FM from 5.83\,\% to 8.96\,\%, against 6.93\,\% when its rankings are merged by RRF, whereas FRIGID rises from 4.14\,\% to 5.64\,\%. Molecules with spectra of both adducts gain most: by mass, the accuracy of MS2FM on these 390 molecules rises from 41.52\,\% to 56.15\,\%, and that of FLARE from 44.39\,\% to 49.49\,\%. With two spectra drawn at random per molecule, MS2FM reaches 73.79\,\% and FLARE 52.64\,\% by mass on the same 2{,}657 molecules.

\begin{table}[h]
\caption{Merging Several Spectra of One Molecule}
\label{tab:s12-merge}
\centering
\small
\begin{lrbox}{\tabbox}\begin{tabular}{@{}l l r r@{}}
\toprule
Task and method & Rule\textsuperscript{\textit{a}} & Single spectrum & Merged \\
\midrule
\multicolumn{4}{@{}l}{\textit{Retrieval with the formula known (hit@1, \%)}} \\
\quad FLARE, authors' checkpoint & mean & 25.46 & 28.87 \\
\quad MIST & mean & 41.46 & 48.42 \\
\quad MIST + GLACIER & mean & 50.49 & 57.32 \\
\quad MS2FM & mean & 56.55 & 63.12 \\
\addlinespace
\multicolumn{4}{@{}l}{\textit{Retrieval with candidates selected by mass (hit@1, \%)}} \\
\quad FLARE, formulas from BUDDY & mean & 27.06 & 29.09 \\
\quad FLARE, true formula & mean & 49.63 & 53.93 \\
\quad MS2FM & maximum & 68.47 & 75.80 \\
\addlinespace
\multicolumn{4}{@{}l}{\textit{De novo generation with the formula known (top-1, \%)}} \\
\quad MS-GPT & RRF & 3.52 & 5.45 \\
\quad FRIGID & RRF & 4.14 & 5.64 \\
\quad MS2FM & RRF & 5.83 & 6.93 \\
\quad MS2FM & cross-scoring & 5.83 & 8.96 \\
\bottomrule
\end{tabular}\end{lrbox}\usebox{\tabbox}

\smallskip
\begin{minipage}{\wd\tabbox}\footnotesize
Per-molecule accuracy for the 2{,}657 test molecules with at least two spectra, with at most ten spectra per molecule for de novo generation. The single-spectrum value is the average of the per-spectrum results of each molecule. \textsuperscript{\textit{a}}Mean or maximum of the z-scores within each candidate list, reciprocal rank fusion (RRF), or scoring of every candidate on every spectrum.
\end{minipage}
\end{table}

Most of the gain comes from the second spectrum. Table~\ref{tab:s12-merge-k} follows the 550 molecules with at least five spectra as more spectra are merged. Beyond three spectra, accuracy rises by less than one percentage point with the formula known, and by 1.7 \pp{} for MS2FM with candidates selected by mass.

\begin{table}[h]
\caption{Accuracy as More Spectra Are Merged}
\label{tab:s12-merge-k}
\centering
\small
\begin{lrbox}{\tabbox}\begin{tabular}{@{}l r r r r@{}}
\toprule
 & \multicolumn{4}{c}{Spectra merged} \\
\cmidrule(l){2-5}
Task and method & 1 & 2 & 3 & 5 \\
\midrule
\multicolumn{5}{@{}l}{\textit{Retrieval with the formula known}} \\
\quad FLARE, authors' checkpoint & 18.87 & 19.11 & 19.44 & 19.73 \\
\quad MIST & 35.37 & 38.55 & 39.99 & 40.85 \\
\quad MS2FM & 42.45 & 47.00 & 48.31 & 48.62 \\
\addlinespace
\multicolumn{5}{@{}l}{\textit{Retrieval with candidates selected by mass}} \\
\quad FLARE, true formula & 40.24 & 41.11 & 41.95 & 41.78 \\
\quad MS2FM & 49.55 & 53.98 & 55.95 & 57.62 \\
\bottomrule
\end{tabular}\end{lrbox}\usebox{\tabbox}

\smallskip
\begin{minipage}{\wd\tabbox}\footnotesize
Per-molecule hit@1 (\%) for the 550 test molecules with at least five spectra. The spectra are drawn at random from each molecule, ten times per molecule.
\end{minipage}
\end{table}

\paragraph{Compounds outside the candidate list.}
Two analyses consider spectra whose compound is not among the candidates. First, every test spectrum was scored twice, with and without the true structure among its candidates, and the confidence of the first candidate was used to tell the two versions apart. The AUROC is 0.656 for MS2FM, 0.596 for MIST and 0.531 for FLARE, a difference of 0.060 between MS2FM and MIST. With the score margin alone MS2FM reaches 0.55, so the features from the individual scores carry most of this signal. Absence from the candidate list remains hard to detect for every method.

Second, Table~\ref{tab:s12-absent} measures how close the proposed structure is to the true one when the true structure is removed from the candidates, for the 2{,}948 molecules used for de novo generation, one spectrum each. Retrieval returns its first remaining candidate, and generation proposes a new structure. Switching takes the generated structure when the confidence of generation exceeds a threshold and the retrieved one otherwise. MS2FM switches between its own retrieval and generation, and the compared policy between MIST retrieval and FRIGID generation. Each threshold is cross-fitted in five folds grouped by molecule to maximize the mean Tanimoto similarity, which lowers the share of exact matches below that of generation alone. MS2FM proposes closer structures than the compared methods with each approach, and switching brings its structures closer than its retrieval alone.

\begin{table}[h]
\caption{Structures Proposed When the True Structure Is Absent from the Candidates}
\label{tab:s12-absent}
\centering
\small
\begin{lrbox}{\tabbox}\begin{tabular}{@{}l r r r r@{}}
\toprule
 & \shortstack{Mean\\Tanimoto} & \shortstack{Mean\\MCES} & \shortstack{Exact\\match (\%)} & \shortstack{Generation\\used (\%)} \\
\midrule
\multicolumn{5}{@{}l}{\textit{Retrieval with the true structure removed}} \\
\quad MIST & 0.384 & 11.25 & 0.0 & 0.0 \\
\quad MS2FM & 0.418 & 10.09 & 0.0 & 0.0 \\
\addlinespace
\multicolumn{5}{@{}l}{\textit{Generation}} \\
\quad FRIGID & 0.328 & 16.50 & 3.5 & 100.0 \\
\quad MS2FM & 0.369 & 12.63 & 5.5 & 100.0 \\
\addlinespace
\multicolumn{5}{@{}l}{\textit{Switching between retrieval and generation}\textsuperscript{\textit{a}}} \\
\quad MIST with FRIGID & 0.404 & 10.99 & 3.2 & 21.5 \\
\quad MS2FM & 0.448 & 9.58 & 4.6 & 23.4 \\
\bottomrule
\end{tabular}\end{lrbox}\usebox{\tabbox}

\smallskip
\begin{minipage}{\wd\tabbox}\footnotesize
One spectrum per molecule for 2{,}948 test molecules. Tanimoto similarity on 2{,}048-bit ECFP4 fingerprints (higher is better) and myopic MCES distance with a threshold of 15 (lower is better) between the proposed and the true structure. Values for MS2FM generation and switching are averages over ten random subsamples of its samples. Retrieval cannot return the true structure, which was removed. \textsuperscript{\textit{a}}The compared policy switches between MIST retrieval and FRIGID generation.
\end{minipage}
\end{table}

\sisection{13}{Strata, Spectrum Perturbations and Near Isomers}{sec:strata}

This section shows where the advantages of MS2FM hold and where they do not.

\paragraph{Spectrum conditions.}
Table~\ref{tab:s13-strata-retrieval} groups the test spectra by instrument, adduct, collision energy and precursor \mz{}. With the formula known, the lead of MS2FM over MIST comes mainly from Orbitrap spectra, \MH{} ions and precursors below \mz{} 439, and on QTOF spectra the two methods are level. With candidates selected by mass, MS2FM falls behind FLARE, which annotates peaks with the true formula, for \MNa{} ions, for spectra without a recorded collision energy and for precursors above \mz{} 616. These groups overlap: 44\% of the spectra without a recorded collision energy are \MNa{} ions. For \MNa{} ions, the formula of the structure that MS2FM ranks first by mass is correct for only 46.6\% of spectra, against 77.7\% for \MH{} ions. Against FLARE with formulas predicted by BUDDY, MS2FM leads in every stratum, by 8.65 to 46.93 \pp{}. Table~\ref{tab:s13-strata-denovo} shows that in de novo generation MS2FM is ahead of FRIGID in every stratum.

\begin{table}[htbp]
\caption{Structure Retrieval by Spectrum Condition}
\label{tab:s13-strata-retrieval}
\centering\footnotesize
\setlength{\tabcolsep}{3.5pt}
\begin{lrbox}{\tabbox}\begin{tabular}{@{}l r r r r r@{}}
\toprule
& & \multicolumn{2}{c}{Formula known} & \multicolumn{2}{c}{Candidates by mass} \\
\cmidrule(lr){3-4}\cmidrule(l){5-6}
Stratum & Spectra & MIST & MS2FM & FLARE$^a$ & MS2FM \\
\midrule
All & 17{,}556 & 36.41 & 45.12 & 43.30 & 52.28 \\
\addlinespace
\multicolumn{6}{@{}l}{\textit{Instrument}} \\
\quad Orbitrap & 14{,}723 & 36.15 & 46.29 & 45.88 & 52.77 \\
\quad QTOF & 2{,}424 & 38.52 & 39.19 & 29.79 & 50.50 \\
\quad Not recorded & 409 & 33.13 & 38.39 & 30.56 & 45.48 \\
\addlinespace
\multicolumn{6}{@{}l}{\textit{Adduct}} \\
\quad \MH{} & 14{,}066 & 40.45 & 50.27 & 45.43 & 60.65 \\
\quad \MNa{} & 3{,}490 & 20.12 & 24.38 & 34.73 & 18.57 \\
\addlinespace
\multicolumn{6}{@{}l}{\textit{Collision energy}} \\
\quad $\leq$15 eV & 1{,}027 & 43.38 & 46.25 & 35.93 & 54.24 \\
\quad 15--30 eV & 3{,}931 & 43.98 & 56.63 & 44.09 & 70.26 \\
\quad 30--50 eV & 1{,}643 & 46.74 & 56.12 & 44.80 & 72.19 \\
\quad $>$50 eV & 3{,}561 & 41.03 & 54.20 & 51.33 & 70.06 \\
\quad Not recorded & 7{,}394 & 26.90 & 32.04 & 39.71 & 29.47 \\
\addlinespace
\multicolumn{6}{@{}l}{\textit{Precursor \mz{}}} \\
\quad $\leq$439 & 5{,}852 & 43.44 & 61.33 & 51.37 & 76.90 \\
\quad 439--616 & 5{,}855 & 38.32 & 42.89 & 44.77 & 55.41 \\
\quad $>$616 & 5{,}849 & 27.46 & 31.15 & 33.77 & 24.53 \\
\bottomrule
\end{tabular}\end{lrbox}\usebox{\tabbox}

\smallskip
\begin{minipage}{\wd\tabbox}\footnotesize
Hit@1 (\%) on the MassSpecGym test fold. Precursor strata are tertiles of the test fold. $^a$FLARE annotates peaks with the true formula.
\end{minipage}
\end{table}

\begin{table}[htbp]
\caption{De Novo Generation by Spectrum Condition}
\label{tab:s13-strata-denovo}
\centering\small
\setlength{\tabcolsep}{4.5pt}
\begin{lrbox}{\tabbox}\begin{tabular}{@{}l r r r@{}}
\toprule
Stratum & Molecules & FRIGID & MS2FM \\
\midrule
All & 2{,}948 & 3.53 & 5.47 \\
\addlinespace
\multicolumn{4}{@{}l}{\textit{Instrument}} \\
\quad Orbitrap & 2{,}381 & 3.61 & 5.59 \\
\quad QTOF & 329 & 5.17 & 7.39 \\
\quad Not recorded & 238 & 0.42 & 1.64 \\
\addlinespace
\multicolumn{4}{@{}l}{\textit{Adduct}} \\
\quad \MH{} & 2{,}739 & 3.80 & 5.79 \\
\quad \MNa{} & 209 & 0.00 & 1.39 \\
\addlinespace
\multicolumn{4}{@{}l}{\textit{Collision energy}} \\
\quad $\leq$15 eV & 86 & 1.16 & 4.53 \\
\quad 15--30 eV & 307 & 5.54 & 6.94 \\
\quad 30--50 eV & 141 & 7.09 & 9.65 \\
\quad $>$50 eV & 1{,}709 & 3.57 & 5.37 \\
\quad Not recorded & 705 & 2.13 & 4.37 \\
\addlinespace
\multicolumn{4}{@{}l}{\textit{Precursor \mz{}}} \\
\quad $\leq$439 & 1{,}472 & 4.48 & 7.23 \\
\quad 439--616 & 1{,}054 & 3.32 & 4.44 \\
\quad $>$616 & 422 & 0.71 & 1.94 \\
\bottomrule
\end{tabular}\end{lrbox}\usebox{\tabbox}

\smallskip
\begin{minipage}{\wd\tabbox}\footnotesize
Top-1 accuracy (\%) of de novo generation with the formula known, on one spectrum per molecule, grouped by the condition of that spectrum. MS2FM values are means over ten random subsamples of the 100 samples.
\end{minipage}
\end{table}

\paragraph{Similarity to the molecule pool.}
The molecule pool used for pretraining and synthetic spectra excludes molecules with a Tanimoto similarity of 0.7 or higher to any validation or test molecule, but it can still contain molecules within a small MCES distance of a test molecule. For each test molecule, the myopic MCES distance with a threshold of 10 was computed to its 50 most similar molecules in the pool. Of the 2{,}997 test molecules, 2{,}421 (80.8\%) have at least one such molecule within a distance of 10. Table~\ref{tab:s13-distance} shows that the retrieval lead does not come from these analogs. MS2FM ranks the correct structure first for 57.03\,\% of the spectra of molecules without an analog, against 33.27\,\% for MIST, and for 43.27\,\% of those with one, against 36.90\,\%. Retrieval by mass, scored without verification by predicted spectra, reaches 48.38\% and 46.31\% in the two groups. In de novo generation, exact matches occur almost only for molecules with an analog, for MS2FM and FRIGID alike, and both are close to zero below a maximum Tanimoto similarity of 0.5. Molecules without an analog are also larger, with a median of 34 against 30 heavy atoms, and less similar to the pool, with a median maximum Tanimoto similarity of 0.54 against 0.66. These similarities use 4{,}096-bit fingerprints, whereas the pool was filtered with 2{,}048-bit fingerprints.

\begin{table}[htbp]
\caption{Results by Similarity to the Closest Molecule in the Molecule Pool}
\label{tab:s13-distance}
\centering\footnotesize
\setlength{\tabcolsep}{3.5pt}
\begin{lrbox}{\tabbox}\begin{tabular}{@{}l r r r r r@{}}
\toprule
& & \multicolumn{2}{c}{Retrieval, formula known (hit@1)} & \multicolumn{2}{c}{De novo generation (top-1)} \\
\cmidrule(lr){3-4}\cmidrule(l){5-6}
Stratum & Molecules$^a$ & MIST & MS2FM & FRIGID & MS2FM \\
\midrule
\multicolumn{6}{@{}l}{\textit{Analog with MCES $<$ 10 in the pool}} \\
\quad Present & 2{,}421 & 36.90 & 43.27 & 4.29 & 6.55 \\
\quad Absent & 576 & 33.27 & 57.03 & 0.35 & 1.01 \\
\addlinespace
\multicolumn{6}{@{}l}{\textit{Maximum Tanimoto similarity to the pool}} \\
\quad 0--0.5 & 337 & 21.26 & 50.63 & 0.00 & 0.09 \\
\quad 0.5--0.6 & 579 & 32.37 & 51.46 & 1.24 & 1.50 \\
\quad 0.6--0.7 & 1{,}928 & 38.46 & 46.14 & 4.52 & 6.98 \\
\quad 0.7--1 & 153 & 36.33 & 31.22 & 7.24 & 13.16 \\
\bottomrule
\end{tabular}\end{lrbox}\usebox{\tabbox}

\smallskip
\begin{minipage}{\wd\tabbox}\footnotesize
Values in \%. The pool is the molecule set used for pretraining and synthetic spectra. MCES distances were computed to the 50 molecules of the pool most similar to each test molecule (Tanimoto similarity of 4{,}096-bit Morgan fingerprints of radius 2), so the group with an analog is a lower bound. $^a$Test molecules in retrieval. De novo generation uses one spectrum for each of 2{,}948 molecules, with 2{,}376, 572, 329, 566, 1{,}901 and 152 molecules in the rows from top to bottom.
\end{minipage}
\end{table}

\paragraph{Spectrum perturbations.}
The raw peak lists of all test spectra were perturbed in eight ways. Either 20\% or 50\% of the peaks were removed at random, intensities were multiplied by log-normal noise with $\sigma$ of 0.3 or 0.6, all \mz{} values including the precursor were shifted by +5 or +10 ppm, or 10 or 30 noise peaks were added, with \mz{} drawn uniformly between 50 and the precursor and intensity drawn uniformly up to 5\% of the base peak. Both methods received the same perturbed peaks and processed them as usual. The weights of MS2FM were not changed, and the 20 candidates verified with predicted spectra were taken from the perturbed scores. Table~\ref{tab:s13-perturb} shows that MS2FM stays above MIST under every perturbation. A systematic \mz{} shift of +10 ppm lowers hit@1 from 45.15\,\% to 39.12\,\% for MS2FM and from 36.40\,\% to 27.02\,\% for MIST, whereas removing half of the peaks lowers it to 36.09\,\% and 28.91\,\%. Verification with predicted spectra helps more under perturbation. At +10 ppm it raises hit@1 from 35.23\,\% to 39.12\,\%, whereas without perturbation it raises hit@1 from 43.84\,\% to 45.15\,\%.

\begin{table}[htbp]
\caption{Retrieval with the Formula Known under Spectrum Perturbations}
\label{tab:s13-perturb}
\centering\footnotesize
\setlength{\tabcolsep}{3.5pt}
\begin{lrbox}{\tabbox}\begin{tabular}{@{}l r r r@{}}
\toprule
Perturbation & MIST & \shortstack{MS2FM without\\verification} & MS2FM \\
\midrule
None$^a$ & 36.40 & 43.84 & 45.15 \\
20\% of peaks removed & 34.31 & 41.62 & 42.77 \\
50\% of peaks removed & 28.91 & 35.29 & 36.09 \\
Intensity noise, $\sigma = 0.3$ & 36.35 & 43.67 & 45.11 \\
Intensity noise, $\sigma = 0.6$ & 35.59 & 42.85 & 44.26 \\
\mz{} shift, +5 ppm & 31.40 & 39.76 & 41.93 \\
\mz{} shift, +10 ppm & 27.02 & 35.23 & 39.12 \\
10 noise peaks added & 34.84 & 41.55 & 43.84 \\
30 noise peaks added & 33.24 & 39.78 & 42.29 \\
\bottomrule
\end{tabular}\end{lrbox}\usebox{\tabbox}

\smallskip
\begin{minipage}{\wd\tabbox}\footnotesize
Hit@1 (\%) with the formula known on the 17{,}556 test spectra. Both methods received the same perturbed peak lists and processed them as usual. MS2FM without verification ranks by the backbone embedding and the fingerprint module, and MS2FM verifies the 20 candidates ranked first with predicted spectra. $^a$Spectra processed in the same way as the perturbed ones (45.12\% and 36.41\% in the main evaluation).
\end{minipage}
\end{table}

\paragraph{Near isomers.}
Hard decoys are candidates with a Tanimoto similarity of 0.7 or higher to the true structure, or, as a second definition, candidates with the same Murcko scaffold. Table~\ref{tab:s13-isomers} reports how often the true structure is ranked above each hard decoy, and hit@1 within the set formed by the true structure and its hard decoys. With the first definition, MS2FM ranks 69.51\,\% of the pairs correctly and MIST 69.06\,\%, and MIST more often ranks the true structure first among its hard decoys, 52.01\,\% against 47.61\,\%. With the same scaffold, MS2FM reaches 76.29\,\% against 73.81\,\%. Verification with predicted spectra does not change this, and without it MS2FM reaches a pairwise accuracy of 69.93\% for the first definition. FLARE, compared on the candidates scored by both methods, reaches 70.32\% against 66.92\% for MS2FM with the first definition and 71.85\% against 75.14\% with the second. The overall retrieval lead of MS2FM therefore comes from ruling out less similar candidates.

\begin{table}[htbp]
\caption{Separating Near Isomers}
\label{tab:s13-isomers}
\centering\footnotesize
\setlength{\tabcolsep}{3.5pt}
\begin{lrbox}{\tabbox}\begin{tabular}{@{}l r r@{}}
\toprule
Hard decoys and method & Pairwise accuracy (\%) & Hit@1 (\%)$^a$ \\
\midrule
\multicolumn{3}{@{}l}{Tanimoto $\geq$ 0.7 (8{,}990 queries, median 2 hard decoys)} \\
\quad MIST & 69.06 & 52.01 \\
\quad MS2FM & 69.51 & 47.61 \\
\multicolumn{3}{@{}l}{Same Murcko scaffold (9{,}073 queries, median 3 hard decoys)} \\
\quad MIST & 73.81 & 51.93 \\
\quad MS2FM & 76.29 & 52.14 \\
\bottomrule
\end{tabular}\end{lrbox}\usebox{\tabbox}

\smallskip
\begin{minipage}{\wd\tabbox}\footnotesize
Retrieval with the formula known. Pairwise accuracy is the fraction of (true structure, hard decoy) pairs ranked correctly, with ties counted as one half, averaged within each query first. Only queries with at least one hard decoy are counted. $^a$Among the true structure and its hard decoys.
\end{minipage}
\end{table}

\sisection{14}{Computational Cost and Software}{sec:software}

\paragraph{Training.}
Table~\ref{tab:train-cost} lists the compute used to train MS2FM. GPU-hours are the wall time of each job multiplied by the number of its GPUs, summed over every run that leads to the final weights, including the part of a run after the checkpoint that was selected. Exploratory runs are not counted. Most of the training ran on NVIDIA H200 NVL GPUs (141 GB). The self-supervised stage ran on one NVIDIA A100 PCIe GPU (40 GB) and the fingerprint module on one NVIDIA RTX PRO 6000 Blackwell Server Edition GPU (96 GB), and part of the GLACIER spectra and of the negatives for formula annotation were computed on NVIDIA L40S (48 GB) and A100 GPUs.

\begin{table}[h]
\caption{Training Compute of MS2FM}
\label{tab:train-cost}
\centering
\begin{lrbox}{\tabbox}\begin{tabular}{@{}l l r@{}}
\toprule
Component & Main GPU & GPU-hours \\
\midrule
Self-supervised stage & 1 $\times$ A100 & 21.6 \\
Multitask stage & 4 $\times$ H200 & 221.1 \\
Task adapters$^a$ & 4 $\times$ H200 & 60.9 \\
Fingerprint module & 1 $\times$ RTX PRO 6000 & 2.5 \\
Formula annotation$^b$ & 1 $\times$ H200 & 9.5 \\
\addlinespace
MS2FM total & & 315.6 \\
\midrule
MIST$^c$ & 2 $\times$ H200 & 72.3 \\
GLACIER spectra for training$^d$ & A100, H200, L40S & 37.9 \\
\addlinespace
Total including MIST and the GLACIER spectra & & 425.7 \\
\bottomrule
\end{tabular}\end{lrbox}\usebox{\tabbox}

\smallskip
\begin{minipage}{\wd\tabbox}\footnotesize
$^a$Retrieval and spectrum-prediction adapters of rank 32, including the spectrum-prediction adapter with exact collision energies, and the generation adapter of rank 128 together with a rank-32 version trained before it.
$^b$FACET decoder and formula-scoring head trained on MS2FM embeddings, with the auxiliary decoders that supplied their training negatives.
$^c$The retrained MIST, which predicts the fingerprints used for generation and initializes the fingerprint module.
$^d$Spectra predicted with the authors' GLACIER checkpoint for the molecule pool. The training of GLACIER itself is not included.
Totals were computed before rounding.
\end{minipage}
\end{table}

\paragraph{Inference.}
All timings were taken in one job on one NVIDIA A100 80GB PCIe GPU with four cores of an Intel Xeon Gold 6326 CPU, and only one task used the GPU at a time. Each task ran the command, checkpoint and batch size of the evaluation on spectra drawn from the test fold, one spectrum per molecule, and each generator drew 100 samples per spectrum. A task was first run once on three spectra without timing, so that its files were in the cache, and then on a small and a large subset: 200 and 1{,}000 spectra, or 20 and 100 spectra for generation, BUDDY and the subformula assignment of MIST-CF. The time per spectrum is the difference between the two wall-clock times divided by the difference in the number of spectra, which removes start-up and model loading. Peak GPU memory is the largest memory use reported by nvidia-smi every 0.5~s during the two runs, minus the idle value. Formula annotation spends most of its time on the CPU, checking which fragment peaks each candidate formula explains.

For spectrum prediction and library search, the difference between 200 and 1{,}000 spectra was smaller than the variation between runs. Spectrum prediction was therefore timed again on 1{,}000 and on all 9{,}954 test spectra used for the comparison with GLACIER. For spectral embedding the difference stayed within this variation even for 1{,}000 and all 17{,}556 test spectra, so Table~\ref{tab:infer-cost} gives an upper bound from the run on all spectra, which took 16.6~s including loading the model.

\begin{table}[h]
\caption{Inference Time and Peak GPU Memory per Spectrum}
\label{tab:infer-cost}
\centering
\begin{lrbox}{\tabbox}\begin{tabular}{@{}l r r@{}}
\toprule
Task and method & Time (s) & GPU memory (GiB) \\
\midrule
\multicolumn{3}{@{}l}{\textit{Spectral library search}} \\
\quad MS2FM & $<$0.001$^a$ & 2.6 \\
\addlinespace
\multicolumn{3}{@{}l}{\textit{Formula annotation}} \\
\quad BUDDY$^b$ & 1.58 & -- \\
\quad MIST-CF$^c$ & $\geq$3.78 & 19.4 \\
\quad MS2FM & 1.10 & 2.6 \\
\addlinespace
\multicolumn{3}{@{}l}{\textit{Spectrum prediction}} \\
\quad GLACIER & 0.029 & 0.7 \\
\quad MS2FM$^d$ & 0.022 & 3.9 \\
\addlinespace
\multicolumn{3}{@{}l}{\textit{Structure retrieval, formula known}} \\
\quad MIST & 0.014 & 0.9 \\
\quad MIST + GLACIER$^e$ & 2.01 & 0.9 \\
\quad MS2FM & 0.42 & 7.0 \\
\addlinespace
\multicolumn{3}{@{}l}{\textit{Structure retrieval by mass}} \\
\quad MS2FM & 0.71 & 11.8 \\
\quad MS2FM with formula probabilities & 1.81 & 11.8 \\
\addlinespace
\multicolumn{3}{@{}l}{\textit{De novo generation, 100 samples$^f$}} \\
\quad MS-GPT & 1.19 & 14.4 \\
\quad FRIGID & 18.25 & 3.9 \\
\quad MS2FM & 6.62 & 4.0 \\
\addlinespace
\multicolumn{3}{@{}l}{\textit{Generation from a partial structure, 100 samples$^f$}} \\
\quad MS2FM & 2.94 & 4.0 \\
\bottomrule
\end{tabular}\end{lrbox}\usebox{\tabbox}

\smallskip
\begin{minipage}{\wd\tabbox}\footnotesize
$^a$Upper bound. Embedding all 17{,}556 test spectra took 16.6~s including loading the model, and the search among the 194{,}119 training spectra takes 13~$\mu$s per query.
$^b$Runs on the CPU (four cores).
$^c$Subformula assignment of every candidate formula on four CPU processes (3.69~s) and scoring on the GPU (0.09~s). The candidate formulas were taken from the evaluation, so their generation with SIRIUS is not included.
$^d$From runs on 1{,}000 and 9{,}954 spectra.
$^e$GLACIER predicts spectra for the 20 highest-ranked MIST candidates, at three collision energies when the energy is not recorded, on four single-threaded CPU processes as in the evaluation.
$^f$Including the fingerprint prediction by MIST (0.009~s) that conditions every generator.
\end{minipage}
\end{table}

\paragraph{Software.}
MS2FM is implemented in Python 3.10 with PyTorch 2.5.1 and CUDA 12.1, using FlexAttention for the attention masks of the token sequence. Molecules were processed with RDKit 2026.03.4 and SAFE strings with safe-mol 0.1.14, and MCES distances were computed with myopic\_mces 2.1.0. The compared methods were run with their authors' code in separate environments.

\SectionFloatBarrier

\end{document}